\documentclass{article} 
\usepackage{iclr2027_conference,times}

\usepackage{amsmath,amsfonts,bm}

\def\eqref#1{equation~\ref{#1}}

\def\1{\bm{1}}

\DeclareMathAlphabet{\mathsfit}{\encodingdefault}{\sfdefault}{m}{sl}
\SetMathAlphabet{\mathsfit}{bold}{\encodingdefault}{\sfdefault}{bx}{n}

\usepackage{hyperref}
\usepackage{url}
\usepackage{wrapfig}
\usepackage{amsmath, amsfonts}
\usepackage{amsthm}
\usepackage{amssymb}
\usepackage{mathrsfs} 
\newtheorem{Definition}{Definition}
\newtheorem{Theorem}{Theorem}

\newtheorem{Lemma}{Lemma}
\newtheorem{Proposition}{Proposition}
\newtheorem{Remark}{Remark}
\usepackage{booktabs} 
\usepackage{hyperref}
\usepackage{color}
\usepackage{booktabs} 
\usepackage{makecell}
\usepackage{graphicx}
\PassOptionsToPackage{options}{nabib}
\usepackage{subcaption}
\usepackage{graphicx}
\usepackage{booktabs}
\usepackage{etoc}
\usepackage{enumitem}
\usepackage{multicol}
\usepackage[utf8]{inputenc} 
\usepackage[T1]{fontenc} 
\usepackage{url} 
\usepackage{booktabs} 
\usepackage{amsfonts} 
\usepackage{nicefrac} 
\usepackage{microtype} 
\usepackage{xcolor} 
\usepackage{multirow}

\usepackage{algorithmic}
\usepackage{algorithm} 
\usepackage[table]{xcolor}

\definecolor{bestblue}{RGB}{225,238,250}
\definecolor{secondorange}{RGB}{255,239,219}

\newcommand{\stdv}[1]{%
 {\fontsize{4}{4.8}\selectfont $\pm$#1}%
}

\newcommand{\score}[2]{%
 #1\,\stdv{#2}%
}

\newcommand{\best}[2]{%
 \cellcolor{bestblue}\textbf{#1}\,\stdv{#2}%
}

\providecommand{\wstatcell}[3]{%
  \shortstack[c]{\ensuremath{#1}\\\ensuremath{#2#3}}%
}

\newcommand{\second}[2]{%
 \cellcolor{secondorange}\underline{#1}\,\stdv{#2}%
}

\newcommand{\bestmean}[1]{%
 \cellcolor{bestblue}\textbf{#1}%
}

\newcommand{\secondmean}[1]{%
 \cellcolor{secondorange}\underline{#1}%
} 

\usepackage{tikz}
\newcommand{\blackcircled}[1]{%
 \tikz[baseline=-0.6ex]{
 \node[
 circle,
 fill=black,
 text=white,
 inner sep=1.2pt,
 font=\normalfont 
 ] {#1};
 }%
}

\makeatletter
\newcommand{\appendixcontentsname}{Appendix Contents}
\newcommand{\listofappendices}{%
 \section*{\appendixcontentsname}%
 \@starttoc{apx}%
}
\newcommand{\appsection}[1]{%
 \section{#1}%
 \addcontentsline{apx}{section}{\protect\numberline{\thesection}#1}%
}
\newcommand{\appsubsection}[1]{%
 \subsection{#1}%
 \addcontentsline{apx}{subsection}{\protect\numberline{\thesubsection}#1}%
}
\makeatother

\usepackage[most]{tcolorbox}

\title{CCMamba: Rank-Aware State-Space Modeling from Causal Scans to Incidence-Structured Mixing on Combinatorial Complexes}

\author{
Jiawen Chen$^{1,*}$,
Qi Shao$^{1,*}$,
Mingtong Zhou$^{1}$,
Mengli Wei$^{1}$, 
Duxin Chen$^{1,2,3,\dagger}$, 
Wenwu Yu$^{1,2,\dagger}$
\\
$^{1}$School of Mathematics, Southeast University,
Nanjing, 211189, China \\
$^{2}$Jiangsu Provincial Scientific Research Center
of Applied Mathematics \\
$^{3}$State Key Laboratory of Engineering Materials
for Major Infrastructure \\ 
\texttt{\{chenjiawen,qishao,220261990,weimengli,chendx,wwyu\}@seu.edu.cn} \\
$^{*}$ Contributing equally to this work.
$^{\dagger}$Corresponding authors.
}

\iclrfinalcopy 
\begin{document}

\maketitle

\begin{abstract}
Selective state space models (SSMs) rely on ordered scans, whereas combinatorial complexes, a general framework encompassing graphs, hypergraphs, simplicial complexes, and cellular complexes, have no canonical ordering of their cells. Imposing a linearization, as in existing Graph Mamba approaches, can introduce order dependence because causal selective scans induce position-dependent, block lower-triangular mixing. We study this mismatch by separating the support of a mixing operator from its factorized content-dependent interactions, and introduce Combinatorial Complex Mamba (CCMamba), a rank-aware framework that combines incidence-based cross-rank lifting with two complementary structured mixers. CCMamba-S preserves bidirectional selective SSM scans and efficient fused sequence processing, while remaining sensitive to the chosen within-rank ordering. CCMamba-K instead replaces causal sequence support with incidence-supported, index-free structural gating and factorized kernel mixing, providing permutation-equivariant mixing without requiring a cell linearization. We characterize the order sensitivity of causal scans, establish the permutation equivariance and structural factorization of CCMamba-K, and give a conditional characterization of its expressive power under explicit assumptions. Experiments across graph, hypergraph, simplicial-complex, and cellular-complex benchmarks show that CCMamba achieves competitive predictive performance, with memory and runtime advantages over the evaluated attention-based baselines in several higher-order settings. Code:  {https://github.com/jiawenchen10/CCMamba}.
\end{abstract}

\section{Introduction}

\begin{wrapfigure}{r}{0.4\textwidth}
 \centering 
 \setlength{\belowcaptionskip}{-10pt}
 \vspace{-10pt}
 \includegraphics[width=0.88\linewidth]{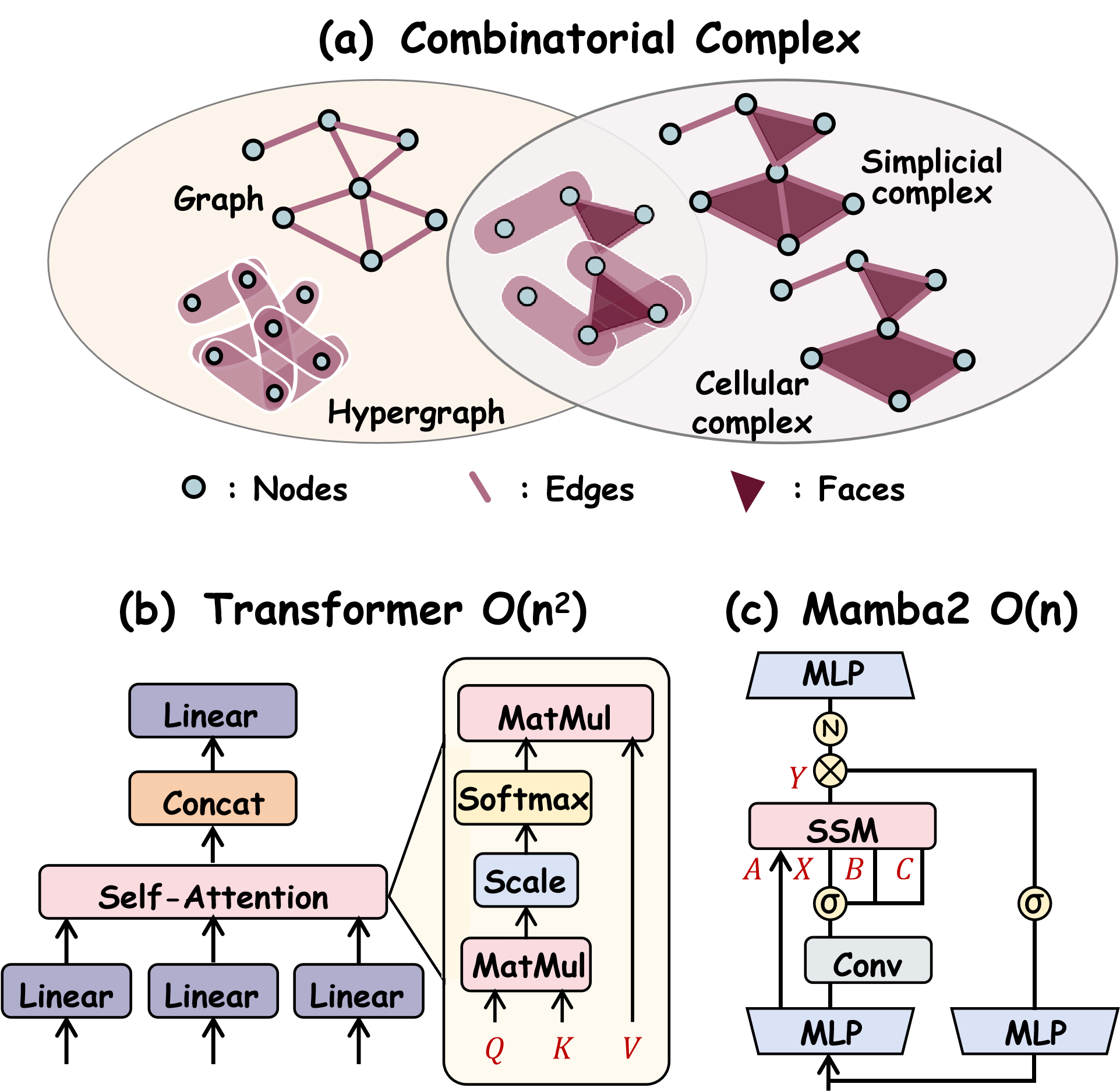}
\caption{(a) Combinatorial complexes, (b) standard attention mechanisms, (c) selective state-space models.}
 \label{fig01}
\end{wrapfigure}

Topological relational learning has emerged as an important paradigm for understanding complex systems. Real-world systems ranging from biomolecular interaction networks to traffic dynamics~\cite{truong2024weisfeiler}, image manifolds~\cite{love2023topological}, and multi-scale geometric structures~\cite{dui2mole} exhibit relational patterns that extend far beyond pairwise interactions. While graphs provide a natural representation for pairwise interactions~\cite{10826583},
they do not explicitly capture the multi-rank relations found in hypergraphs
~\cite{chen2025decoupling,chen2025investigating}, simplicial complexes~\cite{wu2023simplicial},
and cellular complexes.
This limitation motivates the adoption of combinatorial complexes (CCs). CCs bridge the gap between cell complexes and hypergraphs~\cite{hajij2023combinatorial,krahn2026collapsed} as illustrated in Figure~\ref{fig01}(a), and CCs organize entities into ranked cells, such as nodes, edges, and faces, whose relations are encoded through incidence structure~\cite{hajij2022topological, besta2025demystifying,hajij2025copresheaf}. This makes CCs a natural domain for developing models that operate across
different higher-order structures.

A rich family of higher-order graph neural architectures has been proposed~\cite{ akbari2026the}. Hypergraph neural networks typically focus on node-hyperedge interactions and do not  represent the rank-stratified incidence relations~\cite{feng2019hypergraph, ding2020more, pellegrinhigher}, through two-stage aggregation schemes~\cite{ding2023hyperformer}, but fail to model higher-order and multi-rank dependencies (e.g., edge–face interactions). Beyond hypergraphs, parallel works have integrated topological priors via algebraic topology, introducing complex-specific neural networks such as UniGNN~\cite{huang2021unignn}, CCNNs~\cite{hajij2022topological, hajij2023combinatorial}, MPSNs~\cite{bodnar2021weisfeiler}, HOMP~\cite{eitantopological}, and simplicial or cellular neural networks~\cite{roddenberry2021principled, lecha2025higher, eijkelboom2023n, madhu2023toposrl, battiloro2024latent}. These methods are often tied to specific structural types, remain iterative and local~\cite{naitzat2020topology, wen2024tensor, hajij2025copresheaf}. Recent attempts to capture long-range, structured dependencies have extended attention and transformer-style architectures to graph domains~\cite{papamarkou2024position, rampasek2022recipe}, and higher-order graph domains~\cite{deng2024polynormer,lee2022sgat,gurugubelli2023sann,papillontopotune}. 
However, they suffer from the quadratic complexity of self-attention, limiting their scalability on large-scale graphs in Figure~\ref{fig01}(b).
This motivates a unified and efficient structured-mixing framework for higher-order relational data.

Recently, selective state-space models (SSMs), particularly Mamba
(Figure~\ref{fig01}(c)), have emerged as efficient alternatives for modeling
long-range dependencies with linear-time complexity
~\cite{daotransformers,bick2024transformers,yuan2025dg,lahoti2026mamba}.
However, extending SSMs to topological domains is nontrivial because their
mixing mechanism is inherently defined over ordered sequences
~\cite{chennuru2024feature,montagna2025topological}.
Existing Graph Mamba methods
~\cite{wang2024graph,He1024963ijcai,he2026dual}
typically impose an ordering on graph elements before applying a selective scan. 
A causal selective scan induces a block lower-triangular
mixing pattern whose interactions depend on positions in the resulting
sequence. A combinatorial complex, in contrast, is defined by incidence
relations among ranked cells and does not provide a canonical ordering of
those cells. Consequently, different enumerations of the same complex can
induce different causal mixing patterns, making selective-scan
representations order-dependent and, in general, not permutation
equivariant.
This exposes the main question of this work: \emph{Can the support structure of efficient sequence mixing be
reformulated over incidence-defined higher-order relations without
relying on an arbitrary cell ordering?}

Our main contributions are summarized as: 
\begin{itemize}
\item We introduce {Combinatorial Complex Mamba}, a rank-aware
framework that views structured mixing through the separation of interaction
support and content-dependent mixing. It applies uniformly to graphs, hypergraphs, simplicial complexes, and cellular complexes.

\item We analyze selective state-space mixing and the structural symmetries of combinatorial complexes. We show that causal selective scans are generally order-sensitive, and develop an incidence-aware alternative that replaces sequence-induced causal support with incidence-supported, index-free learned structural gating and factorized kernel mixing.

\item We instantiate this framework with two complementary encoders. \emph{CCMamba-S} retains bidirectional selective state-space scans for efficient sequence processing, while \emph{CCMamba-K} realizes a structured kernel mixer with incidence-defined support that removes dependence on an imposed linearization. Experiments across graph and higher-order benchmarks show competitive performance with favorable memory and runtime efficiency.

\end{itemize}

\section{Preliminaries}
\paragraph{Combinatorial Complexes}
{A combinatorial complex $\mathcal{CC}$ generalizes graphs, hypergraphs, simplicial and cellular complexes into a unified algebraic-topological structure. A combinatorial complex is a triple $(\mathcal{S}, \mathcal{C}, \mathrm{rk})$, where
$\mathcal{S}$ is a finite set of vertices,
$\mathcal{C} \subseteq 2^{\mathcal{S}}$ is a collection
of cells, and
$\mathrm{rk}: \mathcal{C} \rightarrow \mathbb{Z}_{\geq 0}$
is an order-preserving rank function.
Here, $\sigma,\tau \in \mathcal{C}$ denote arbitrary
cells. 
}


\begin{Definition}[{Rank Function}]
{A rank function on a combinatorial complex
$(S,\mathcal C,\mathrm{rk})$ is order-preserving:
for any $\sigma,\tau\in\mathcal C$,
$\sigma\subseteq\tau$ implies 
$\mathrm{rk}(\sigma)\leq\mathrm{rk}(\tau)$.}
\end{Definition}

The elements of $\mathcal{C}$ are called {cells}. A cell $\sigma \in \mathcal{C}$ with rank $\mathrm{rk}(\sigma)=k$ is referred to as a $k$-cell. {In particular, $0$-cells, $1$-cells, and $2$-cells correspond to nodes, edges, and faces, respectively. The dimension of CCs is defined as
$\dim(\mathcal{C}) := \max_{\sigma \in \mathcal{C}} \mathrm{rk}(\sigma).$ 
Details of symbols are summarized in Table~\ref{tab:notation}. }
To construct higher-order domains from graphs, we adopt a \emph{lifting operator} $f: \mathcal{G} \to \mathcal{CC}$, which maps an input graph to a higher-order topological structure~\cite{akbari2026the, telyatnikov2024topobenchmarkx, franco2026differentiable}. Details of existing lifting methods are provided in Appendix~\ref{appdexe1}; Algorithm~\ref{alg:lifting} gives an example of cycle lifting from graphs to combinatorial complexes. 
 
\begin{Definition}[Lifting Operation]
Let $\mathcal{G}$ be the class of graphs, a {lifting operation} is a function
$
f:\mathcal{G}\to \mathcal{CC}, 
$
which lifts a graph $G\in\mathcal{G}$ to a higher-order graph obtained from $G$ by a prescribed construction, including hypergraph, 
simplicial complexes, and cellular complexes. 
\end{Definition}

\paragraph{Combinatorial Complex Neural Networks (CCNNs)}
CCNNs generalize classical message-passing frameworks to combinatorial complexes (CCs)~\cite{hajij2023combinatorial,hajij2022topological,papillontopotune, battiloro2024n}. A CCNN layer consists of neighbourhood-specific message construction, intra-neighbourhood aggregation, and inter-neighbourhood fusion. 
{Let $\mathcal{CC}=(\mathcal{S},\mathcal{C},\mathrm{rk})$
denote a combinatorial complex, and let
$\mathcal{N}_{\mathcal{C}}$ be a collection of
neighbourhood operators defined on $\mathcal{CC}$.
For each $\mathcal{N}\in\mathcal{N}_{\mathcal{C}}$,
$\mathcal{N}(\sigma)\subseteq\mathcal{C}$ denotes
the set of neighbouring cells of a target cell
$\sigma\in\mathcal{C}$ under the corresponding
neighbourhood relation.}
For each cell $\sigma \in \mathcal{C}$ with rank $\mathrm{rk}(\sigma)$ and feature $h_{\sigma}^{l} \in \mathbb{R}^{F^{l}}$ at layer $l$, the update is
\begin{equation}
\label{ccmpnn}
h_{\sigma}^{l+1}
= \phi\ \Big(
 h_{\sigma}^{l}, 
 \bigotimes_{\mathcal{N}\in\mathcal{N}_{\mathcal{C}}}
 \bigoplus_{\tau\in\mathcal{N}(\sigma)}
 \psi_{\mathcal{N}, \, \mathrm{rk}(\sigma)}(h_{\sigma}^{l}, h_{\tau}^{l})
\Big), 
\end{equation}
{where $\psi_{\mathcal{N},k}$ constructs messages
conditioned on the neighbourhood type $\mathcal{N}$
and the target-cell rank $k$.
The operator $\bigoplus$ aggregates messages within
each neighbourhood, while $\bigotimes$ combines
the aggregated information across different
neighbourhood types.
Finally, $\phi$ updates the target-cell representation using its previous features and the fused messages.}

\begin{wrapfigure}{r}{0.22\textwidth}
 \centering 
 \setlength{\belowcaptionskip}{-10pt}
 \vspace{-12pt}
 \includegraphics[width=0.7\linewidth]{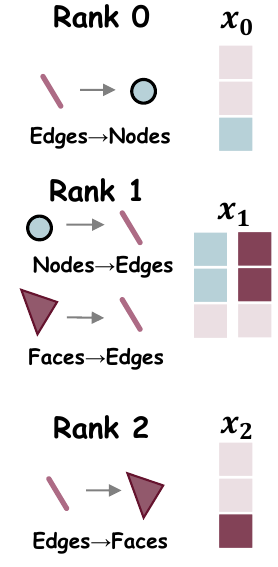}
 \caption{Rank-aware neighbourhood.}
 \label{fig02}
\end{wrapfigure} 

\paragraph{Rank-Aware neighbourhood on Combinatorial Complexes.}
Let $\mathcal{CC}=(\mathcal{S}, \mathcal{C}, \mathrm{rk})$ be a 2-dimensional combinatorial complex. We consider rank-coupled neighbourhoods induced by incidence matrices $I_1\in\mathbb{R}^{|V_0|\times|E_1|}$ and $I_2\in\mathbb{R}^{|E_1|\times|F_2|}$, encoding node--edge and edge--face incidences, respectively. They induce four message-passing neighbourhoods: node-to-edge $\mathcal{N}_{0\rightarrow1}(e)$, edge-to-node $\mathcal{N}_{1\rightarrow0}(v)$, face-to-edge $\mathcal{N}_{2\rightarrow1}(e)$, and edge-to-face $\mathcal{N}_{1\rightarrow2}(f)$. 
Let $I_k \in \mathbb{R}^{n_{k-1}\times n_k}$ denote the incidence matrix between $(k-1)$- and $k$-cells, and $H_k \in \mathbb{R}^{n_k \times d}$ the rank-$k$ feature matrix. Messages between adjacent ranks are aggregated using $I_k$ or $I_k^\top$; for example, node-to-edge and edge-to-node aggregation are given by $I_1^\top H_0$ and $I_1 H_1$, respectively.

Figure~\ref{fig02} shows the incidence operators aggregate information from incident cells across ranks. Decomposing higher-order interactions into rank-specific channels produces rank-aware structural representations while preserving incidence-based aggregation over nodes, edges, and faces.

\textbf{Rank-Aware CCNNs}. 
Given a target cell $\sigma$ with rank $k=\operatorname{rk}(\sigma)$,
let $h_\sigma^{(l)}$ denote its feature at layer $l$, and let
$\tilde h_\tau^{(l)}=W_r h_\tau^{(l)}$ be the rank-specific projection
of a source cell $\tau$ of rank $r$. Based on the rank-aware
neighbourhoods, we rewrite the $l$-th CCNN layer in
\eqref{ccmpnn} as
\begin{equation}
h_{\sigma}^{(l+1)}
= \phi_1\left(
h_{\sigma}^{(l)}, \phi_2
\left(
\phi_3\left(
h_{\sigma}^{(l)},
\{\tilde h^{(l)}_\tau\}_{\tau\in
\mathcal{N}_{r\rightarrow k}(\sigma)}
\right)
\right)_{r\in\mathcal{R}(\sigma)}
\right),
\label{eq:cc-neighbourhood-encoding}
\end{equation}
where $\mathcal{R}(\sigma)\subseteq\{0,1,2\}$ denotes the set of
incident source ranks and $\mathcal{N}_{r\rightarrow k}(\sigma)$ the
rank-$r$ neighbourhood of the target rank-$k$ cell $\sigma$.
Here, $\phi_3$ performs neighbourhood-specific encoding, $\phi_2$
fuses information across incident ranks, and $\phi_1$ updates the cell
representation. The resulting rank-aware aggregations provide the
incidence-lifted representations for subsequent intra-rank mixing.

\begin{figure*}[htbp]
\centering \includegraphics[width=0.98\linewidth]{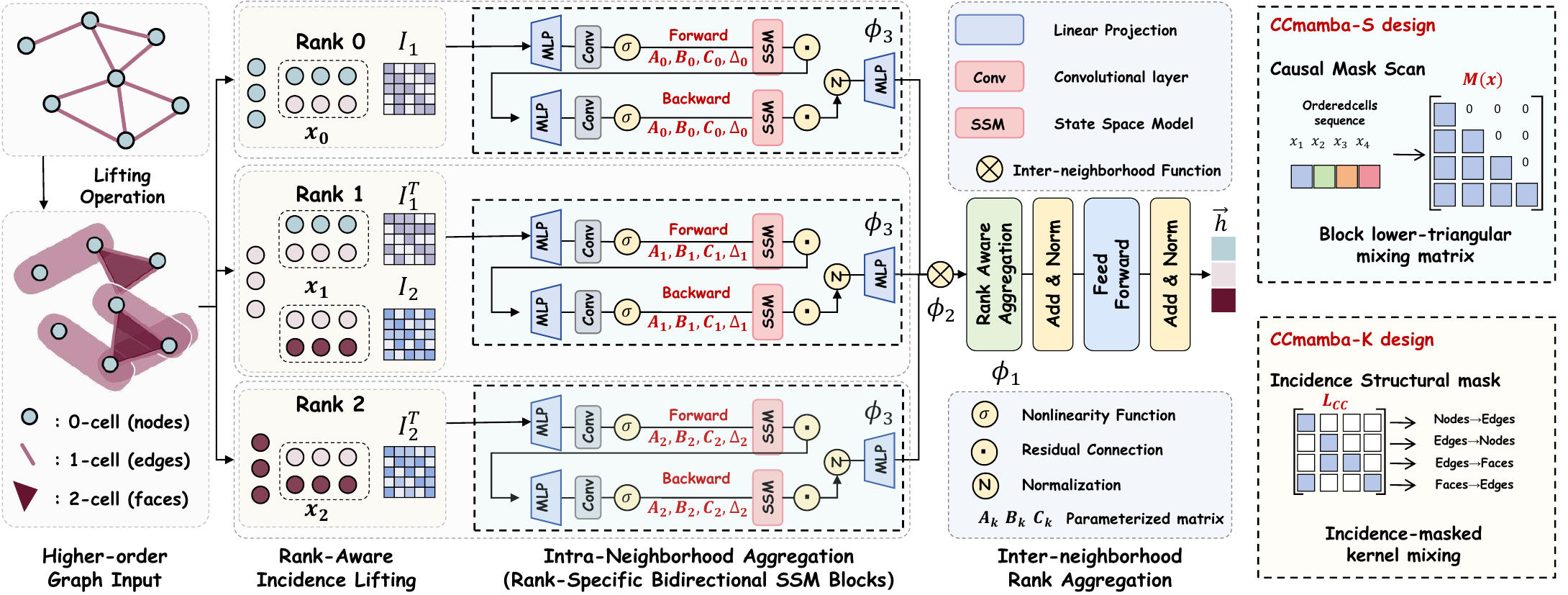}
\caption{ Overview of CCMamba. Rank-aware incidence lifting constructs multi-rank representations, which are processed by complementary structured mixers and followed by inter-rank incidence fusion. CCMamba-S applies rank-wise BiMamba scans, CCMamba-K performs incidence-supported structural gating and factorized kernel mixing without imposing a cell linearization.
}
\label{fig03}
\end{figure*}

\paragraph{State Space Models} State-space models (SSMs) can be viewed as linear dynamical systems~\cite{daotransformers,lahoti2026mamba} that map an input sequence $x(t)\in R^{L}$ to the embeddings $y(t)\in R^L$. SSM employs a latent state $h(t)\in R^{N}$, parameter matrices $A\in R^{N\times N}$ and $B\in R^{N\times 1}, C\in R^{1\times N}$.  {In practice, continuous-time state-space models are discretized for sequence modeling. The discrete-time system is defined as}  $h_t = \bar{A} \cdot h_{t-1}+\bar{B}x_t, y(t) = Ch(t), $
where $\bar{A}=\text{exp}(\Delta A)$, and $\bar{B}=(\Delta A)^{-1}(\text{exp}(\Delta A) -I)\cdot \Delta B$.
The selective mechanism of SSMs propagates information by
updating the latent state as
\begin{equation}
 y_j
 =
 \sum_{i=0}^{j}
 \mathbf M_{ji}x_i,
 \qquad
 \mathbf M_{ji}
 =
 \mathbf C_j^\top
 \left(
 \prod_{t=i+1}^{j}
 \bar{\mathbf A}_t
 \right)
 \bar{\mathbf B}_i .
 \label{eq:ssm_mixing}
\end{equation}
where the empty product for $i=j$ is defined as the identity matrix. The coefficients $\mathbf M_{ji}$ are a path product along the scan order, where they sit relative to each other in the enumeration. On sequences this is desired, but on a combinatorial complex, where no canonical order exists, it becomes a liability.

\section{Selective State Space Models on Combinatorial Complexes}
\label{sec:method}
Selective state space models operate on ordered sequences~\cite{he2026dual,wang2024graph},
whereas combinatorial complexes consist of cells of multiple ranks connected by incidence
relations.
As illustrated in Figure~\ref{fig03}, CCMamba combines incidence lifting with structured mixing and inter-rank fusion. In terms of 
\eqref{eq:cc-neighbourhood-encoding}, we keep $\phi_2$ fixed, redesign $\phi_1$
(Sec.~\ref{sec:inter}), and instantiate $\phi_3$ using two complementary
mixing mechanisms. CCMamba-S performs rank-wise selective scans over the lifted
features, whereas CCMamba-K defines mixing directly over incidence-supported
structural neighbourhoods. Incidence lifting determines the cross-rank information available to each cell before mixing, while $\phi_3$ determines how the lifted representations interact.

\subsection{Incidence-Aware Rank Lifting}
\label{sec:lifting}

Each CCMamba layer maintains rank-specific representations $H_0^{(l)}$, $H_1^{(l)}$, and $H_2^{(l)}$ for nodes, edges, and faces. Before any mixing occurs, we form the incidence-lifted input at rank $k$ by concatenating a cell's own features with the messages gathered from its adjacent ranks,
\begin{equation}
\label{eq:lift}
X_k^{(l)} \;=\;\big[\, H_k^{(l)} \;\|\; I_k^{\top} H_{k-1}^{(l)} \;\|\; I_{k+1} H_{k+1}^{(l)} \,\big] W_k^{(l)},
\end{equation}
where $W_k^{(l)}$ is a rank-specific linear projection, $\|$ denotes channel-wise concatenation, and terms involving out-of-range ranks are omitted. Equation~\ref{eq:lift} implements three coupled message flows: edge-to-node propagation through $I_1 H_1^{(l)}$, node- and face-to-edge propagation through $I_1^{\top} H_0^{(l)}$ and $I_2 H_2^{(l)}$, and edge-to-face propagation through $I_2^{\top} H_1^{(l)}$. Details are provided in Appendix~\ref{secequivarian}.

\subsection{Rank-Aware Structured Mixing}
\label{sec:scan}

\paragraph{Bidirectional Selective Scan (CCMamba-S).}
For each rank $k$, CCMamba-S organizes the incidence-lifted cell
representations according to a rank-aware ordering and applies a
bidirectional selective state-space encoder,
\begin{equation}
\label{eq:scan-phi3}
H_{\mathrm{intra},k}^{(l+1)}
=
\phi_3^{\mathrm{S}}\big(X_k^{(l)}\big)
=
\mathrm{MLP}_k^{(l)}
\left(
\mathrm{BiMamba}_k^{(l)}
\big(X_k^{(l)}\big)
\right).
\end{equation}
Here, $\mathrm{BiMamba}_k^{(l)}$ combines selective scans over the
forward and reversed rank-$k$ sequences, allowing information to
propagate along both scan directions. The resulting representation is
then projected by a rank-specific MLP. This mitigates the directional bias
of a single causal scan while retaining the computational structure of
selective sequence processing.
Since the input features of combinatorial complexes admit no
canonical ordering, CCMamba-K defines the mixing coefficients directly
from structural incidence relations, its properties are analyzed in Section~\ref{sec:analysis}.

\subsection{Inter-Rank Fusion and Refinement}
\label{sec:inter}
The structured mixer $\phi_3$ produces cell representations from the
incidence-lifted inputs. CCMamba-S performs within-rank bidirectional selective scans, whereas CCMamba-K mixes over incidence-supported structural neighbourhoods.
A shared inter-rank fusion step then aggregates representations from each
incident source rank to update the target cell.
This stage is defined as follows:
\begin{equation}
\label{eq:rankagg}
h^{(l+1)}_{\mathrm{inter},\sigma}
=\phi_1\!\Big(h^{(l)}_\sigma,\;
\mathrm{MLP}\big(\big\|_{\,r\in\mathcal R(\sigma)}\,\mathrm{Combine}_r(\sigma)\big)\Big),
\qquad
\mathrm{Combine}_r(\sigma)=\!\!\!\sum_{\tau\in\mathcal N_{r\to k}(\sigma)}\!\!\! h^{(l+1)}_{\mathrm{intra},\tau},
\end{equation}
where $k=\mathrm{rk}(\sigma)$, $\|$ concatenates over ranks, and $\phi_1$ is a
non-linear update, $\mathrm{Combine}_r$ is an unnormalized sum function (Proposition~\ref{prop:mean_collapse}). Concatenating over $r$ keeps per-rank
contributions and stacking $h^{(l+1)}_{\mathrm{inter},\sigma}$ into
rank-level matrices $H^{(l+1)}_{\mathrm{inter},k}$, a residual block and FFN stabilize optimization:
\begin{equation}
\label{eq:refinement}
\begin{aligned}
\widehat H^{(l+1)}_k &= \mathrm{LayerNorm}\big(H^{(l)}_k+\mathrm{Dropout}(H^{(l+1)}_{\mathrm{inter},k})\big),\\
H^{(l+1)}_k &= \mathrm{LayerNorm}\big(\widehat H^{(l+1)}_k+\mathrm{FFN}(\widehat H^{(l+1)}_k)\big),
\end{aligned}
\end{equation}
for $k\in\{0,1,2\}$. The resulting representations
are refined by the post-processing block, and the final embeddings
$\{H_k^{(L)}\}_{k=0}^2$ are pooled for downstream tasks.

\section{Analysis of the CCMamba Layer}
\label{sec:analysis}
We analyze CCMamba in terms of permutation equivariance and expressive power. We first show that causal selective scans do not guarantee permutation equivariance under arbitrary reorderings. We then analyze CCMamba-K, which replaces sequence-induced causal support with index-free structural gating and factorized kernel interactions, yielding permutation-equivariant mixing.

\begin{Proposition}[Order sensitivity of selective state-space mixing]
\label{prop:ssm_order_sensitivity}
{Let $f(\mathbf{x})=\mathbf{M}(\mathbf{x})\mathbf{x}$
denote the sequence-to-sequence mapping induced by a causal selective state-space model, where $\mathbf{x}$ is the input
sequence and $\mathbf{M}(\mathbf{x})$ is the input-dependent, block lower-triangular mixing matrix obtained by unrolling the selective state-space recurrence. It can be written as}
\begin{equation}
\mathbf{M}_{ji}(\mathbf{x})
=
\mathbf{C}_j^\top
\left(
\prod_{t=i+1}^{j}\bar{\mathbf{A}}_t
\right)
\bar{\mathbf{B}}_i,
\qquad i\leq j,
\label{eq:ssm_block}
\end{equation}
and $\mathbf{M}_{ji}=0$ for $i>j$.
Permutation equivariance under a permutation matrix $\mathbf{P}$ requires $ 
f(\mathbf{P}\mathbf{x})
=
\mathbf{P}f(\mathbf{x})$. This property is not guaranteed by the causal
selective-scan architecture: there exist valid model parameters, inputs, and
permutations for $ 
f(\mathbf{P}\mathbf{x})
\neq
\mathbf{P}f(\mathbf{x})$. 
Hence, permutation equivariance under arbitrary token reorderings is not
guaranteed by the causal selective-scan architecture.
\end{Proposition}

\paragraph{Incidence-Masked Kernel Mixing (CCMamba-K).}
Motivated by Proposition~\ref{prop:ssm_order_sensitivity}, causal selective scans are not permutation-equivariant under arbitrary reorderings~(Appendix~\ref{app:sec52}). We define
mixing coefficients from structural invariants rather than enumeration
positions as the order-free structural alternative. We next show that the resulting layer is permutation-equivariant
and admits an incidence-supported factorization in which structural
coefficients modulate factorized kernel interactions.

\begin{Definition}
\label{def:pair_invariants}
Let $\mathcal{CC}=(\mathcal S,\mathcal C,\mathrm{rk})$ be a combinatorial complex, where $\tau\prec\sigma$ denotes that $\tau$ is an immediate face of $\sigma$. Define
$\partial\sigma=\{\tau\in\mathcal C:\tau\prec\sigma\}$ and
$\mathrm{co}\partial\sigma=\{\gamma\in\mathcal C:\sigma\prec\gamma\}$.
For cells $\sigma,\tau\in\mathcal C$, let 
$ \zeta(\sigma)=
\big(\mathrm{rk}(\sigma),|\partial\sigma|,|\mathrm{co}\partial\sigma|\big)$, 
and pairwise invariants be
$
\iota(\sigma,\tau)=
\big(
\mathbf 1[\sigma\prec\tau],
\mathbf 1[\tau\prec\sigma],
|\sigma\cap\tau|,
|{\gamma:\sigma\prec\gamma\succ\tau}|
\big).
$
These quantities depend only on local incidence structure and are invariant under incidence-preserving relabeling $\pi$, i.e.,
$\zeta(\pi\sigma)=\zeta(\sigma)$ and
$\iota(\pi\sigma,\pi\tau)=\iota(\sigma,\tau)$.
\end{Definition}


\begin{Definition}
\label{def:index_free}
Let $\mathcal N$ be a rank-aware neighbourhood family satisfying
$\mathcal N(\pi\sigma)=\pi(\mathcal N(\sigma))$ under any rank- and
incidence-preserving relabeling $\pi$. We call $\{a_{\sigma\tau}\}$
\emph{index-free structural} if
$
a_{\sigma\tau}
=
\alpha\!\left(
\zeta(\sigma),\zeta(\tau),\iota(\sigma,\tau),
h_\sigma,h_\tau
\right)
\mathbf 1[\tau\in\mathcal N(\sigma)],$
where $\zeta$ and $\iota$ are defined in
Definition~\ref{def:pair_invariants}. Then
$a_{\pi\sigma,\pi\tau}=a_{\sigma\tau}$, so the coefficients depend on
structural relations and features rather than cell indices. 
\end{Definition}
Definition~\ref{def:index_free} specifies order-independent structural
coefficients for incidence-supported kernel mixing. In practice,
$a_{\sigma\tau}$ is implemented by a shared structural-selective gate based
on incidence-derived quantities and equivariantly transformed cell features;
details are given in Remark~\ref{remark01}. Unlike CCMamba-S, which applies
sequence mixing within each rank, CCMamba-K operates directly on the
incidence-supported neighbourhood $\mathcal N(\sigma)$ (for a rank-$k$ cell $\sigma$, $
\mathcal N(\sigma)
=
\mathcal N_{k-1\to k}(\sigma)
\cup
\mathcal N_{k+1\to k}(\sigma)$).


\begin{Definition}[Incidence-masked kernel mixing layer]
\label{def:kernel_structural_ssm}
Let $\psi:\mathbb R^{d}\to\mathcal H_\psi$ be a feature map into an
inner-product space, and let $q_\sigma=\mathbf W_Q X_\sigma$,
$k_\tau=\mathbf W_K X_\tau$, $v_\tau=\mathbf W_V X_\tau$ be computed from the
incidence-lifted input $X^{(l)}$ of \eqref{eq:lift}. Given index-free structural
coefficients $\{a_{\sigma\tau}\}$, the \emph{incidence-masked kernel mixing layer} 
computes the structural aggregates
\begin{equation}
 \mathbf S_\sigma=\!\!\sum_{\tau\in\mathcal N(\sigma)}\!\!
a_{\sigma\tau}\,\psi(k_\tau)\otimes v_\tau,
\qquad
\mathbf z_\sigma=\!\!\sum_{\tau\in\mathcal N(\sigma)}\!\!
a_{\sigma\tau}\,\psi(k_\tau),
 \label{eq:kernel_state}
\end{equation}
\begin{equation}
h^{(l+1)}_{\mathrm{intra},\sigma}
=\phi_3^{\mathrm K}\big(X^{(l)}\big)_\sigma
=\Big[\,\psi(q_\sigma)^{\top}\mathbf S_\sigma
\;\Big\|\;\mathbf z_\sigma\,\Big],
 \label{eq:kernel_readout}
\end{equation}
where $\|$ denotes channel-wise concatenation. The first block is the
query-contracted, value-weighted response; the second carries the aggregate
neighbourhood embedding \emph{uncontracted}. 
\end{Definition}

\begin{Lemma}[Permutation equivariance]
\label{lem:perm_equiv}
Let $\pi:\mathcal{CC}_1\to\mathcal{CC}_2$ be a rank- and incidence-preserving
bijection with permutation matrix $\mathbf P_\pi$. If $\{a_{\sigma\tau}\}$ is
index-free structural, then
$\mathcal F(\mathbf P_\pi\mathbf X;\mathcal{CC}_2)
=\mathbf P_\pi\,\mathcal F(\mathbf X;\mathcal{CC}_1)$.
In particular, the layer is equivariant to automorphisms when
$\mathcal{CC}_1=\mathcal{CC}_2$.
\end{Lemma}

\begin{Lemma}[Exact factorization]
\label{lem:exact_factorization}
On its first block of \eqref{eq:kernel_readout}, CCMamba-K induces the structural mixing
matrix $\mathbf M_{\sigma\tau}=a_{\sigma\tau}\,\psi(q_\sigma)^{\top}\psi(k_\tau)$. Let $\mathbf L_{\mathcal{CC}}(\cdot)$ denote the matrix with
$[\mathbf L_{\mathcal{CC}}(\cdot)]_{\sigma\tau}=a_{\sigma\tau}$,
and let $\boldsymbol\Psi_Q$ and $\boldsymbol\Psi_K$ stack the query and
key feature maps. Then
$\mathbf M=\mathbf L_{\mathcal{CC}}\circ(\boldsymbol\Psi_Q\boldsymbol\Psi_K^{\top})$. The resulting Hadamard product $\mathbf M$ itself need not be low rank and
$\mathbf L_{\mathcal{CC}}(\mathbf X)$ has incidence-defined support. 
\end{Lemma}

CCMamba-K replaces sequence-induced causal support with
incidence-supported, index-free structural gating while parameterizing
content-dependent interactions through a factorized kernel. 
We further distinguish this design from
existing structured mixers in Appendix~B
(Table~\ref{tab:design_space_comparison}).
Under the conditions of Lemma~\ref{lem:perm_equiv}, this removes dependence on an
imposed cell linearization and yields permutation-equivariant mixing.
Unlike the order-sensitive CCMamba-S, CCMamba-K aggregates over unordered
incidence neighbourhoods and therefore admits a multiset-based analysis. The unnormalized kernel aggregate
$\sum_{\tau\in\mathcal N(\sigma)}\psi(k_\tau)$
preserves multiplicities under an appropriate injective kernel. The upper-bound characterization applies to the implemented layer under the coefficient restrictions and related experiments are stated in Appendix~\ref{sec:express}.




\section{Experiments}
We evaluate CCMamba on graph, hypergraph, simplicial, and cellular benchmarks for node- and graph-level tasks~\cite{liu2025graph,kipf2016semi}. All models are implemented in PyTorch.
Experiments were conducted on six NVIDIA RTX 6000
GPUs (48\,GB each). Dataset statistics, evaluation protocols, baseline
details, and implementation settings are provided in
Appendix~\ref{appsecdatasets}. Our experiments address four research questions:
\textbf{RQ1:} How does CCMamba perform across graph-lifted and native
higher-order benchmarks?
\textbf{RQ2:} How does each module within CCMamba affect its performance?
\textbf{RQ3:} What impact do different hyperparameter settings have on CCMamba?
\textbf{RQ4:} How efficiently does CCMamba scale compared with attention-based models?

\begin{table*}[htbp]
\fontsize{5.5}{6.6}\selectfont
\caption{Test accuracy (\%) of CCMamba and baseline methods on graph benchmarks. Best results (\textbf{bold}) and second-best scores (\underline{underlined}). Label $\lozenge$ indicates with the lifting operation. 
}

\setlength{\belowcaptionskip}{-5pt}
\setlength{\tabcolsep}{0.6pt}
\centering

\begin{tabular}{c|l|cccc|cccccc|c}

\toprule

& Model
& \multicolumn{4}{c}{\textbf{Graph Level Tasks}}
& \multicolumn{6}{c}{\textbf{Node Level Tasks}}
& \textbf{Mean}
\\

\cmidrule{3-6}
\cmidrule{7-12}

&
& MUTAG
& PROTEINS
& IMDB-B
& IMDB-M
& ROMAN-E
& AMAZON-R
& Minesweeper
& Cora
& Citeseer
& PubMed
&
\\

\midrule


\multirow{8}*{\rotatebox{90}{\textbf{Graph}}}

& GCN~\cite{kipf2016semi}
& \score{70.21}{2.43}
& \score{72.76}{1.78}
& \score{70.80}{2.04}
& \score{49.33}{4.52}
& \score{78.10}{1.15}
& \score{49.84}{3.71}
& \score{83.48}{0.69}
& \score{87.00}{2.11}
& \score{75.51}{3.47}
& \second{89.48}{1.29}
& 72.65
\\

& GAT~\cite{vaswani2017attention}
& \score{72.34}{1.69}
& \score{74.91}{2.34}
& \score{68.40}{3.73}
& \score{46.93}{4.25}
& \second{83.25}{1.82}
& \score{49.29}{3.94}
& \score{83.84}{1.01}
& \score{86.71}{2.25}
& \score{73.59}{3.77}
& \score{89.21}{1.25}
& 72.85
\\

& GIN~\cite{xupowerful}
& \score{78.72}{2.61}
& \score{76.70}{1.87}
& \score{71.20}{1.86}
& \score{46.40}{4.07}
& \score{79.92}{2.20}
& \score{49.22}{3.58}
& \score{83.60}{0.37}
& \score{87.59}{1.92}
& \score{73.11}{4.08}
& \best{89.51}{0.94}
& 73.60
\\

& Graph-Mamba~\cite{wang2024graph}
& \score{72.34}{3.49}
& \best{77.78}{4.46}
& \score{70.13}{2.08}
& \score{46.27}{3.11}
& \score{78.84}{0.41}
& \score{48.46}{0.93}
& \best{86.44}{0.40}
& \best{88.18}{1.86}
& \second{77.79}{2.28}
& \score{89.45}{0.38}
& 73.57
\\

& GraphGPS~\cite{rampasek2022recipe}
& \score{78.85}{3.31}
& \score{76.70}{1.88}
& \second{72.35}{2.60}
& \score{48.83}{2.71}
& \score{79.17}{0.37}
& \score{46.99}{0.76}
& \second{85.80}{0.44}
& \score{86.41}{0.97}
& \best{78.27}{1.92}
& \score{88.92}{0.33}
& \secondmean{74.23}
\\

& MbaGCN~\cite{He1024963ijcai}
& \score{77.28}{5.13}
& \score{73.98}{2.59}
& \score{70.57}{2.34}
& \score{47.44}{3.49}
& \score{82.36}{1.68}
& \second{50.03}{3.15}
& \score{84.49}{0.58}
& \score{87.79}{0.60}
& \score{76.68}{0.96}
& \score{89.32}{0.24}
& 73.99
\\


& CCMamba-S(graph)
& \second{79.75}{2.40}
& \second{77.42}{4.12}
& \best{73.20}{3.56}
& \best{52.81}{3.78}
& \best{83.46}{2.40}
& \best{52.92}{2.85}
& \score{85.52}{1.10}
& \second{88.12}{0.93}
& \score{76.11}{2.60}
& \best{89.51}{1.87}
& \bestmean{75.88}
\\

& CCMamba-K(graph)
& \best{80.85}{3.36}
& \score{74.62}{1.80}
& \score{68.32}{1.68}
& \second{49.97}{3.50}
& \score{82.38}{0.87}
& \score{45.37}{0.60}
& \score{85.14}{1.08}
& \score{81.51}{1.37}
& \score{71.43}{1.66}
& \score{89.05}{0.40}
& 72.86
\\

\midrule


\multirow{9}*{\rotatebox{90}{\textbf{Hypergraph}}}

& HyperGCN~\cite{hypergcn_neurips19}
& \score{75.53}{2.05}
& \score{73.82}{2.17}
& \score{67.60}{2.38}
& \score{45.87}{4.18}
& \score{76.40}{1.92}
& \score{48.91}{3.66}
& \score{80.24}{1.27}
& \second{86.35}{4.26}
& \score{72.41}{2.04}
& \score{88.35}{0.97}
& 71.55
\\

& HyperGAT~\cite{ding2020more}
& \score{68.51}{12.04}
& \score{70.25}{2.08}
& \score{70.08}{2.38}
& \score{34.67}{2.08}
& \score{71.56}{0.39}
& \score{48.11}{0.16}
& \score{79.82}{0.49}
& \score{85.05}{1.03}
& \score{72.45}{1.83}
& \score{82.87}{0.39}
& 68.34
\\

& UniGNNII~\cite{huang2021unignn}
& \best{82.98}{1.46}
& \score{73.48}{2.68}
& \score{71.20}{2.03}
& \score{47.20}{3.72}
& \score{73.00}{2.98}
& \score{48.75}{3.50}
& \score{80.72}{1.55}
& \best{87.59}{1.73}
& \second{74.79}{3.08}
& \score{88.59}{0.77}
& 72.83
\\

& UniGIN~\cite{huang2021unignn}
& \score{79.23}{4.81}
& \score{71.26}{2.09}
& \score{68.48}{2.17}
& \score{32.69}{1.06}
& \score{73.29}{0.28}
& \score{48.75}{0.43}
& \score{80.36}{0.79}
& \score{84.64}{0.78}
& \score{72.53}{1.09}
& \score{83.08}{0.41}
& 69.43
\\

& UniSAGE~\cite{huang2021unignn}
& \score{78.72}{1.43}
& \score{74.55}{3.76}
& \second{71.60}{4.72}
& \score{34.67}{2.74}
& \score{74.53}{3.81}
& \second{49.70}{0.48}
& \score{80.85}{0.62}
& \score{85.55}{0.76}
& \score{73.78}{1.39}
& \score{83.08}{0.41}
& 70.70
\\

& AllSet~\cite{chienyou}
& \score{74.47}{2.55}
& \best{76.70}{1.97}
& \score{64.40}{2.92}
& \score{47.47}{3.81}
& \score{77.52}{2.38}
& \best{50.02}{3.27}
& \score{81.88}{1.49}
& \score{83.60}{2.83}
& \score{74.31}{3.29}
& \score{89.05}{1.75}
& 71.94
\\

& EDGNN~\cite{jo2021edge}
& \score{80.85}{1.63}
& \score{74.91}{2.26}
& \score{70.40}{2.48}
& \best{49.53}{4.15}
& \best{79.99}{1.78}
& \score{48.38}{3.85}
& \second{83.12}{0.99}
& \score{84.44}{2.04}
& \best{75.03}{3.19}
& \second{89.39}{1.15}
& \secondmean{73.60}
\\


& CCMamba$^\lozenge$-S(hypergraph)
& \score{78.72}{2.10}
& \second{76.67}{2.31}
& \best{72.40}{2.66}
& \score{46.40}{3.92}
& \second{78.52}{1.83}
& \score{49.53}{2.23}
& \best{83.48}{1.05}
& \best{87.59}{3.16}
& \best{75.03}{4.16}
& \best{89.53}{2.63}
& \bestmean{73.79}
\\

& CCMamba$^\lozenge$-K(hypergraph)
& \second{81.70}{4.90}
& \score{73.26}{3.09}
& \score{68.40}{2.42}
& \second{48.32}{2.23}
& \score{64.26}{0.29}
& \score{40.84}{0.73}
& \score{79.59}{0.90}
& \score{82.38}{1.08}
& \score{72.10}{2.23}
& \score{86.37}{0.67}
& 69.72
\\

\midrule


\multirow{10}*{\rotatebox{90}{\textbf{Simplex}}}

& SCCN~\cite{yang2022efficient}
& \second{76.60}{2.06}
& \score{75.63}{1.88}
& \score{69.60}{2.84}
& \score{48.20}{3.43}
& \score{83.06}{1.07}
& \score{50.15}{3.49}
& \score{83.92}{0.75}
& \score{81.24}{3.57}
& \score{69.03}{4.55}
& \score{87.85}{1.92}
& 72.53
\\

& SAN~\cite{lee2022sgat}
& \score{71.38}{5.73}
& \score{71.54}{2.20}
& \score{64.25}{4.27}
& \score{45.35}{2.83}
& \second{84.70}{2.79}
& \score{48.99}{3.41}
& \score{82.84}{2.41}
& \score{66.23}{0.71}
& \score{62.50}{0.94}
& \best{88.74}{2.69}
& 68.65
\\

& SCCNN~\cite{yang2023convolutional}
& \score{70.21}{2.82}
& \score{75.63}{1.97}
& \score{69.20}{3.04}
& \score{47.73}{3.58}
& \score{84.69}{0.98}
& \second{50.33}{2.91}
& \score{83.36}{0.86}
& \score{82.13}{3.23}
& \score{70.59}{4.28}
& \score{87.83}{2.08}
& 72.17
\\

& SCN~\cite{roddenberry2021principled}
& \score{72.34}{2.55}
& \score{75.60}{2.07}
& \score{68.80}{2.74}
& \score{47.00}{3.82}
& \score{84.16}{1.13}
& \score{49.88}{3.23}
& \best{85.44}{0.68}
& \score{81.39}{3.09}
& \score{71.91}{4.17}
& \second{88.70}{1.62}
& 72.52
\\

& TopoSRL~\cite{madhu2023toposrl}
& \score{74.18}{3.52}
& \score{75.02}{2.29}
& \score{69.57}{1.49}
& \score{46.18}{3.51}
& \score{83.27}{2.81}
& \score{46.27}{5.03}
& \score{81.28}{3.11}
& \score{84.66}{2.40}
& \score{72.66}{3.47}
& \score{87.34}{1.08}
& 72.04
\\

& SANN~\cite{gurugubelli2023sann}
& \score{74.29}{1.63}
& \best{77.62}{2.28}
& \second{72.70}{2.16}
& \second{48.97}{1.02}
& \score{84.01}{2.06}
& \best{51.34}{1.72}
& \score{84.73}{0.93}
& \score{82.46}{2.79}
& \score{73.19}{2.11}
& \score{87.26}{0.98}
& \bestmean{73.66}
\\

& RePHINE~\cite{verma2024topological}
& \score{75.45}{2.88}
& \score{72.10}{2.35}
& \best{74.00}{2.65}
& \score{47.22}{3.35}
& \score{82.18}{2.02}
& \score{49.76}{3.23}
& \score{83.96}{0.75}
& \second{85.93}{1.97}
& \second{73.93}{2.85}
& \score{88.61}{0.89}
& 73.31
\\

& TopoMamba~\cite{montagna2025topological}
& \score{75.66}{1.86}
& \second{76.90}{2.63}
& \score{71.89}{0.86}
& \best{49.40}{1.39}
& \score{82.74}{0.43}
& \score{48.22}{1.01}
& \score{81.87}{0.42}
& \best{86.50}{1.03}
& \best{73.96}{1.62}
& \score{88.44}{0.48}
& \secondmean{73.56}
\\


& CCMamba$^\lozenge$-S(simplex)
& \second{76.60}{2.48}
& \score{69.18}{3.15}
& \score{71.20}{2.91}
& \score{42.27}{4.28}
& \best{85.51}{1.24}
& \score{48.90}{3.53}
& \score{81.12}{1.82}
& \score{80.71}{1.56}
& \score{73.27}{2.63}
& \score{87.61}{2.75}
& 71.64
\\

& CCMamba$^\lozenge$-K(simplex)
& \best{77.02}{5.30}
& \score{74.70}{4.47}
& \score{68.24}{3.90}
& \score{48.91}{3.11}
& \score{83.91}{0.47}
& \score{48.42}{0.69}
& \second{85.34}{0.48}
& \score{85.70}{1.01}
& \score{73.16}{2.09}
& \score{88.29}{0.27}
& 73.37
\\

\midrule


\multirow{6}*{\rotatebox{90}{{\textbf{Cellular}}}}

& CCNN~\cite{hajij2020cell}
& \score{74.47}{2.17}
& \score{72.04}{2.76}
& \score{72.00}{1.92}
& \second{49.33}{3.27}
& \score{81.54}{1.33}
& \best{51.07}{2.97}
& \score{84.08}{0.83}
& \score{87.44}{2.28}
& \score{74.07}{3.32}
& \score{88.09}{2.15}
& 73.41
\\

& CCXN~\cite{hajij2020cell}
& \score{76.60}{1.92}
& \score{73.48}{2.57}
& \score{70.80}{2.37}
& \score{46.93}{3.83}
& \score{81.15}{1.46}
& \score{48.24}{3.69}
& \score{83.28}{1.08}
& \score{87.30}{2.44}
& \score{73.95}{3.63}
& \score{88.34}{1.87}
& 73.01
\\ 

& CWN~\cite{bodnar2021weisfeiler}
& \score{82.47}{1.34}
& \score{74.19}{2.27}
& \second{72.40}{2.17}
& \score{49.07}{3.42}
& \score{82.55}{1.27}
& \second{50.99}{3.14}
& \score{84.00}{0.73}
& \score{85.23}{2.77}
& \score{73.47}{3.83}
& \score{87.44}{2.37}
& 74.18
\\

& TopoTune~\cite{papillontopotune}
& \score{78.72}{6.49}
& \score{77.06}{2.84}
& \score{70.00}{2.56}
& \score{48.00}{3.63}
& \score{82.28}{1.51}
& \score{49.48}{3.37}
& \score{80.84}{0.90}
& \score{84.49}{0.66}
& \score{73.86}{1.63}
& \score{72.39}{2.35}
& 71.71
\\
& CCIN~\cite{chen2026weisfeiler}
& \score{83.40}{6.45}
& \score{72.76}{1.88}
& \score{69.92}{1.25}
& \score{39.52}{6.84}
& \score{56.53}{1.05}
& \score{38.57}{1.37}
& \score{77.11}{3.46}
& \score{81.39}{3.56}
& \score{66.22}{2.54}
& \score{82.54}{0.31}
& 66.80   \\


& CCMamba$^\lozenge$-S(cellular)
& \second{85.11}{2.40}
& \second{78.14}{1.68}
& \best{74.81}{1.85}
& \best{50.13}{3.02}
& \best{85.49}{1.72}
& \score{50.34}{2.74}
& \second{84.57}{3.10}
& \second{89.22}{1.50}
& \second{76.95}{2.90}
& \best{89.29}{1.47}
& \bestmean{76.41}
\\

& CCMamba$^\lozenge$-K(cellular)
& \best{87.23}{5.75}
& \best{78.49}{2.76}
& \second{72.40}{2.22}
& \score{49.07}{2.34}
& \second{85.23}{0.10}
& \score{46.92}{0.62}
& \best{84.68}{0.92}
& \best{89.96}{1.86}
& \best{77.79}{2.12}
& \second{88.66}{0.63}
& \secondmean{76.04}
\\
\bottomrule
\end{tabular}

\label{tab:1}
\end{table*}

\subsection{COMPARISON TO STATE-OF-THE-ART METHODS (RQ1)}

\paragraph{\textbf{CCMamba on Graph Benchmarks.}}
We evaluate CCMamba on diverse real-world graph benchmarks. {For graph-origin datasets, we construct hypergraph, simplicial-complex, and cellular-complex representations using K-hop, clique, and cycle lifting, respectively, following~\cite{telyatnikov2024topobenchmarkx}.
Within each topological domain, CCMamba and all baselines share the same lifting procedure and higher-order structures (Appendix~\ref{appdexlifting}).}  For graph classification, we consider TUDatasets~\cite{morris2020tudataset}, including MUTAG, PROTEINS, IMDB-B, and IMDB-M. For node classification, we include Roman-Empire, Amazon-Ratings, and Minesweeper from the Heterophilic Graph Dataset~\cite{platonovcritical}, together with Cora, CiteSeer, and PubMed~\cite{yang2016revisiting}. 
Table~\ref{tab:1} shows that CCMamba-S and CCMamba-K achieve competitive performance across both graph- and node-level tasks.
Under identical cellular-complex settings, CCMamba-K improves over CWN by \textbf{5.77\%} and \textbf{5.80\%} relatively on MUTAG and PROTEINS, respectively.
On the graph domain, CCMamba-S achieves a \textbf{3.20\%} relative improvement over MbaGCN on MUTAG.
For node classification, CCMamba-K (cellular) achieves 89.96\% on Cora and 77.79\% on CiteSeer, while CCMamba-S (cellular) achieves 89.29\% on PubMed.
Notably, the cellular instantiation yields the highest mean accuracy among the four topological variants for CCMamba-S (\textbf{76.41\%}) and CCMamba-K (\textbf{76.04\%}). Moreover, CCMamba-S improves from 79.75\% in the graph domain to 85.11\% in the cellular domain on MUTAG, corresponding to a \textbf{6.72\%} relative improvement of CCMamba-S from graph to cellular structure on MUTAG indicates the benefit of higher-order relations. {Additional analysis of statistical significance between CCmamba and baselines are provided in Appendix~\ref{app:statistical}.}

\begin{table*}[t]
\fontsize{5.5}{6.6}\selectfont
\centering
\caption{
Test accuracy (\%) of CCMamba and baseline methods on
hypergraph benchmarks.
Best results (\textbf{bold}) and second-best scores
(\underline{underlined}). 
} 
\label{tableapp123}
\setlength{\tabcolsep}{1.2pt}

\begin{tabular}{lcccccc|ccc|cc}
\toprule
Model
& \multicolumn{6}{c}{Hypergraph Benchmarks}
& \multicolumn{3}{c}{Citation}
& \multicolumn{2}{c}{Coauthorship} \\
\cmidrule{2-7}
\cmidrule{8-10}
\cmidrule{11-12}

& 20NewsW100 & House & Walmart & Credit & German
& Pokec & Cora & Citeseer & Pubmed & Cora & Dblp \\
\midrule

UniGCN~\cite{huang2021unignn}
& \score{58.00}{1.24}
& \score{47.12}{3.57}
& \score{29.52}{0.29}
& \score{80.33}{0.56}
& \score{69.12}{1.04}
& \score{57.91}{0.44}
& \score{77.90}{0.58}
& \score{73.07}{3.37}
& \score{86.13}{2.70}
& \score{79.69}{2.03}
& \score{90.30}{3.47}
\\

HyperGAT~\cite{ding2020more}
& \score{62.47}{0.48}
& \score{47.05}{3.64}
& \score{29.66}{0.49}
& \score{80.69}{0.44}
& \score{39.71}{0.56}
& \score{57.92}{0.40}
& \score{77.62}{1.12}
& \score{72.37}{2.08}
& \score{86.24}{3.44}
& \second{82.91}{1.77}
& \score{90.95}{2.64}
\\

UniGIN~\cite{huang2021unignn}
& \score{58.89}{1.08}
& \score{49.04}{4.68}
& \score{38.91}{2.05}
& \score{80.67}{0.53}
& \score{67.52}{1.91}
& \score{57.97}{0.69}
& \score{78.49}{2.06}
& \score{71.59}{2.54}
& \score{86.49}{1.25}
& \score{81.21}{2.37}
& \score{90.77}{2.92}
\\

UniSAGE~\cite{huang2021unignn}
& \score{65.64}{2.22}
& \score{48.96}{4.75}
& \score{40.58}{3.33}
& \score{80.54}{0.48}
& \score{67.52}{1.71}
& \score{58.75}{0.49}
& \score{78.17}{3.70}
& \score{71.47}{2.09}
& \score{86.80}{1.34}
& \score{81.18}{2.17}
& \score{91.04}{1.24}
\\

EDGNN~\cite{jo2021edge}
& \score{34.14}{0.84}
& \score{47.19}{3.48}
& \score{39.73}{0.22}
& \score{80.66}{0.49}
& \score{66.72}{2.18}
& \score{59.17}{0.53}
& \score{77.99}{0.82}
& \score{73.67}{2.05}
& \score{78.12}{0.95}
& \score{81.83}{1.46}
& \score{90.32}{0.28}
\\

AllSet~\cite{chienyou}
& \score{80.36}{0.38}
& \score{47.06}{3.50}
& \score{29.92}{0.29}
& \score{80.13}{0.54}
& \score{69.36}{1.69}
& \score{58.61}{0.56}
& \score{76.81}{3.77}
& \score{71.76}{1.95}
& \score{87.14}{4.32}
& \score{81.98}{2.32}
& \second{91.40}{2.93}
\\

DPHGNN~\cite{saxena2024dphgnn}
& \score{80.45}{0.18}
& \score{50.46}{4.84}
& \second{42.31}{0.11}
& \score{80.76}{0.57}
& \score{69.60}{0.98}
& \score{58.90}{1.15}
& \second{81.73}{1.53}
& \score{71.98}{1.54}
& \score{86.75}{0.68}
& \score{77.20}{0.57}
& \score{90.45}{0.15}
\\

EDHNN~\cite{wang2022equivariant}
& \score{80.62}{0.04}
& \score{51.81}{1.64}
& \score{33.74}{1.30}
& \score{80.83}{0.65}
& \score{70.27}{1.24}
& \score{59.07}{0.93}
& \score{81.49}{1.30}
& \score{71.45}{1.06}
& \score{86.77}{0.48}
& \score{77.70}{1.11}
& \score{91.30}{0.16}
\\

HJRL~\cite{yan2024hypergraph}
& \score{80.88}{0.22}
& \score{48.50}{3.49}
& \score{29.69}{0.20}
& \score{80.88}{0.60}
& \score{69.47}{0.94}
& \score{59.82}{0.21}
& \score{81.63}{2.37}
& \score{71.62}{1.81}
& \score{86.61}{0.34}
& \score{77.31}{0.97}
& \score{90.83}{0.15}
\\

SheafHyperGNN~\cite{duta2023sheaf}
& \score{80.55}{0.09}
& \score{51.91}{1.78}
& \score{33.92}{1.36}
& \score{80.79}{0.58}
& \score{70.19}{1.17}
& \score{59.04}{0.74}
& \score{81.54}{1.38}
& \score{71.92}{1.33}
& \score{86.85}{0.39}
& \score{77.63}{1.05}
& \score{91.26}{0.21}
\\

TMPHN~\cite{wang2024t}
& \score{80.78}{0.31}
& \score{48.23}{3.41}
& \score{29.75}{0.24}
& \score{80.85}{0.54}
& \score{69.33}{1.05}
& \score{59.76}{0.26}
& \score{81.58}{2.41}
& \score{71.55}{1.74}
& \score{86.57}{0.42}
& \score{77.14}{1.03}
& \score{90.92}{0.24}
\\

TFHNN~\cite{tang2025training}
& \score{80.66}{0.21}
& \score{48.37}{3.56}
& \score{29.81}{0.17}
& \score{80.84}{0.53}
& \score{69.87}{0.82}
& \score{59.58}{0.65}
& \score{79.03}{1.03}
& \score{72.10}{1.72}
& \score{86.96}{0.75}
& \score{76.71}{0.35}
& \score{90.49}{0.13}
\\

\midrule



{CCMamba-S(hypergraph)}
& \second{81.47}{0.31}
& \second{54.49}{4.66}
& \best{42.78}{1.47}
& \best{81.35}{0.42}
& \second{71.60}{1.45}
& \second{60.05}{1.01}
& \best{83.65}{1.58}
& \second{73.79}{3.18}
& \second{87.28}{1.61}
& \best{84.34}{2.40}
& \best{91.84}{1.58}
\\

{CCMamba-K(hypergraph)}
& \best{82.09}{0.63}
& \best{54.80}{4.77}
& \score{41.35}{1.62}
& \second{80.92}{0.40}
& \best{72.80}{2.71}
& \best{60.40}{0.58}
& \score{79.04}{1.00}
& \best{73.91}{2.19}
& \best{87.32}{0.57}
& \score{75.04}{0.97}
& \score{85.34}{0.26}
\\

\bottomrule
\end{tabular}
\end{table*}

\paragraph{\textbf{CCMamba on Hypergraph Benchmarks}} We use native hypergraph benchmarks, including citation networks and co-authorship networks~\cite{huang2021unignn} and Deep Hypergraph Benchmarks DHG-Bench~\cite{li2026dhgbench}. Compared to the hypergraph baselines, 
Table~\ref{tableapp123} shows that CCMamba achieves competitive accuracy.
On general hypergraph datasets, CCMamba-K improves over the strongest baselines by
{5.57\%} on House (54.80\% vs.\ 51.91\%) and {3.60\%} on German
(72.80\% vs.\ 70.27\%), while CCMamba-S reaches 86.64\% on Actor, yielding a
 {1.57\%} relative gain over HJRL. On citation networks, CCMamba-K obtains the best results
on CiteSeer (73.91\%) and PubMed (87.32\%). On co-authorship benchmarks, CCMamba-S achieves
84.34\% on Cora and 91.84\% on DBLP, including a {1.73\%} relative improvement on Cora
over the strongest baseline. These results show competitive mean performance across heterogeneous hypergraph benchmarks.

\begin{wraptable}{r}{0.58\textwidth} 
\fontsize{5.5}{6.6}\selectfont
\centering
\vspace{-12pt}
\caption{Test performance of CCMamba on native higher-order benchmarks.}
\setlength{\belowcaptionskip}{-5pt}
\setlength{\tabcolsep}{0.9pt}

\begin{tabular}{clcc|c|cc}
\toprule

& \multicolumn{2}{c}{\makecell{MANTRA \\ name} }
& \multicolumn{1}{c|}{\makecell{MANTRA \\ genus} }
& \multicolumn{1}{c|}{Pm25cc} 
& \multicolumn{2}{c}{Manifold40} \\

\cmidrule{2-3}
\cmidrule{4-4}
\cmidrule{5-6}

& 
& Accuracy 
& Accuracy 
& MAE 
& Accuracy 
& AUROC \\

\midrule
\multirow{5}*{\rotatebox{90}{{\textbf{Simplex}}}} &
SCN~\cite{roddenberry2021principled}
& \score{31.08}{2.20}
& \score{35.96}{5.45}
& \second{1.337}{0.052}
& \best{65.50}{2.24}
& \second{96.52}{0.36}
\\

&SCCN~\cite{yang2022efficient}
& \score{32.53}{1.87}
& \score{31.08}{2.20}
& \score{1.370}{0.055}
& \score{64.80}{1.75}
& \best{96.61}{0.46}
\\
&
SCCNN~\cite{yang2023convolutional}
& \score{61.40}{3.58}
& \score{31.60}{3.78}
& \score{1.383}{0.021}
& \score{63.08}{2.37}
& \score{96.27}{0.40}
\\
&
CCMamba-S(simplex)
& \second{91.20}{2.49}
& \second{87.80}{4.15}
& \best{1.332}{0.051}
& \score{61.50}{5.40}
& \score{96.33}{1.14}
\\
&
CCMamba-K(simplex)
& \best{91.34}{1.92}
& \best{93.02}{2.04}
& \score{1.3525}{0.042}
& \second{65.42}{1.37}
& \score{96.49}{0.36}
\\

\midrule
\multirow{5}*{\rotatebox{90}{{\textbf{Cellular}}}} 
&
CAN~\cite{ballester2024attending}
& \score{62.40}{13.23}
& \score{55.80}{7.03}
& \second{1.330}{0.052}
& \score{63.60}{2.16}
& \second{97.01}{0.17}
\\

&
CCXN~\cite{hajij2020cell} 
& \score{71.20}{16.98}
& \score{77.04}{5.61}
& \score{1.374}{0.050}
& \score{62.10}{3.27}
& \score{96.30}{0.51}
\\

&
CWN~\cite{bodnar2021weisfeiler}
& \score{31.40}{3.58}
& \score{31.60}{3.78}
& \score{1.349}{0.056}
& \best{66.20}{5.63}
& \score{96.49}{0.57}
\\

&
CCCN~\cite{papillontopotune}
& \score{43.60}{19.86}
& \score{40.20}{9.93}
& \score{1.361}{0.060}
& \score{62.60}{3.27}
& \score{96.65}{0.30}
\\

&
TopoTune~\cite{papillontopotune}
& \score{32.47}{2.61}
& \score{31.30}{2.49}
& \score{1.368}{0.058}
& \score{54.70}{2.14}
& \score{94.60}{0.51}
\\

&
CCMamba-S(cellular)
& \second{81.60}{4.10}
& \second{79.40}{6.39}
& \best{1.327}{0.054}
& \score{62.00}{2.32}
& \best{97.14}{0.58}
\\

&
CCMamba-K(cellular)
& \best{88.24}{6.35}
& \best{87.19}{4.58}
& \score{1.362}{0.067}
& \second{64.21}{2.07}
& \score{96.22}{0.63}
\\

\bottomrule
\end{tabular}
\end{wraptable}
\paragraph{\textbf{CCMamba on Native Higher-Order Benchmarks.}}
We also evaluate CCMamba on MANTRA 2-$\mathcal{M}$~\cite{ballester2025mantra}, 
Manifold40~\cite{hu2022subdivision}, both constructed from combinatorial 
triangulations of 2-manifolds, and Pm25cc, a combinatorial-complex 
benchmark~\cite{battiloro2024n}.
On the MANTRA name and genus classification tasks, the simplicial variant 
of CCMamba-K achieves the highest accuracies among the evaluated methods, 
at 91.34\% and 93.02\%, respectively. On Pm25cc, CCMamba-S obtains the numerically lowest MAE of 1.327, comparable to CAN at 1.330. These results 
show that CCMamba demonstrates applicability to native higher-order structures beyond graph-lifted benchmarks and remains competitive across both simplicial 
and combinatorial-complex domains.

\subsection{ABLATION STUDY (RQ2)}

\begin{wrapfigure}{r}{0.32\textwidth} 
\fontsize{5}{6}\selectfont 
\vspace{-12pt}
\centering
\includegraphics[width=1\linewidth]{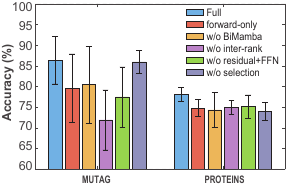}
\setlength{\abovecaptionskip}{-2pt}
\setlength{\belowcaptionskip}{-2pt}
\caption{Components ablation}
\end{wrapfigure}

\paragraph{Ablation of CCMamba-S Components}
We ablate the main components of CCMamba-S in the cellular setting.
Removing these components generally reduces predictive accuracy. 
\textbf{(1) Forward-only scan.} Replacing bidirectional scanning with a single forward scan lowers accuracy by 6.81\% on MUTAG and 3.37 on PROTEINS.
\textbf{(2) w/o BiMamba.} Removing the BiMamba module reduces 5.95 and 3.80\%, respectively.
\textbf{(3) w/o inter-rank.} Without cross-rank interaction, MUTAG accuracy falls by 14.47\%, the largest drop observed on this dataset.
\textbf{(4) w/o residual+FFN.} Removing the refinement block costs 8.93 and 3.01\% on MUTAG and PROTEINS. 
\textbf{(5) w/o selection.} Disabling the selective parameterization reduces PROTEINS accuracy by
4.16\%, the largest drop among the evaluated CCMamba-S
components on this dataset. 

\begin{figure}[htbp]
 \centering
 \includegraphics[width=1\linewidth]{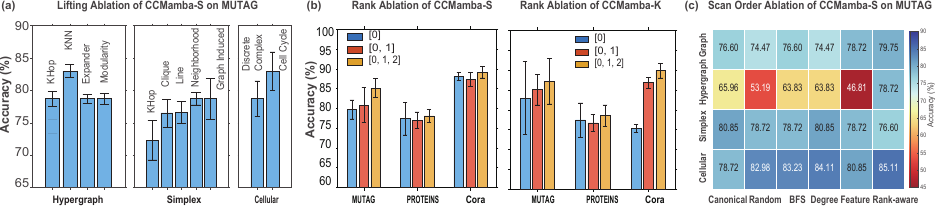}
 \setlength{\belowcaptionskip}{-5pt}
 \caption{Ablation Studies. (a) Lifting function (graph to hypergraph, simplex and cellular) on CCMamba-S, (b)Input rank on CCMamba-S, CCMamba-K, (c)Input cell order of CCMamba-S.}
 \label{fig:ablation02}
\end{figure}

\paragraph{Structural Ablations of CCMamba}
We further examine the effects of lifting strategy, input ranks, and
cell ordering.
\textbf{(a) Lifting function.} On MUTAG, the optimal lifting strategy varies across structural domains. For hypergraphs, KNN lifting improves accuracy from $78.72\%$ (KHop) to $82.98\%$ ($+5.41\%$ relative). For simplicial complexes, Neighborhood Complex and Graph-Induced lifting both achieve $78.72\%$, outperforming the default Clique lifting ($76.60\%$) by $2.77\%$ relative. For cellular complexes, Cell Cycle lifting increases accuracy from $78.72\%$ (Discrete Complex) to $85.11\%$ ($+8.12\%$ relative). These results highlight the domain-dependent impact of higher-order lifting strategies.
\textbf{(b) Input ranks.} Incorporating higher-order ranks benefits both CCMamba-S and CCMamba-K in the cellular domain: ranks $[0,1]$ yield a $+6.71\%$ gain over $[0]$ alone on MUTAG, and ranks $[0,1,2]$ achieve the best results on Cora ($89.22\%$) and CiteSeer ($76.95\%$).
\textbf{(c) Scan order.} For CCMamba-S, rank-aware ordering performs best on graphs, hypergraphs, and cellular complexes ($79.75\%$, $78.72\%$, and $85.11\%$, respectively). In the simplicial setting, canonical or
degree-based ordering performs better. Moreover, we further conduct kernel feature sensitivity analyses, keeping incidence lifting and structural support fixed. These experiments examine the effects of different kernel feature maps, and feature dimensions (Appendix~\ref{ab:kernel}).







\begin{wraptable}{r}{0.43\textwidth}
\centering
\fontsize{5.5}{6.6}\selectfont
\setlength{\tabcolsep}{2pt}
\vspace{-12pt}
\caption{Matched mixer ablation.}
\label{tab:matched_mixer_comparison}
\begin{tabular}{lcccc}
\toprule
Model & MUTAG & PROTEINS & Cora & CiteSeer \\
\midrule


Gated-Incidence-MP
& \score{84.30}{3.16}
& \second{77.70}{3.09}
& \score{86.53}{1.12}
& \second{75.50}{2.13} \\

Incidence-Softmax
& \score{84.15}{3.81}
& \score{73.05}{2.58}
& \second{87.74}{1.03}
& \score{75.41}{2.33} \\

Incidence-Kernel-Attn
& \second{84.85}{3.42}
& \score{75.99}{2.18}
& \score{86.77}{1.44}
& \score{74.31}{2.43} \\

Incidence-GSSC
& \score{82.98}{4.02}
& \score{74.84}{3.10}
& \score{86.91}{1.15}
& \score{74.65}{2.13} \\

CCMamba-K
& \best{87.23}{5.75}
& \best{78.49}{2.76}
& \best{89.96}{1.86}
& \best{77.79}{2.12} \\

\bottomrule
\end{tabular}
\end{wraptable}
\paragraph{Ablation of Structural Mixer} 
To isolate the impact of the proposed mixing operator , we compare CCMamba-K against four alternative mixers under identical protocols. We compare ordinary incidence-based gated message passing (Gated-Incidence-MP), normalized softmax attention (Incidence-Softmax), factorized kernel attention (Incidence-Kernel-Attn), and factorized spectral kernel aggregation (Incidence-GSSC). Table~\ref{tab:matched_mixer_comparison} reports CCMamba-K achieves the highest mean test accuracy across all four datasets, reaching 87.23\% on MUTAG, PROTEINS. Compared with the strongest baseline mixer, CCMamba-K achieves notable improvements. These results confirm that the performance gains stem from structural mixing design.

\paragraph{Permutation Equivariance.}
We evaluate permutation equivariance on MUTAG under 100 rank-preserving random permutations, with cell features and incidence operators permuted. The relative 
\begin{wraptable}{r}{0.49\textwidth} 
\centering
\fontsize{5.5}{6.6}\selectfont
\setlength{\tabcolsep}{1pt}
\vspace{-12pt}
\caption{Permutation sensitivity on MUTAG}
\label{ab:permut}
\begin{tabular}{lccc}
\toprule
Model & Rank-0 $\epsilon_{\mathrm{eq}}$
& Rank-1 $\epsilon_{\mathrm{eq}}$
& Prediction gap \\
\midrule
GAT
& \score{1.92$e^{-7}$}{6.64$e^{-8}$}
& --
& \score{3.71$e^{-7}$}{2.51$e^{-7}$} \\
GSSC 
& \score{4.07$e^{-6}$}{2.38$e^{-7}$}
& \score{1.47$e^{-6}$}{3.37$e^{-7}$}
& \score{5.11$e^{-6}$}{4.24$e^{-7}$} \\
TopoTune
& \score{3.46$e^{-6}$}{1.80$e^{-6}$}
& \score{0}{0}
& \score{4.61$e^{-6}$}{3.27$e^{-6}$} \\
Graph Mamba
& \score{1.07}{0.18}
& \score{0.58}{0.16}
& \score{1.10}{0.90} \\
TopoMamba  & \score{2.61$e^{-8}$}{1.16$e^{-8}$}
& \score{2.69$e^{-8}$}{9.41$e^{-9}$}
& \score{6.00$e^{-8}$}{5.73$e^{-8}$} \\
CCMamba-S
& \score{1.22}{0.16}
& \score{0.80}{0.13}
& \score{3.59}{0.94} \\
CCMamba-K
& \score{1.24e$^{-6}$}{1.37$e^{-7}$}
& \score{8.70e$^{-6}$}{1.05$e^{-7}$}
& \score{2.01e$^{-6}$}{1.77$e^{-7}$} \\
\bottomrule
\end{tabular}
\end{wraptable} 
{equivariance error~\cite{hutchinson2021lietransformer,garcia2021n} at rank $k$ is defined as}
\begin{equation} \small
\epsilon_{\mathrm{eq}}^{(k)}
=
\frac{
\left\|
F_k(\mathbf P\mathbf X,\mathbf P\mathcal I\mathbf P^\top)
-
\mathbf P_k F_k(\mathbf X,\mathcal I)
\right\|_F
}{
\left\|F_k(\mathbf X,\mathcal I)\right\|_F+\varepsilon
},
\end{equation}
{where $\mathbf P$=$\mathrm{diag}(\mathbf P_0,\ldots,\mathbf P_K)$. Table~\ref{ab:permut} compares GAT~\cite{vaswani2017attention}, Graph Mamba~\cite{wang2024graph}, GSSC~\cite{huang2024can}, and TopoTune~\cite{papillontopotune},, CCMamba-K maintains equivariance errors on the order of $10^{-6}$, comparable to permutation-equivariant baselines. In contrast, CCMamba-S exhibits rank-0 and rank-1 errors of $1.22$ and $0.80$, respectively, with a prediction gap of $3.59$. These results confirm the permutation robustness of CCMamba-K and the ordering sensitivity of CCMamba-S.}

\subsection{Parameter Sensitivity Analysis (RQ3)}
\begin{figure}[htbp]
\centering
\includegraphics[width=1\linewidth]{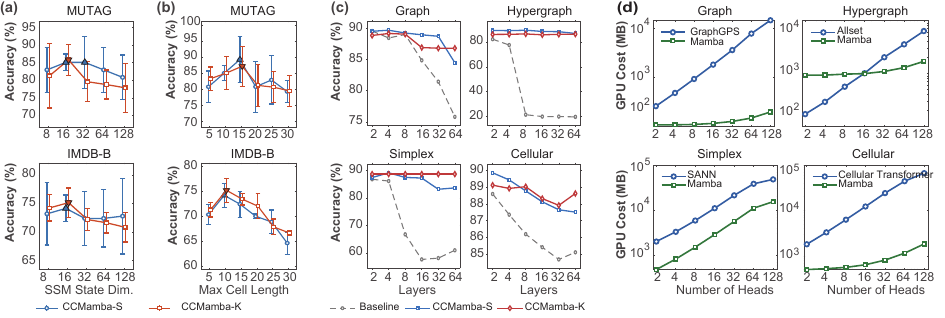}
\caption{Hyperparameter Studies. (a) Latent dimension of SSM state, (b) maximum cell length, (c) Depth of model layer, and (d) Different heads of CCMamba-S and attention's variants.}
\label{fig:param_sensitivity}
\end{figure}

Figure~\ref{fig:param_sensitivity} examines the sensitivity of CCMamba along four axes.
\textbf{(1) Internal dimension.} For CCMamba-S, this corresponds to the SSM state dimension $d_{\mathrm{state}}$, whereas for CCMamba-K it corresponds to the
kernel feature dimension $r$. On MUTAG, both variants perform best at dimension=$16$.
\textbf{(2) Maximum cell length $S$.} MUTAG attains its best accuracy at $S=15$, whereas IMDB-B peaks at $S=10$ and degrades at $S=30$, suggesting a trade-off between incorporating broader higher-order structure and introducing less informative lifted cells.
\textbf{(3) Model depth.} As the number of layers increases from 2 to 64 on PubMed, HyperGCN and SCCN deteriorate sharply, whereas both CCMamba variants maintain stable accuracy, suggesting strong resilience to over-smoothing.
\textbf{(4) Scale.} The memory footprint of attention-based models grows rapidly with the number of heads, while Mamba scales more efficiently across graph, hypergraph, simplicial, and cellular domains.

\subsection{EFFICIENCY STUDY (RQ4)}

\begin{wrapfigure}{r}{0.45\textwidth} 
\vspace{-12pt}
\centering
\setlength{\belowcaptionskip}{-12pt}
\includegraphics[width=1\linewidth]{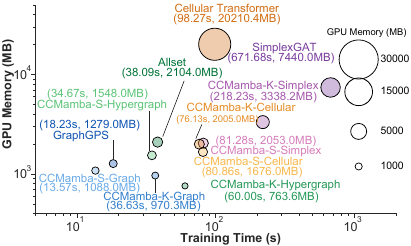}
\caption{GPU Memory (MB) and Training Time (s) on Proteins dataset.}
 \label{fig05}
\end{wrapfigure}
Figure~\ref{fig05} compares the training time and peak GPU memory of
CCMamba-S and CCMamba-K with domain-specific baselines across graph,
hypergraph, simplicial, and cellular representations. CCMamba-S is generally faster due to fused selective scans; on the simplicial
representation, it reduces training time by $87.9\%$ and peak memory by
$72.4\%$ relative to SimplexGAT. CCMamba-K instead performs
incidence-supported factorized kernel aggregation. On the same representation, 
it requires $218.23\,s$ and $3{,}338.2\,MB$, compared with $671.68\,s$ and
$7{,}440\,MB$ for SimplexGAT. It also uses less peak memory than the evaluated
hypergraph and cellular baselines, although its runtime advantage is not
uniform across domains.

\section{Conclusion}
\label{sec05}

{CCMamba explores two complementary approaches to structured mixing on multi-rank combinatorial complexes. A key limitation is the trade-off between sequential efficiency and structural symmetry. CCMamba-S retains selective state-space recurrence and efficient scanning but depends on a non-canonical rank-aware ordering. In contrast, CCMamba-K achieves permutation equivariance through incidence-defined structural mixing, but does not retain the selective SSM recurrence. Moreover, its direct interactions are restricted to incidence-defined neighborhoods, requiring multiple layers to propagate information between more distant cells. Designing permutation-equivariant selective state-space operators while preserving efficient sequential computation remains an important direction for future research.}
Our evaluation also relies partly on higher-order structures obtained through lifting across graph, hypergraph, simplicial, and cellular domains. Although we additionally include native higher-order benchmarks, broader native combinatorial-complex datasets are still needed to assess generalization across more diverse incidence structures. 
The theoretical characterization of CCMamba-K is established under sufficient assumptions on the kernel, aggregation, and update functions. These assumptions describe an idealized setting rather than every practical implementation. An open question is how far they can be relaxed while preserving the same structural guarantees.

\subsubsection*{Acknowledgments}
This work was supported by the National Key R\&D Program of China under Grant No. G2025YFF0524100, the Jiangsu Provincial Scientific Research Center of Applied Mathematics under Grant No. BK20233002, the Fundamental Research Funds for the Central Universities, the Basic Research Program of Jiangsu under Grant Nos. BK20253018, BK20253020 and BK20263028, and the National Natural Science Foundation of China under Grant Nos. 62233004, 62273090, 62673129, and T2541017. This work was partially supported by the Southeast University Kunpeng \& Ascend Center of Cultivation and the Network and Information Center of Southeast University (Huawei Ascend 910B, 64\,GB NPUs).

\subsubsection*{LLM Usage Statement} 
In preparing this manuscript, LLM was used as a general-purpose assistive tool. Its application was confined to the final stages of writing, specifically for minor polishing and refinement of the English prose to improve clarity and readability. The LLM did not contribute to the research ideation, experimental methodology, data analysis, or the generation of results and conclusions in this work.

\bibliography{iclr2027_conference}

@inproceedings{huang2021unignn,
  title={UniGNN: a Unified Framework for Graph and Hypergraph Neural Networks},
  author={Huang, Jing and Yang, Jie},
  booktitle={International Joint Conference on Artificial Intelligence},
  year={2021} 
}

@article{garcia2021n,
  title={E (n) equivariant normalizing flows},
  author={Garcia Satorras, Victor and Hoogeboom, Emiel and Fuchs, Fabian and Posner, Ingmar and Welling, Max},
  journal={Advances in Neural Information Processing Systems},
  volume={34},
  pages={4181--4192},
  year={2021}
}

@inproceedings{hutchinson2021lietransformer,
  title={Lietransformer: Equivariant self-attention for lie groups},
  author={Hutchinson, Michael J and Le Lan, Charline and Zaidi, Sheheryar and Dupont, Emilien and Teh, Yee Whye and Kim, Hyunjik},
  booktitle={International conference on machine learning},
  pages={4533--4543},
  year={2021},
  organization={PMLR}
}

@inproceedings{shao2026uniform,
  title={From Uniform to Learned Graph Priors: Diffusion for Structure Discovery},
  author={Shao, Qi and Guo, Hao and Chen, Jiawen and Chen, Duxin and Yu, Wenwu},
  booktitle={Proceedings of the 32nd ACM SIGKDD Conference on Knowledge Discovery and Data Mining V. 2},
  pages={4151--4162},
  year={2026}
}

@article{chen2026dualhnie,
  title={DualHNIE: Dual-Channel Hypergraph Learning for Node Importance Estimation in Heterogeneous Knowledge Graphs},
  author={Chen, Jiawen and He, Yanyan and Shao, Qi and Wei, Mengli and Chen, Duxin and Yu, Wenwu and Zhao, Yanlong},
  journal={IEEE Transactions on Artificial Intelligence},
  year={2026},
  publisher={IEEE}
}

@inproceedings{
yi2026causalcompass,
title={CausalCompass: Evaluating the Robustness of Time-Series Causal Discovery in Misspecified Scenarios},
author={Huiyang Yi and Xiaojian Shen and Yonggang Wu and Duxin Chen and He Wang and Wenwu Yu},
booktitle={The Fortieth Annual Conference on Neural Information Processing Systems Evaluations and Datasets Track},
year={2026} 
}

@inproceedings{liu2024hypergraph,
  title={Hypergraph transformer for semi-supervised classification},
  author={Liu, Zexi and Tang, Bohan and Ye, Ziyuan and Dong, Xiaowen and Chen, Siheng and Wang, Yanfeng},
  booktitle={ICASSP 2024-2024 IEEE International Conference on Acoustics, Speech and Signal Processing (ICASSP)},
  pages={7515--7519},
  year={2024},
  organization={IEEE}
}

@article{bai2021hypergraph,
  title={Hypergraph convolution and hypergraph attention},
  author={Bai, Song and Zhang, Feihu and Torr, Philip HS},
  journal={Pattern Recognition},
  volume={110},
  pages={107637},
  year={2021},
  publisher={Elsevier}
}

@article{chen2025investigating,
  title={Investigating Hypernode Classification of Complex Systems Based on High-order Graph Neural Networks},
  author={Chen, Jiawen and He, Yanyan and Chen, Duxin and Yu, Wenwu},
  journal={Guidance, Navigation and Control},
  volume={5},
  number={01},
  pages={57--69},
  year={2025},
  publisher={World Scientific}
}

@article{he2024nhce,
  title={NHCE: a neural high-order causal entropy algorithm for disentangling coupling dynamics},
  author={He, Yanyan and Kang, Mingyu and Chen, Duxin and Yu, Wenwu},
  journal={IEEE Transactions on Network Science and Engineering},
  volume={11},
  number={6},
  pages={5930--5942},
  year={2024},
  publisher={IEEE}
}

@article{chang2025anhp,
  title={ANHP: Adaptive Neural Hawkes Processes for Causal Structure Learning on Event Sequences},
  author={Chang, Yongjian and Chen, Duxin and Cai, Yujin and Yu, Wenwu},
  journal={IEEE Internet of Things Journal},
  year={2025},
  publisher={IEEE}
}

@article{dong2020hnhn,
  title={Hnhn: Hypergraph networks with hyperedge neurons},
  author={Dong, Yihe and Sawin, Will and Bengio, Yoshua},
  journal={arXiv preprint arXiv:2006.12278},
  year={2020}
}

@article{demvsar2006statistical,
  title={Statistical comparisons of classifiers over multiple data sets},
  author={Dem{\v{s}}ar, Janez},
  journal={Journal of Machine learning research},
  volume={7},
  number={Jan},
  pages={1--30},
  year={2006}
}

@article{chen2026weisfeiler,
  title={Weisfeiler Lehman Test on Combinatorial Complexes: Generalized Expressive Power of Topological Neural Networks},
  author={Chen, Jiawen and Shao, Qi and Ge, Zhiqiang and Chen, Duxin and Yu, Wenwu},
  journal={arXiv preprint arXiv:2605.00725},
  year={2026}
}

@inproceedings{li2023s,
  title={What's behind the mask: Understanding masked graph modeling for graph autoencoders},
  author={Li, Jintang and Wu, Ruofan and Sun, Wangbin and Chen, Liang and Tian, Sheng and Zhu, Liang and Meng, Changhua and Zheng, Zibin and Wang, Weiqiang},
  booktitle={Proceedings of the 29th ACM SIGKDD conference on knowledge discovery and data mining},
  pages={1268--1279},
  year={2023}
}

@inproceedings{wu2019simplifying,
  title={Simplifying graph convolutional networks},
  author={Wu, Felix and Souza, Amauri and Zhang, Tianyi and Fifty, Christopher and Yu, Tao and Weinberger, Kilian},
  booktitle={International conference on machine learning},
  pages={6861--6871},
  year={2019},
  organization={Pmlr}
}

@article{hamilton2017inductive,
  title={Inductive representation learning on large graphs},
  author={Hamilton, Will and Ying, Zhitao and Leskovec, Jure},
  journal={Advances in neural information processing systems},
  volume={30},
  year={2017}
}

@inproceedings{
ballester2025mantra,
title={{MANTRA}: The Manifold Triangulations Assemblage},
author={Rub{\'e}n Ballester and Ernst R{\"o}ell and Daniel Bin Schmid and Mathieu Alain and Sergio Escalera and Carles Casacuberta and Bastian Rieck},
booktitle={The Thirteenth International Conference on Learning Representations},
year={2025} 
}

@InProceedings{pmlr-v235-papamarkou24a,
  title = 	 {Position: Topological Deep Learning is the New Frontier for Relational Learning},
  author =       {Papamarkou, Theodore and Birdal, Tolga and Bronstein, Michael M. and Carlsson, Gunnar E. and Curry, Justin and Gao, Yue and Hajij, Mustafa and Kwitt, Roland and Lio, Pietro and Di Lorenzo, Paolo and Maroulas, Vasileios and Miolane, Nina and Nasrin, Farzana and Natesan Ramamurthy, Karthikeyan and Rieck, Bastian and Scardapane, Simone and Schaub, Michael T and Veli\v{c}kovi\'{c}, Petar and Wang, Bei and Wang, Yusu and Wei, Guowei and Zamzmi, Ghada},
  booktitle = 	 {International Conference on Machine Learning},
  pages = 	 {39529--39555},
  year = 	 {2024},
  editor = 	 {Salakhutdinov, Ruslan and Kolter, Zico and Heller, Katherine and Weller, Adrian and Oliver, Nuria and Scarlett, Jonathan and Berkenkamp, Felix},
  volume = 	 {235} 
}

@inproceedings{lecha2025higher,
  title={Higher-order topological directionality and directed simplicial neural networks},
  author={Lecha, Manuel and Cavallo, Andrea and Dominici, Francesca and Isufi, Elvin and Battiloro, Claudio},
  booktitle={ICASSP 2025-2025 IEEE International Conference on Acoustics, Speech and Signal Processing (ICASSP)},
  pages={1--5},
  year={2025},
  organization={IEEE}
}

@article{bodnar2021weisfeiler,
  title={Weisfeiler and lehman go cellular: Cw networks},
  author={Bodnar, Cristian and Frasca, Fabrizio and Otter, Nina and Wang, Yuguang and Lio, Pietro and Montufar, Guido F and Bronstein, Michael},
  journal={Advances in Neural Information Processing Systems },
  volume={34},
  pages={2625--2640},
  year={2021}
}

@inproceedings{hajij2020cell,
  title        = {Cell Complex Neural Networks},
  author       = {Hajij and Istvan and Zamzmi},
  booktitle    = {Topological Data Analysis and Beyond Workshop at NeurIPS 2020},
  year         = {2020}
}

@inproceedings{morris2020tudataset,
  title={TUDataset: A collection of benchmark datasets for learning with graphs},
  author={Morris, Christopher and Kriege, Nils Morten and Bause, Franka and Kersting, Kristian and Mutzel, Petra and Neumann, Marion},
  booktitle={International Conference on Machine Learning 2020 Workshop on Graph Representation Learning and Beyond},
  year={2020}
}

@article{jo2021edge,
  title={Edge representation learning with hypergraphs},
  author={Jo, Jaehyeong and Baek, Jinheon and Lee, Seul and Kim, Dongki and Kang, Minki and Hwang, Sung Ju},
  journal={Advances in Neural Information Processing Systems },
  volume={34},
  pages={7534--7546},
  year={2021}
}

@inproceedings{chienyou,
  title={You are AllSet: A Multiset Function Framework for Hypergraph Neural Networks},
  author={Chien, Eli and Pan, Chao and Peng, Jianhao and Milenkovic, Olgica},
  booktitle={International Conference on Learning Representations},
   year={2021}
}

@inproceedings{
vaswani2017attention,
title={Graph Attention Networks},
author={Petar Veličković and Guillem Cucurull and Arantxa Casanova and Adriana Romero and Pietro Liò and Yoshua Bengio},
booktitle={International Conference on Learning Representations},
year={2018}
}

@article{kipf2016semi,
  title={Semi-supervised classification with graph convolutional networks},
  author={Kipf, TN},
  journal={arXiv preprint arXiv:1609.02907},
  year={2016}
}

@article{liu2025graph,
  title={Graph foundation models: Concepts, opportunities and challenges},
  author={Liu, Jiawei and Yang, Cheng and Lu, Zhiyuan and Chen, Junze and Li, Yibo and Zhang, Mengmei and Bai, Ting and Fang, Yuan and Sun, Lichao and Yu, Philip S and others},
  journal={IEEE Transactions on Pattern Analysis and Machine Intelligence},
  year={2025},
  publisher={IEEE}
}

@inproceedings{
franco2026differentiable,
title={Differentiable Lifting for Topological Neural Networks},
author={Jorge Luiz Franco and Gabriel Duarte and Alexander V Nikitin and Moacir A Ponti and Diego Mesquita and Amauri H Souza},
booktitle={International Conference on Learning Representations},
year={2026} 
}

@inproceedings{
lahoti2026mamba,
title={Mamba-3: Improved Sequence Modeling using State Space Principles},
author={Aakash Lahoti and Kevin Li and Berlin Chen and Caitlin Wang and Aviv Bick and J Zico Kolter and Tri Dao and Albert Gu},
booktitle={International Conference on Learning Representations},
year={2026} 
}

@inproceedings{eitantopological,
  title={Topological Blindspots: Understanding and Extending Topological Deep Learning Through the Lens of Expressivity},
  author={Eitan, Yam and Gelberg, Yoav and Bar-Shalom, Guy and Frasca, Fabrizio and Bronstein, Michael M and Maron, Haggai},
  booktitle={International Conference on Learning Representations},
  year={2025}
}

@inproceedings{
akbari2026the,
title={The Logical Expressiveness of Topological Neural Networks},
author={Amirreza Akbari and Amauri H Souza and Vikas K Garg},
booktitle={International Conference on Learning Representations},
year={2026}  
}

@article{gao2020hypergraph,
  title={Hypergraph learning: Methods and practices},
  author={Gao, Yue and Zhang, Zizhao and Lin, Haojie and Zhao, Xibin and Du, Shaoyi and Zou, Changqing},
  journal={IEEE Transactions on Pattern Analysis and Machine Intelligence},
  volume={44},
  number={5},
  pages={2548--2566},
  year={2020},
  publisher={IEEE}
}

@article{wu2023simplicial,
  title={Simplicial complex neural networks},
  author={Wu, Hanrui and Yip, Andy and Long, Jinyi and Zhang, Jia and Ng, Michael K},
  journal={IEEE Transactions on Pattern Analysis and Machine Intelligence},
  volume={46},
  number={1},
  pages={561--575},
  year={2023},
  publisher={IEEE}
}

@inproceedings{yang2022efficient,
  title={Efficient representation learning for higher-order data with simplicial complexes},
  author={Yang, Ruochen and Sala, Frederic and Bogdan, Paul},
  booktitle={Learning on Graphs Conference},
  pages={13--1},
  year={2022},
  organization={PMLR}
}

@inproceedings{platonovcritical,
  title={A critical look at the evaluation of GNNs under heterophily: Are we really making progress?},
  author={Platonov, Oleg and Kuznedelev, Denis and Diskin, Michael and Babenko, Artem and Prokhorenkova, Liudmila},
  booktitle={International Conference on Learning Representations},
  year ={2023}
}

@inproceedings{yang2016revisiting,
  title={Revisiting semi-supervised learning with graph embeddings},
  author={Yang, Zhilin and Cohen, William and Salakhudinov, Ruslan},
  booktitle={International Conference on Machine Learning},
  pages={40--48},
  year={2016},
  organization={PMLR}
}

@inproceedings{papillontopotune,
  title={TopoTune: A Framework for Generalized Combinatorial Complex Neural Networks},
  author={Papillon, Mathilde and Bernardez, Guillermo and Battiloro, Claudio and Miolane, Nina},
  booktitle={International Conference on Machine Learning},
  year = {2025}
}

@inproceedings{battiloro2024latent,
  title={From Latent Graph to Latent Topology Inference: Differentiable Cell Complex Module},
  author={Battiloro, Claudio and Spinelli, Indro and Telyatnikov, Lev and Bronstein, Michael M and Scardapane, Simone and Di Lorenzo, Paolo},
  booktitle={International Conference on Learning Representations},
  year={2024}
}

@inproceedings{xupowerful,
  title={How Powerful are Graph Neural Networks?},
  author={Xu, Keyulu and Hu, Weihua and Leskovec, Jure and Jegelka, Stefanie},
  booktitle={International Conference on Learning Representations},
year={2018}
}

@article{wang2024graph,
  title={Graph-mamba: Towards long-range graph sequence modeling with selective state spaces},
  author={Wang, Chloe and Tsepa, Oleksii and Ma, Jun and Wang, Bo},
  journal={arXiv preprint arXiv:2402.00789},
  year={2024}
}

@inproceedings{feng2019hypergraph,
  title={Hypergraph neural networks},
  author={Feng, Yifan and You, Haoxuan and Zhang, Zizhao and Ji, Rongrong and Gao, Yue},
  booktitle={AAAI Conference on Artificial Intelligence},
  volume={33},
  number={01},
  pages={3558--3565},
  year={2019}
}

@inproceedings{roddenberry2021principled,
  title={Principled simplicial neural networks for trajectory prediction},
  author={Roddenberry, T Mitchell and Glaze, Nicholas and Segarra, Santiago},
  booktitle={International Conference on Machine Learning},
  pages={9020--9029},
  year={2021},
  organization={PMLR}
}

@inproceedings{daotransformers,
  title={Transformers are SSMs: Generalized Models and Efficient Algorithms Through Structured State Space Duality},
  author={Dao, Tri and Gu, Albert},
  booktitle={International Conference on Machine Learning},
  year = {2024}
}

@inproceedings{He1024963ijcai,
author = {He, Xin and Wang, Yili and Fan, Wenqi and Shen, Xu and Juan, Xin and Miao, Rui and Wang, Xin},
title = {Mamba-based graph convolutional networks: tackling over-smoothing with selective state space},
year = {2025},
booktitle = {International Joint Conference on Artificial Intelligence},
articleno = {595},
numpages = {9} 
}

@article{madhu2023toposrl,
  title={TopoSRL: topology preserving self-supervised simplicial representation learning},
  author={Madhu, Hiren and Chepuri, Sundeep Prabhakar},
  journal={Advances in Neural Information Processing Systems},
  volume={36},
  pages={64306--64317},
  year={2023}
}

@article{bick2024transformers,
  title={Transformers to ssms: Distilling quadratic knowledge to subquadratic models},
  author={Bick, Aviv and Li, Kevin and Xing, Eric and Kolter, J Zico and Gu, Albert},
  journal={Advances in Neural Information Processing Systems },
  volume={37},
  pages={31788--31812},
  year={2024}
}

@inproceedings{yuan2025dg,
  title={Dg-mamba: Robust and efficient dynamic graph structure learning with selective state space models},
  author={Yuan, Haonan and Sun, Qingyun and Wang, Zhaonan and Fu, Xingcheng and Ji, Cheng and Wang, Yongjian and Jin, Bo and Li, Jianxin},
  booktitle={AAAI Conference on Artificial Intelligence},
  volume={39},
  number={21},
  pages={22272--22280},
  year={2025}
}

@inproceedings{behrouz2024graph,
  title={Graph mamba: Towards learning on graphs with state space models},
  author={Behrouz, Ali and Hashemi, Farnoosh},
  booktitle={Proceedings of the 30th ACM SIGKDD conference on knowledge discovery and data mining},
  pages={119--130},
  year={2024}
}

@article{yang2023convolutional,
  title={Convolutional learning on simplicial complexes},
  author={Yang, Maosheng and Isufi, Elvin},
  journal={arXiv preprint arXiv:2301.11163},
  year={2023}
}

@inproceedings{lee2022sgat,
  title={SGAT: Simplicial Graph Attention Network},
  author={Lee, See Hian and Ji, Feng and Tay, Wee Peng},
  booktitle={International Joint Conference on Artificial Intelligence},
  year={2022} 
}

@inproceedings{ding2020more,
  title={Be More with Less: Hypergraph Attention Networks for Inductive Text Classification},
  author={Ding, Kaize and Wang, Jianling and Li, Jundong and Li, Dingcheng and Liu, Huan},
  booktitle={EMNLP},
  pages={4927--4936},
  year={2020}
}

@article{li2025hycube,
  title={Hycube: Efficient knowledge hypergraph 3d circular convolutional embedding},
  author={Li, Zhao and Wang, Xin and Zhao, Jun and Guo, Wenbin and Li, Jianxin},
  journal={IEEE Transactions on Knowledge and Data Engineering},
  volume={37},
  number={4},
  pages={1902--1914},
  year={2025},
  publisher={IEEE}
}

@inproceedings{tahademystifying,
  title={Demystifying Topological Message-Passing with Relational Structures: A Case Study on Oversquashing in Simplicial Message-Passing},
  author={Taha, Diaaeldin and Chapman, James and Eidi, Marzieh and Devriendt, Karel and Montufar, Guido},
  booktitle={International Conference on Learning Representations},
  year={2025}
}

@article{hajij2022topological,
  title={Topological deep learning: Going beyond graph data},
  author={Hajij, Mustafa and Zamzmi, Ghada and Papamarkou, Theodore and Miolane, Nina and Guzm{\'a}n-S{\'a}enz, Aldo and Ramamurthy, Karthikeyan Natesan and Birdal, Tolga and Dey, Tamal K and Mukherjee, Soham and Samaga, Shreyas N and others},
  journal={arXiv preprint arXiv:2206.00606},
  year={2022}
}

@inproceedings{truong2024weisfeiler,
  title={Weisfeiler and lehman go paths: Learning topological features via path complexes},
  author={Truong, Quang and Chin, Peter},
  booktitle={AAAI Conference on Artificial Intelligence},
  volume={38},
  number={14},
  pages={15382--15391},
  year={2024}
}

@inproceedings{wen2024tensor, 
title={Tensor-view topological graph neural network}, 
author={Wen, Tao and Chen, Elynn and Chen, Yuzhou}, 
booktitle={International Conference on Artificial Intelligence and Statistics}, 
pages={4330--4338}, 
year={2024}, 
organization={PMLR} 
}

@article{papillon2023architectures,
  title={Architectures of topological deep learning: A survey of message-passing topological neural networks},
  author={Papillon, Mathilde and Sanborn, Sophia and Hajij, Mustafa and Miolane, Nina},
  journal={arXiv preprint arXiv:2304.10031},
  year={2023}
}

@inproceedings{chen2025decoupling,
  title={Decoupling Spatio-Temporal Prediction: When Lightweight Large Models Meet Adaptive Hypergraphs},
  author={Chen, Jiawen and Shao, Qi and Chen, Duxin and Yu, Wenwu},
  booktitle={Proceedings of the 31st ACM SIGKDD Conference on Knowledge Discovery and Data Mining V. 2},
  pages={167--178},
  year={2025}
}

@inproceedings{ding2023hyperformer,
  title={HyperFormer: Learning expressive sparse feature representations via hypergraph transformer},
  author={Ding, Kaize and Liang, Albert Jiongqian and Perozzi, Bryan and Chen, Ting and Wang, Ruoxi and Hong, Lichan and Chi, Ed H and Liu, Huan and Cheng, Derek Zhiyuan},
  booktitle={Proceedings of the 46th international ACM SIGIR conference on research and development in information retrieval},
  pages={2062--2066},
  year={2023}
}

@inproceedings{hajij2023combinatorial,
  title={Combinatorial complexes: Bridging the gap between cell complexes and hypergraphs},
  author={Hajij, Mustafa and Zamzmi, Ghada and Papamarkou, Theodore and Guzman-Saenz, AIdo and Birdal, ToIga and Schaub, Michael T},
  booktitle={2023 57th Asilomar Conference on Signals, Systems, and Computers},
  pages={799--803},
  year={2023},
  organization={IEEE}
}

@article{papamarkou2024position,
  title={Position paper: Challenges and opportunities in topological deep learning},
  author={Papamarkou, Theodore and Birdal, Tolga and Bronstein, Michael and Carlsson, Gunnar and Curry, Justin and Gao, Yue and Hajij, Mustafa and Kwitt, Roland and Li{\`o}, Pietro and Di Lorenzo, Paolo and others},
  journal={arXiv preprint arXiv:2402.08871},
  volume={24},
  pages={25},
  year={2024}
}

@ARTICLE{10826583,
  author={Pham, Phu and Bui, Quang-Thinh and Thanh Nguyen, Ngoc and Kozma, Robert and Yu, Philip S. and Vo, Bay},
  journal={IEEE Transactions on Neural Networks and Learning Systems}, 
  title={Topological Data Analysis in Graph Neural Networks: Surveys and Perspectives}, 
  year={2025},
  volume={36},
  number={6},
  pages={9758-9776} 
}

@inproceedings{
hajij2025copresheaf,
title={Copresheaf Topological Neural Networks: A Generalized Deep Learning Framework},
author={Mustafa Hajij and Lennart Bastian and Sarah Osentoski and Hardik Kabaria and John L. Davenport and Sheik Dawood and Balaji Cherukuri and Joseph G. Kocheemoolayil and Nastaran Shahmansouri and Adrian Lew and Theodore Papamarkou and Tolga Birdal},
booktitle={Neural Information Processing Systems},
year={2025} 
}

@inproceedings{
battiloro2024n,
title={E(n) Equivariant Topological Neural Networks},
author={Claudio Battiloro and Ege Karaismailoglu and Mauricio Tec and George Dasoulas and Michelle Audirac and Francesca Dominici},
booktitle={International Conference on Learning Representations},
year={2025}
}

@inproceedings{verma2024topological,
  title={Topological Neural Networks go Persistent, Equivariant, and Continuous},
  author={Verma, Yogesh and Souza, Amauri H and Garg, Vikas},
  booktitle={International Conference on Machine Learning},
  pages={49388--49407},
  year={2024},
  organization={PMLR}
}

@inproceedings{huang2024higher,
  title={Higher-order graph convolutional network with flower-petals laplacians on simplicial complexes},
  author={Huang, Yiming and Zeng, Yujie and Wu, Qiang and L{\"u}, Linyuan},
  booktitle={AAAI Conference on Artificial Intelligence},
  volume={38},
  number={11},
  pages={12653--12661},
  year={2024}
}

@inproceedings{eijkelboom2023n,
  title={E $(n) $ Equivariant Message Passing Simplicial Networks},
  author={Eijkelboom, Floor and Hesselink, Rob and Bekkers, Erik J},
  booktitle={International Conference on Machine Learning},
  pages={9071--9081},
  year={2023},
  organization={PMLR}
}

@article{morris2020weisfeiler,
  title={Weisfeiler and leman go sparse: Towards scalable higher-order graph embeddings},
  author={Morris, Christopher and Rattan, Gaurav and Mutzel, Petra},
  journal={Advances in Neural Information Processing Systems},
  volume={33},
  pages={21824--21840},
  year={2020}
}

@article{huang2024can,
  title={What Can We Learn from State Space Models for Machine Learning on Graphs?},
  author={Huang, Yinan and Miao, Siqi and Li, Pan},
  journal={arXiv preprint arXiv:2406.05815},
  year={2024}
}

@inproceedings{bodnar2021weisfeilernips,
  title={Weisfeiler and lehman go topological: Message passing simplicial networks},
  author={Bodnar, Cristian and Frasca, Fabrizio and Wang, Yuguang and Otter, Nina and Montufar, Guido F and Lio, Pietro and Bronstein, Michael},
  booktitle={International Conference on Machine Learning},
  pages={1026--1037},
  year={2021},
  organization={PMLR}
}

@inproceedings{zhangimproved,
  title={Improved Expressivity of Hypergraph Neural Networks through High-Dimensional Generalized Weisfeiler-Leman Algorithms},
  author={Zhang, Detian and Zhang, Chengqiang and Rao, Yanghui and Qing, Li and Zhu, Chunjiang},
  booktitle={International Conference on Machine Learning},
 year = {2025}
}

@article{naitzat2020topology,
  title={Topology of deep neural networks},
  author={Naitzat, Gregory and Zhitnikov, Andrey and Lim, Lek-Heng},
  journal={Journal of Machine Learning Research},
  volume={21},
  number={184},
  pages={1--40},
  year={2020}
}

@article{telyatnikov2024topobenchmarkx,
  title={Topobenchmarkx: A framework for benchmarking topological deep learning},
  author={Telyatnikov, Lev and Bernardez, Guillermo and Montagna, Marco and Vasylenko, Pavlo and Zamzmi, Ghada and Hajij, Mustafa and Schaub, Michael T and Miolane, Nina and Scardapane, Simone and Papamarkou, Theodore},
  journal={arXiv preprint arXiv:2406.06642},
  year={2024}
}

@incollection{hypergcn_neurips19,
title = {HyperGCN: A New Method For Training Graph Convolutional Networks on Hypergraphs},
author = {Yadati, Naganand and Nimishakavi, Madhav and Yadav, Prateek and Nitin, Vikram and Louis, Anand and Talukdar, Partha},
booktitle = {Advances in Neural Information Processing Systems},
pages = {1509--1520},
year = {2019},
publisher = {Curran Associates, Inc.}
}

@inproceedings{
bevilacqua2022equivariant,
title={Equivariant Subgraph Aggregation Networks},
author={Beatrice Bevilacqua and Fabrizio Frasca and Derek Lim and Balasubramaniam Srinivasan and Chen Cai and Gopinath Balamurugan and Michael M. Bronstein and Haggai Maron},
booktitle={International Conference on Learning Representations},
year={2022} 
}

@article{frasca2022understanding,
  title={Understanding and extending subgraph gnns by rethinking their symmetries},
  author={Frasca, Fabrizio and Bevilacqua, Beatrice and Bronstein, Michael and Maron, Haggai},
  journal={Advances in Neural Information Processing Systems},
  volume={35},
  pages={31376--31390},
  year={2022}
}

@article{bouritsas2022improving,
  title={Improving graph neural network expressivity via subgraph isomorphism counting},
  author={Bouritsas, Giorgos and Frasca, Fabrizio and Zafeiriou, Stefanos and Bronstein, Michael M},
  journal={IEEE Transactions on Pattern Analysis and Machine Intelligence},
  volume={45},
  number={1},
  pages={657--668},
  year={2022},
  publisher={IEEE}
}

@article{maron2019provably,
  title={Provably powerful graph networks},
  author={Maron, Haggai and Ben-Hamu, Heli and Serviansky, Hadar and Lipman, Yaron},
  journal={Advances in neural information processing systems},
  volume={32},
  year={2019}
}

@article{ying2021transformers,
  title={Do transformers really perform badly for graph representation?},
  author={Ying, Chengxuan and Cai, Tianle and Luo, Shengjie and Zheng, Shuxin and Ke, Guolin and He, Di and Shen, Yanming and Liu, Tie-Yan},
  journal={Advances in neural information processing systems},
  volume={34},
  pages={28877--28888},
  year={2021}
}

@inproceedings{
huang2023boosting,
title={Boosting the Cycle Counting Power of Graph Neural Networks with I\${\textasciicircum}2\$-{GNN}s},
author={Yinan Huang and Xingang Peng and Jianzhu Ma and Muhan Zhang},
booktitle={The Eleventh International Conference on Learning Representations },
year={2023} 
}

@inproceedings{zhang2023complete,
  title={A complete expressiveness hierarchy for subgraph gnns via subgraph weisfeiler-lehman tests},
  author={Zhang, Bohang and Feng, Guhao and Du, Yiheng and He, Di and Wang, Liwei},
  booktitle={International Conference on Machine Learning},
  pages={41019--41077},
  year={2023},
  organization={PMLR}
}

@inproceedings{
wang2024an,
title={An Empirical Study of Realized {GNN} Expressiveness},
author={Yanbo Wang and Muhan Zhang},
booktitle={Forty-first International Conference on Machine Learning},
year={2024} 
}

@article{feng2022powerful,
  title={How powerful are k-hop message passing graph neural networks},
  author={Feng, Jiarui and Chen, Yixin and Li, Fuhai and Sarkar, Anindya and Zhang, Muhan},
  journal={Advances in neural information processing systems},
  volume={35},
  pages={4776--4790},
  year={2022}
}

@inproceedings{gurugubelli2023sann,
  title={Sann: Simple yet powerful simplicial-aware neural networks},
  author={Gurugubelli, Sravanthi and Chepuri, Sundeep Prabhakar},
  booktitle={International Conference on Learning Representations},
  year={2024}
}

@inproceedings{
ballester2024attending,
title={Higher-Order Molecular Learning: The Cellular Transformer},
author={Melih Barsbey and Rub{\'e}n Ballester and Andac Demir and Carles Casacuberta and Pablo Hern{\'a}ndez-Garc{\'\i}a and David Pujol-Perich and Sarper Yurtseven and Sergio Escalera and Claudio Battiloro and Mustafa Hajij and Tolga Birdal},
booktitle={ICLR 2025 Workshop on Generative and Experimental Perspectives for Biomolecular Design},
year={2025}
}

@inproceedings{
shin2026graph,
title={Graph Signal Processing Meets Mamba2: Adaptive Filter Bank via Delta Modulation},
author={Yehjin Shin and Seojin Kim and Noseong Park},
booktitle={International Conference on Learning Representations},
year={2026} 
}

@article{li2024state,
  title={State space models on temporal graphs: A first-principles study},
  author={Li, Jintang and Wu, Ruofan and Jin, Xinzhou and Ma, Boqun and Chen, Liang and Zheng, Zibin},
  journal={Advances in Neural Information Processing Systems},
  volume={37},
  pages={127030--127058},
  year={2024}
}

@article{besta2025demystifying,
  title={Demystifying higher-order graph neural networks},
  author={Besta, Maciej and Scheidl, Florian and Gianinazzi, Lukas and Kwasniewski, Grzegorz and Klaiman, Shachar and M{\"u}ller, J{\"u}rgen and Hoefler, Torsten},
  journal={IEEE Transactions on Pattern Analysis and Machine Intelligence},
  year={2025},
  publisher={IEEE}
}

@article{love2023topological,
  title={Topological convolutional layers for deep learning},
  author={Love, Ephy R and Filippenko, Benjamin and Maroulas, Vasileios and Carlsson, Gunnar},
  journal={Journal of Machine Learning Research},
  volume={24},
  number={59},
  pages={1--35},
  year={2023}
}

@inproceedings{
wu2023demystifying,
title={Demystifying Oversmoothing in Attention-Based Graph Neural Networks},
author={Xinyi Wu and Amir Ajorlou and Zihui Wu and Ali Jadbabaie},
booktitle={Thirty-seventh Conference on Neural Information Processing Systems},
year={2023} 
}

@inproceedings{
    zhang2026are,
    title={Are we measuring oversmoothing in graph neural networks correctly?},
    author={Kaicheng Zhang and Piero Deidda and Desmond Higham and Francesco Tudisco},
    booktitle={The Fourteenth International Conference on Learning Representations},
    year={2026} 
}

@article{carrasco2025hopse,
  title={HOPSE: Scalable Higher-Order Positional and Structural Encoder for Combinatorial Representations},
  author={Carrasco, Martin and Bernardez, Guillermo and Montagna, Marco and Miolane, Nina and Telyatnikov, Lev},
  journal={arXiv preprint arXiv:2505.15405},
  year={2025}
}

@article{atitallah2024exploring,
  title={Exploring graph mamba: a comprehensive survey on state-space models for graph learning},
  author={Atitallah, Safa Ben and Rabah, Chaima Ben and Driss, Maha and Boulila, Wadii and Koubaa, Anis},
  journal={arXiv preprint arXiv:2412.18322},
  year={2024}
}

@inproceedings{montagna2025topological,
  title={Topological deep learning with state-space models: A mamba approach for simplicial complexes},
  author={Montagna, Marco and Scardapane, Simone and Telyatnikov, Lev},
  booktitle={2025 International Joint Conference on Neural Networks (IJCNN)},
  pages={1--8},
  year={2025},
  organization={IEEE}
}

@inproceedings{he2026dual,
  title={Dual Mamba for Node-Specific Representation Learning: Tackling Over-Smoothing with Selective State Space Modeling},
  author={He, Xin and Wang, Yili and Dai, Yiwei and Wang, Xin},
  booktitle={Proceedings of the AAAI Conference on Artificial Intelligence},
  volume={40},
  number={26},
  pages={21672--21680},
  year={2026}
}

@article{hwang2024hydra,
  title={Hydra: Bidirectional state space models through generalized matrix mixers},
  author={Hwang, Sukjun and Lahoti, Aakash and Puduppully, Ratish and Dao, Tri and Gu, Albert},
  journal={Advances in Neural Information Processing Systems},
  volume={37},
  pages={110876--110908},
  year={2024}
}

@article{chennuru2024feature,
  title={On feature learning in structured state space models},
  author={Chennuru Vankadara, Leena and Xu, Jin and Haas, Moritz and Cevher, Volkan},
  journal={Advances in Neural Information Processing Systems},
  volume={37},
  pages={86145--86179},
  year={2024}
}

@inproceedings{pellegrinhigher,
  title={Higher-Order Learning with Graph Neural Networks via Hypergraph Encodings},
  author={Pellegrin, Raphael and Fesser, Lukas and Weber, Melanie},
  booktitle={The Thirty-ninth Annual Conference on Neural Information Processing Systems},
  year={2025},
}

@inproceedings{dui2mole,
  title={I2Mole: Interaction-aware Invariant Molecular Learning For Generalizable Property Prediction},
  author={Du, Wenjie and Zhang, Jiahui and Li, Xuqiang and Wang, Sihan and Zhou, Zhengyang and Xia, Jun and Wei, Ye and Wang, Yang and others},
  booktitle={The Fourteenth International Conference on Learning Representations},
  year = {2026}
}

@inproceedings{
rampasek2022recipe,
title={Recipe for a General, Powerful, Scalable Graph Transformer},
author={Ladislav Rampasek and Mikhail Galkin and Vijay Prakash Dwivedi and Anh Tuan Luu and Guy Wolf and Dominique Beaini},
booktitle={Advances in Neural Information Processing Systems},
editor={Alice H. Oh and Alekh Agarwal and Danielle Belgrave and Kyunghyun Cho},
year={2022} 
}

@inproceedings{
deng2024polynormer,
title={Polynormer: Polynomial-Expressive Graph Transformer in Linear Time},
author={Chenhui Deng and Zichao Yue and Zhiru Zhang},
booktitle={The Twelfth International Conference on Learning Representations},
year={2024} 
}

@article{newman2013spectral,
  title={Spectral methods for community detection and graph partitioning},
  author={Newman, Mark EJ},
  journal={Physical Review E—Statistical, Nonlinear, and Soft Matter Physics},
  volume={88},
  number={4},
  pages={042822},
  year={2013},
  publisher={APS}
}

@article{matsushita2025dominance,
  title={Dominance complexes, neighborhood complexes and combinatorial Alexander duals},
  author={Matsushita, Takahiro and Wakatsuki, Shun},
  journal={Journal of Combinatorial Theory, Series A},
  volume={211},
  pages={105978},
  year={2025},
  publisher={Elsevier}
}

@article{bernardez2024icml,
  title={Icml topological deep learning challenge 2024: Beyond the graph domain},
  author={Bern{\'a}rdez, Guillermo and Telyatnikov, Lev and Montagna, Marco and Baccini, Federica and Papillon, Mathilde and Ferriol-Galm{\'e}s, Miquel and Hajij, Mustafa and Papamarkou, Theodore and Bucarelli, Maria Sofia and Zaghen, Olga and others},
  journal={arXiv preprint arXiv:2409.05211},
  year={2024}
}

@inproceedings{
krahn2026collapsed,
title={Collapsed Effective Operators for Higher-order Structures},
author={Maximilian Krahn and Lennart Bastian and Vikas K Garg and Bj{\"o}rn Schuller and Tolga Birdal},
booktitle={Forty-third International Conference on Machine Learning},
year={2026} 
}

@inproceedings{saxena2024dphgnn,
  title={Dphgnn: A dual perspective hypergraph neural networks},
  author={Saxena, Siddhant and Ghatak, Shounak and Kolla, Raghu and Mukherjee, Debashis and Chakraborty, Tanmoy},
  booktitle={Proceedings of the 30th ACM SIGKDD Conference on Knowledge Discovery and Data Mining},
  pages={2548--2559},
  year={2024}
}

@inproceedings{yan2024hypergraph,
  title={Hypergraph joint representation learning for hypervertices and hyperedges via cross expansion},
  author={Yan, Yuguang and Chen, Yuanlin and Wang, Shibo and Wu, Hanrui and Cai, Ruichu},
  booktitle={Proceedings of the AAAI conference on artificial intelligence},
  volume={38},
  number={8},
  pages={9232--9240},
  year={2024}
}

@inproceedings{katharopoulos2020transformers,
  title={Transformers are rnns: Fast autoregressive transformers with linear attention},
  author={Katharopoulos, Angelos and Vyas, Apoorv and Pappas, Nikolaos and Fleuret, Fran{\c{c}}ois},
  booktitle={International conference on machine learning},
  pages={5156--5165},
  year={2020},
  organization={PMLR}
}

@inproceedings{kaba2023equivariance,
  title={Equivariance with learned canonicalization functions},
  author={Kaba, S{\'e}kou-Oumar and Mondal, Arnab Kumar and Zhang, Yan and Bengio, Yoshua and Ravanbakhsh, Siamak},
  booktitle={International Conference on Machine Learning},
  pages={15546--15566},
  year={2023},
  organization={PMLR}
}

@inproceedings{
guo2026graph,
title={Graph Tokenization for Bridging Graphs and Transformers},
author={Zeyuan Guo and Enmao Diao and Cheng Yang and Chuan Shi},
booktitle={The Fourteenth International Conference on Learning Representations},
year={2026} 
}

@article{zhao2022practical,
  title={A practical, progressively-expressive GNN},
  author={Zhao, Lingxiao and Shah, Neil and Akoglu, Leman},
  journal={Advances in Neural Information Processing Systems},
  volume={35},
  pages={34106--34120},
  year={2022}
}

@inproceedings{
zhao2022stars,
title={From Stars to Subgraphs: Uplifting Any {GNN} with Local Structure Awareness},
author={Lingxiao Zhao and Wei Jin and Leman Akoglu and Neil Shah},
booktitle={International Conference on Learning Representations},
year={2022} 
}

@inproceedings{wang2022equivariant,
  title={Equivariant Hypergraph Diffusion Neural Operators},
  author={Wang, Peihao and Yang, Shenghao and Liu, Yunyu and Wang, Zhangyang and Li, Pan},
  booktitle={International Conference on Learning Representations (ICLR)},
  year={2023}
}

@article{hu2022subdivision,
  title={Subdivision-based mesh convolution networks},
  author={Hu, Shi-Min and Liu, Zheng-Ning and Guo, Meng-Hao and Cai, Jun-Xiong and Huang, Jiahui and Mu, Tai-Jiang and Martin, Ralph R},
  journal={ACM Transactions on Graphics (TOG)},
  volume={41},
  number={3},
  pages={1--16},
  year={2022},
  publisher={ACM New York, NY}
}

@article{wang2024t,
  title={T-HyperGNNs: Hypergraph neural networks via tensor representations},
  author={Wang, Fuli and Pena-Pena, Karelia and Qian, Wei and Arce, Gonzalo R},
  journal={IEEE Transactions on Neural Networks and Learning Systems},
  volume={36},
  number={3},
  pages={5044--5058},
  year={2024},
  publisher={IEEE}
}

@inproceedings{tang2025training,
  title={Training-free message passing for learning on hypergraphs},
  author={Tang, Bohan and Liu, Zexi and Jiang, Keyue and Chen, Siheng and Dong, Xiaowen},
  booktitle={International Conference on Learning Representations},
  volume={2025},
  pages={69491--69519},
  year={2025}
}

@article{duta2023sheaf,
  title={Sheaf hypergraph networks},
  author={Duta, Iulia and Cassar{\`a}, Giulia and Silvestri, Fabrizio and Li{\`o}, Pietro},
  journal={Advances in Neural Information Processing Systems},
  volume={36},
  pages={12087--12099},
  year={2023}
}

@inproceedings{
li2026dhgbench,
title={{DHG}-Bench: A Comprehensive Benchmark for Deep Hypergraph Learning},
author={Fan Li and Xiaoyang Wang and Wenjie Zhang and Ying Zhang and Xuemin Lin},
booktitle={The Fourteenth International Conference on Learning Representations},
year={2026} 
}
\bibliographystyle{iclr2027_conference}

\newpage 
\appendix

\listofappendices

{

\appsection{Notation Table}
\renewcommand{\thetable}{A.\arabic{table}} 
\setcounter{table}{0}
\renewcommand{\thefigure}{A.\arabic{figure}} 
\setcounter{figure}{0}
\renewcommand{\thealgorithm}{A.\arabic{algorithm}}

To clarify the fundamental concepts
and mathematical formulations of combinatorial complexes
~\cite{eitantopological,papillontopotune,akbari2026the,chen2026weisfeiler},
{
we provide a comprehensive summary of the mathematical
notations in Table~\ref{tab:notation}, including their definitions and roles in the proposed framework.
}

\begin{table}[h]
\centering
%
\fontsize{8}{9.6} \selectfont 
\caption{Summary of mathematical notations.}
\label{tab:notation}
\setlength{\tabcolsep}{4pt}
\renewcommand{\arraystretch}{1.12}
\begin{tabular}{ll}
\toprule
Notation & Description \\
\midrule
$\sigma,\tau,\gamma\in\mathcal{C}$
& Cells in the complex, representing target,
source, or incident cells depending on context. \\

$\mathrm{rk}(\sigma)$
& Structural rank of cell $\sigma$;
vertices, edges, and faces have ranks
$0$, $1$, and $2$, respectively. \\

$\mathcal{C}_k$
& Collection of all rank-$k$ cells. \\

$\tau\prec\sigma$
& Adjacent-rank face relation:
$\tau$ is an immediate lower-rank face of $\sigma$. \\

$\partial\sigma$
& Boundary set containing the immediate
lower-rank faces of $\sigma$. \\

$\operatorname{co}\partial\sigma$
& Coboundary set containing the immediate
higher-rank cofaces of $\sigma$. \\

$I_k$
& Incidence matrix between rank-$(k-1)$
and rank-$k$ cells. \\

$\mathcal{N}_{\mathcal{C}}$
& Collection of neighbourhood operators
defined on the combinatorial complex. \\

$\mathcal{N}_{r\rightarrow k}(\sigma)$
& Rank-$r$ source cells incident to
the rank-$k$ target cell $\sigma$. \\

$h_\sigma^{(l)}$
& Feature representation of cell $\sigma$
at layer $l$. \\

$H_k^{(l)}$
& Feature matrix of rank-$k$ cells
at layer $l$. \\

$X_k^{(l)}$
& Incidence-lifted input representation
for rank $k$ at layer $l$. \\

$H_{\mathrm{intra},k}^{(l)}$
& Intra-rank mixed representations
of rank-$k$ cells. \\

$H_{\mathrm{inter},k}^{(l)}$
& Representations obtained after
inter-rank aggregation and fusion. \\

$\psi_{\mathcal{N},k}$
& Message function conditioned on
neighbourhood type and target-cell rank. \\

$\bigoplus$
& Aggregation of messages within a neighbourhood. \\

$\bigotimes$
& Fusion of messages across neighbourhood types. \\

$\phi_1,\phi_2,\phi_3$
& Cell update, inter-rank fusion,
and neighbourhood encoding functions. \\

$\mathrm{Combine}_r(\sigma)$
& Unnormalized aggregation of messages
from incident rank-$r$ cells. \\

$P_k$
& Permutation matrix acting on rank-$k$ cells. \\

$\bar A_t,\bar B_t,C_t,\Delta_t$
& Discretized transition, input, output,
and step-size parameters of the selective SSM. \\

$M(x)$
& Input-dependent mixing matrix induced
by the selective state-space model. \\

$\mathrm{BiMamba}_k$
& Rank-specific bidirectional selective
state-space block. \\

$a_{\sigma\tau}$
& Index-free structural coefficient
for the interaction between cells
$\sigma$ and $\tau$. \\

$q_\sigma,k_\tau,v_\tau$
& Query, key, and value representations
of the corresponding cells. \\

$\psi(\cdot)$
& Feature map used in factorized
kernel interactions. \\

$S_\sigma,z_\sigma$
& Value-weighted kernel aggregate and
uncontracted neighbourhood kernel aggregate. \\

\bottomrule
\end{tabular}
\end{table}

Let $\mathcal{CC}=(\mathcal{S},\mathcal{C},\mathrm{rk})$
be a combinatorial complex, where $\mathcal{S}$
is the underlying vertex set, $\mathcal{C}$ is
the collection of cells, and $\mathrm{rk}$ assigns
a non-negative integer rank to each cell. For any cell $\sigma\in\mathcal{C}$,
$\mathrm{rk}(\sigma)=k$ indicates that $\sigma$
belongs to structural rank $k$.
We denote the collection of rank-$k$ cells by
$\mathcal{C}_k
=\{\sigma\in\mathcal{C}:\mathrm{rk}(\sigma)=k\}$.

\begin{Definition}[Immediate Face]
Let $\sigma,\tau\in\mathcal{C}$ be two cells.
We write $\tau\prec\sigma$ if
$\tau\subsetneq\sigma$ and
$\mathrm{rk}(\sigma)=\mathrm{rk}(\tau)+1$.
Here, $\tau\subsetneq\sigma$ means that
$\tau$ is strictly contained in $\sigma$,
while the rank condition requires the two
cells to belong to consecutive structural
ranks. In this case, $\tau$ is called an
immediate face of $\sigma$ in the
adjacent-rank sense, and $\sigma$ is
an immediate coface of $\tau$.
\end{Definition}

\begin{wrapfigure}{r}{0.6\textwidth} 
\vspace{-12pt}
\centering
\setlength{\belowcaptionskip}{-12pt}
\includegraphics[width=1\linewidth]{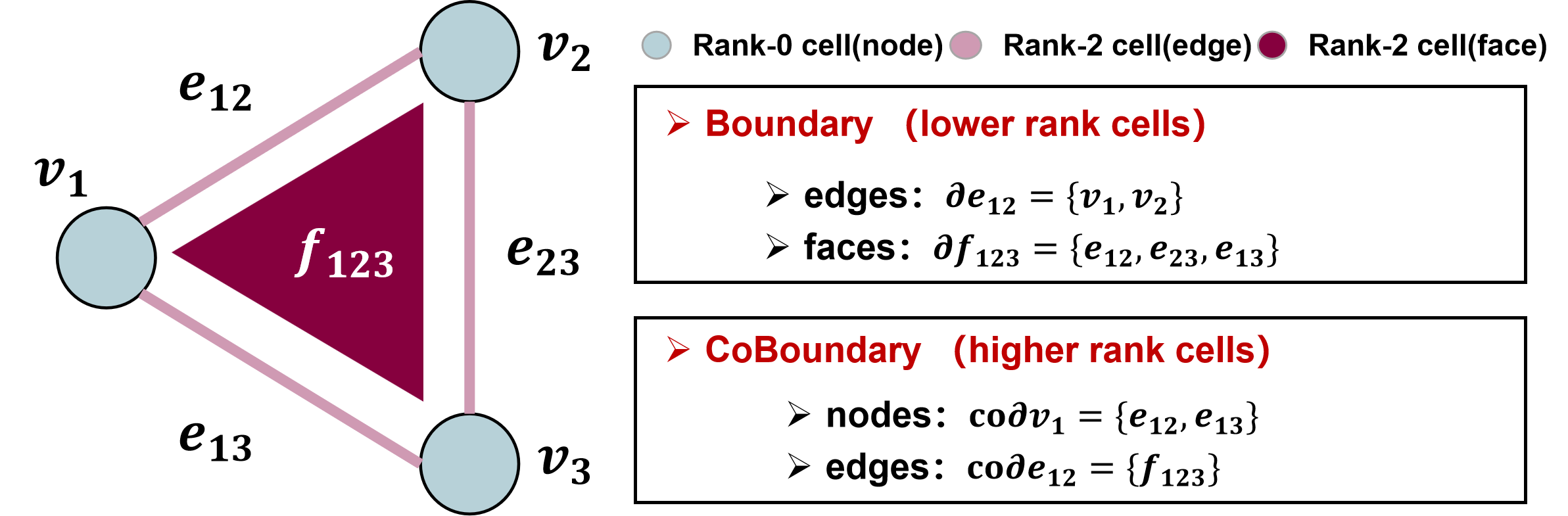}
\caption{A example of a rank-2 combinatorial complex.}
\end{wrapfigure}

For example, consider a filled triangle
with vertices $v_1,v_2,v_3$, edges
$e_{12},e_{13},e_{23}$, and face $f_{123}$.
Their ranks are 0, 1, and 2, respectively.
Since $v_1\subsetneq e_{12}$ and
$\mathrm{rk}(e_{12})=\mathrm{rk}(v_1)+1$,
we have $v_1\prec e_{12}$.
Similarly, $e_{12}\prec f_{123}$ because
$e_{12}\subsetneq f_{123}$ and their
ranks differ by one. Although $v_1\subsetneq f_{123}$,
$v_1$ is not an immediate face of $f_{123}$
under this definition, since their ranks
differ by two. Thus, immediate-face
relations characterize incidence between
consecutive ranks rather than arbitrary
cell inclusion.

\begin{Definition}[Boundary]
Let $\sigma\in\mathcal{C}$ be a cell with
$\mathrm{rk}(\sigma)=k$.
The boundary set of $\sigma$ is defined as $
\partial\sigma
=
\{\tau\in\mathcal{C}_{k-1}:
\tau\prec\sigma\}.$ 
Here, $\partial\sigma$ collects all immediate
lower-rank faces of $\sigma$, where each
$\tau\in\partial\sigma$ is a rank-$(k-1)$
cell contained in $\sigma$.
For rank-0 cells, we define
$\partial\sigma=\varnothing$.
\end{Definition}

For example,  For the rank-1 edge $e_{12}$, its immediate
lower-rank faces are the two incident
vertices $v_1$ and $v_2$. Therefore, $
\partial e_{12}=\{v_1,v_2\}.$ 
For the rank-2 face $f_{123}$, its immediate
lower-rank faces are the three edges
$e_{12},e_{13},e_{23}$. Hence,$
\partial f_{123}
=
\{e_{12},e_{13},e_{23}\}.$
In contrast, the rank-0 vertex $v_1$ has
no lower-rank faces, so
$\partial v_1=\varnothing$.
These examples illustrate that the boundary
set contains only immediate lower-rank
cells, rather than all cells contained
in $\sigma$.

\begin{Definition}[Coboundary]
Let $\sigma\in\mathcal{C}$ be a cell with
$\mathrm{rk}(\sigma)=k$.
The coboundary set of $\sigma$ is defined as $
\operatorname{co}\partial\sigma
=
\{\gamma\in\mathcal{C}_{k+1}:
\sigma\prec\gamma\}$. Here, $\operatorname{co}\partial\sigma$
denotes the collection of all immediate
higher-rank cofaces containing $\sigma$.
The symbol $\gamma$ represents a
rank-$(k+1)$ cell for which $\sigma$
is an immediate face.

\end{Definition}

For the rank-0 vertex $v_1$, its immediate
higher-rank cofaces are the two incident
edges $e_{12}$ and $e_{13}$. Therefore, $
\operatorname{co}\partial v_1
=
\{e_{12},e_{13}\}.$
For the rank-1 edge $e_{12}$, its immediate
higher-rank coface is the face $f_{123}$, then
$
\operatorname{co}\partial e_{12}
=
\{f_{123}\}$. 
In contrast, the rank-2 face $f_{123}$
has no higher-rank cofaces in this complex,
so $\operatorname{co}\partial f_{123}
=\varnothing$.



}

\appsection{Related Works}

\renewcommand{\thetable}{B.\arabic{table}} 
\setcounter{table}{0}
\renewcommand{\thefigure}{B.\arabic{figure}} 
\setcounter{figure}{0}
\renewcommand{\thealgorithm}{B.\arabic{algorithm}}


\paragraph{Trends of topological deep learning}
To capture complex interactions beyond pairwise relations, such as causal graph~\cite{yi2026causalcompass,shao2026uniform,chang2025anhp,he2024nhce}, higher-order models such as hypergraph~\cite{feng2019hypergraph, ding2020more, li2025hycube,chen2025decoupling}, simplicial, and cellular neural networks~\cite{roddenberry2021principled, lecha2025higher, wu2023simplicial, bodnar2021weisfeiler} have been extensively developed. Combinatorial complexes (CCs)~\cite{hajij2022topological, hajij2023combinatorial} offer a unified, hierarchical framework to generalize these diverse geometries~\cite{papillon2023architectures}. Despite this unifying potential, most existing works remain fragmented. They either focus on specific structures (e.g., hypergraphs~\cite{huang2021unignn, gao2020hypergraph} and simplicial, cellular complexes~\cite{tahademystifying, huang2024higher, besta2025demystifying, carrasco2025hopse}) or mapping CCs into strictly Hasse graphs (e.g., TopoTune~\cite{papillontopotune}, TC~\cite{akbari2026the}). 
Despite this unifying perspective, TopoTune remains tied to specific higher-order domains or simplifies CCs through restricted constructions such as Hasse-graph-based representations, employing GNN aggregation locally and lacking reliance on long-range information. 
As noted in recent position and survey papers on topological deep learning~\cite{montagna2025topological,papamarkou2024position,pmlr-v235-papamarkou24a}, an open challenge is to design models that preserve the multi-rank relational structure of higher-order data while remaining general across topological domains.  
Our framework operates directly on the incidence structure of
combinatorial complexes, providing a unified rank-aware architecture
for graphs, hypergraphs, simplicial complexes, and cellular complexes
without reducing their higher-order relations to pairwise graphs.
CCMamba-S supports long-range interactions through rank-specific selective SSM scans, while CCMamba-K provides permutation-equivariant
structural aggregation through incidence-conditioned kernel mixing.

\paragraph{Scalability of higher-order graph learning}
Computational efficiency represents a formidable bottleneck in scaling Topological Deep Learning to large-scale datasets((e.g, more than $10^5$–$10^6$ nodes)). Current frameworks frequently rely on attention-based neighbourhood fusion~\cite{rampasek2022recipe, deng2024polynormer, ballester2024attending, papillontopotune, gurugubelli2023sann,bick2024transformers, chen2026dualhnie}, which dense self-attention typically incurs quadratic complexity in the number of cells. $\mathcal{O}(N^2)$ concerning the neighbourhood size. Convolution-based operators in frameworks like TopoBenchmarkX~\cite{telyatnikov2024topobenchmarkx} and SMCN~\cite{eitantopological} alleviate complexity suffer from over-smoothing as model depth increases. problems~\cite{wu2023demystifying, zhang2026are}. Alternatively, Selective State-Space Models (SSMs)~\cite{daotransformers, hwang2024hydra, yuan2025dg} have emerged as a scalable alternative to Transformers, achieving linear-time inference $\mathcal{O}(N)$ for long-range sequences. While recent works have adapted SSMs to graph sequences~\cite{atitallah2024exploring, wang2024graph, He1024963ijcai} and temporal graphs~\cite{li2024state, shin2026graph}, they remain confined to pairwise structures~\cite{he2026dual,huang2024can}. CCMamba addresses this limitation through a shared incidence-lifting framework with two complementary mixers, CCMamba-S processes rank-wise representations using selective SSM scans, whereas CCMamba-K replaces sequential recurrence with incidence-structured factorized kernel mixing.

\paragraph{Expressive power analysis of graph-mamba methods.}
Weisfeiler-Lehman tests characterize the discriminative power of message passing: $1$-WL bounds ordinary GNNs~\cite{xupowerful}, and analogous refinements have been defined for hypergraphs via bipartite incidence~\cite{zhangimproved, huang2021unignn}, for simplicial complexes via boundary and co-boundary operators~\cite{bodnar2021weisfeilernips, eitantopological}, and for cellular complexes via dimension-wise rules~\cite{bodnar2021weisfeiler, truong2024weisfeiler, papillontopotune}. Each of these bounds rests on a precondition: the model's output must be a well-defined function of the isomorphism class, which on a complex means equivariant layers and an invariant readout~\cite{eitantopological,xupowerful}. Message passing satisfies it by construction, since every layer aggregates a multiset of neighbors. A selective scan does not. It reads an ordered sequence, and a domain with no canonical ordering forces that order to be manufactured by linearization in existing Graph Mamba variants~\cite{wang2024graph,behrouz2024graph,He1024963ijcai}, making the output a function of the chosen order as well as the complex, so the multiset argument no longer applies as stated. The alternatives, canonicalizing the order or randomizing it and settling for invariance in expectation, either change the bound being proved or weaken it to a probabilistic statement. We instead recover the precondition structurally, deriving mixing coefficients from incidence relations rather than from scan position, and characterize the resulting layer against $1$-CCWL.

\paragraph{Relation to linear attention and state-space models.}
CCMamba is also related to kernelized linear
attention~\cite{daotransformers, rampasek2022recipe,katharopoulos2020transformers,bick2024transformers} and recent Mamba-style models on graphs. Linear and kernel attention replace quadratic softmax interactions with
factorized query--key aggregation, while Graph Mamba~\cite{wang2024graph} obtain
efficient global propagation by imposing a sequence order on graph
elements. Our two instantiations occupy different positions in this design space. CCMamba-S retains selective state-space recurrence and therefore inherits dependence on the chosen within-rank ordering, whereas
CCMamba-K retains the factorized kernel interaction but replaces
position-dependent sequence support with index-free, incidence-induced structural support over multiple cell ranks. The latter construction separates the use of efficient kernel factorization from the choice of an imposed linearization, and admits permutation-equivariance and a conditional expressive power under these assumptions.

 \begin{table*}[t]
\centering
\fontsize{6.2}{7.4}\selectfont
\setlength{\tabcolsep}{3pt}
\renewcommand{\arraystretch}{1.25}
\caption{
Design-space comparison of CCMamba with representative
attention-based and structured mixing methods. \small $^{*}$ Assumes permutation-compatible positional encodings
and masking. $^{\dagger}$ CCMamba-K is equivariant under rank- and
incidence-preserving permutations with index-free gating.
TopoTune properties depend on the selected backbone.
}
\label{tab:design_space_comparison}
\resizebox{\textwidth}{!}{%
\begin{tabular}{lcccccccc}
\toprule
Property
& \shortstack{Softmax\\Attention}
& \shortstack{Linear/Kernel\\Attention}
& \shortstack{Graph\\Mamba}
& TopoMamba
& GSSC
& TopoTune
& \textbf{CCMamba-S}
& \textbf{CCMamba-K} \\
\midrule

Native domain
& Sequence/Set
& Sequence/Set
& Graph
& Simplex
& Graph
& CC
& CC
& CC \\

Mixing mechanism
& Softmax
& Kernel
& Selective SSM
& Selective SSM
& Spectral kernel
& Configurable
& Selective SSM
& Structural kernel \\

Structural support
& Optional mask
& Optional mask
& Graph ordering
& Rank pooling
& Laplacian
& CC relations
& Incidence lifting
& Incidence gating \\

Interaction scope
& Global
& Global
& Ordered tokens
& Rank summaries
& Global
& Configurable
& Rank-wise scan
& Adjacent ranks \\

Mixing factorization
& Dense
& $\Psi_Q\Psi_K^\top$
& SSM scan
& SSM scan
& Spectral kernel
& Backbone-dependent
& SSM scan
& $L_{\rm CC}\odot\Psi_Q\Psi_K^\top$ \\

Selective SSM
& $\times$
& $\times$
& $\checkmark$
& $\checkmark$
& $\times$
& Depends
& $\checkmark$
& $\times$ \\

Structural pair gating
& Optional
& Optional
& $\times$
& $\times$
& Spectral weights
& Depends
& $\times$
& $\checkmark$ \\

Multi-rank updates
& $\times$
& $\times$
& $\times$
& Node only
& $\times$
& Configurable
& $\checkmark$
& $\checkmark$ \\

Order dependence
& No$^{*}$
& No$^{*}$
& Yes
& Rank order
& No
& Depends
& Yes
& No \\

Permutation equivariance
& Yes$^{*}$
& Yes$^{*}$
& Conditional
& Node-level
& Yes$^{*}$
& Conditional
& No
& Yes$^{\dagger}$ \\

Long-range mixing
& Global
& Global
& Sampled scan
& Local
& Global
& Depends
& Rank-global
& Via stacking \\

Depends on imposed order
& No$^{*}$
& No$^{*}$
& Yes
& No$^{\ddagger}$
& No
& Depends
& Yes
& No \\

\bottomrule
\end{tabular}%
} 
\end{table*}

\paragraph{Distinction of CCMamba from existing works.}
{Table~\ref{tab:design_space_comparison} compares CCMamba with representative attention-based and structured mixing methods in terms of structural support, mixing mechanisms, long-range interactions, and permutation equivariance. GMN \cite{behrouz2024graph} employs graph-dependent tokenization, ordering, and bidirectional selective SSMs, while TopoMamba~\cite{montagna2025topological} constructs node-specific sequences from rank-wise summaries of incident simplices. CCMamba-S builds on these ideas by applying incidence lifting and rank-specific selective SSM scans to multi-rank cell representations. Unlike TopoMamba's node-centered aggregation, CCMamba-S updates cell representations across multiple ranks. However, its sequential mixing remains sensitive to within-rank cell ordering and is not permutation equivariant in general.}

{GSSC~\cite{huang2024can} \textbf{addresses graph ordering ambiguity through permutation-equivariant global aggregation using factorized graph kernels derived from structural and spectral information}. \textbf{CCMamba-K shares the principle of factorized, order-independent mixing, but differs in its interaction support and structural modulation.} Specifically, CCMamba-K combines adjacent-rank incidence relations with learned structural coefficients and content-dependent kernel interactions:}
\begin{equation}
M=L_{\mathrm{CC}}(X)\odot
(\Psi_Q\Psi_K^\top),
\end{equation}
{where $L_{\mathrm{CC}}(X)$ encodes incidence support and learned structural gating. Unlike GSSC's globally supported graph-kernel aggregation, CCMamba-K performs sparse, incidence-constrained interactions between cells of different ranks. It also retains the unnormalized structural aggregate $z_\sigma$, preserving incidence multiplicity information without imposing a linear ordering.} 

{TopoTune~\cite{papillontopotune} remains tied to specific higher-order domains or simplifies CCs through restricted constructions such as Hasse-graph-based representations. CCMamba-K instead specifies a concrete mixing operator that couples typed incidence relations, learned pairwise structural gating, and factorized content kernels. A GSSC-style mixer could also be incorporated into a TopoTune architecture, potentially producing related operators. We therefore do not claim that such a combination is fundamentally incapable of reproducing CCMamba-K. Rather, the methodological distinction lies in the explicit construction of an incidence-conditioned kernel mixer, rather than in kernel factorization or CC support alone.}

As summarized in Table~\ref{tab:design_space_comparison}, CCMamba-S and CCMamba-K provide complementary mixing mechanisms. CCMamba-S retains selective state recurrence and long-range interactions along rank-specific scan sequences, at the cost of ordering sensitivity. CCMamba-K replaces sequential recurrence with index-free, incidence-supported aggregation, ensuring permutation equivariance under rank- and incidence-preserving relabelings. Its single-layer receptive field is restricted to adjacent-rank incidence neighborhoods, with broader dependencies obtained through stacking. Thus, CCMamba-K is an order-independent structural kernel mixer rather than a selective SSM recurrence, and the two variants exhibit distinct trade-offs between long-range mixing and structural equivariance.

\appsection{Theoretical Proof}
\label{theoreticalproof} 

\newtheorem{theorem}{Theorem}
\renewcommand{\thetheorem}{C.\arabic{theorem}}
\setcounter{theorem}{0}
\renewcommand{\thetable}{C.\arabic{table}} 
\setcounter{table}{0}
\renewcommand{\thefigure}{C.\arabic{figure}} 
\setcounter{figure}{0}
\renewcommand{\thealgorithm}{C.\arabic{algorithm}}

A selective scan is not permutation-equivariant under arbitrary
reorderings of cells within a rank in general; this is the obstruction
formalized by Proposition~\ref{prop:ssm_order_sensitivity}. We therefore
first characterize how the incidence-lifted representation transforms
under relabeling, and then determine which intra-rank mixers preserve this
structure. Under independent relabelings of $0$-, $1$-, and $2$-cells by
permutation matrices $P_0$, $P_1$, and $P_2$, the lifted features transform
as $X_k' = P_k X_k$ and the incidence operators as $I_k' = P_{k-1} I_k P_k^\top$, so rank-preserving relabelings permute the cells together with their
incidence relations rather than altering the underlying combinatorial
structure. 

\begin{figure}[h]
 \centering
 \includegraphics[width=1\linewidth]{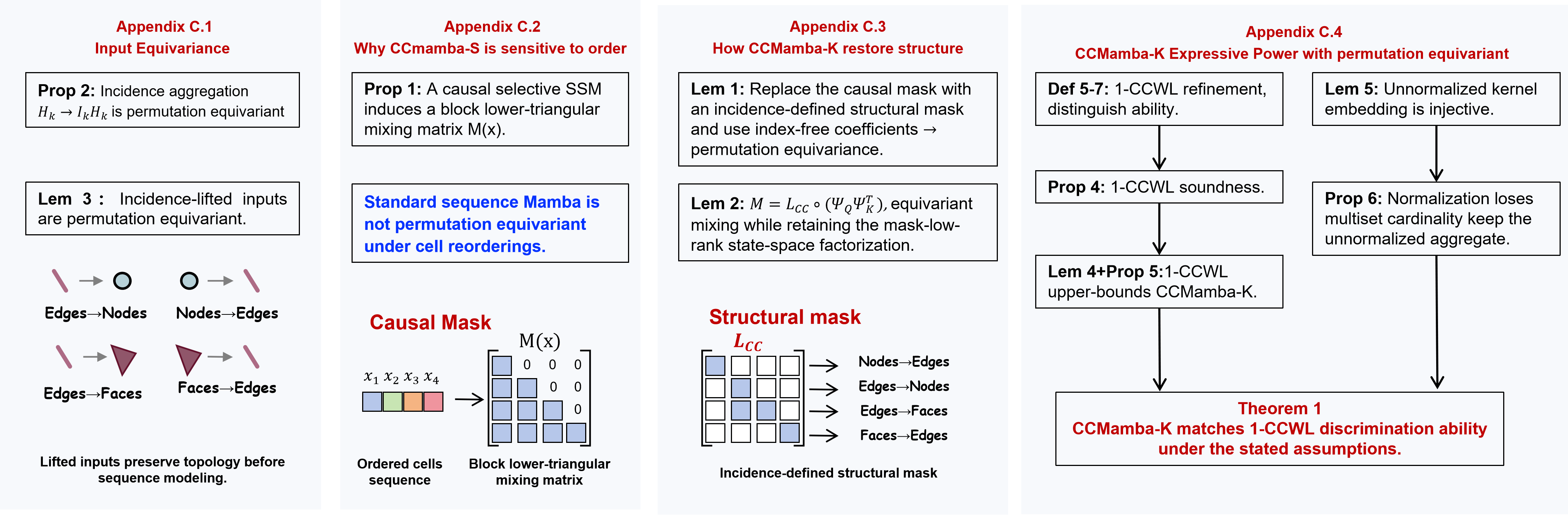}
 \caption{Roadmap of the proof.}
 \label{fig:roadmap}
\end{figure}

Figure~\ref{fig:roadmap} summarizes the argument. We first show that a causal selective scan induces a block lower-triangular mixing matrix and, in general, does not guarantee permutation equivariance. We then replace sequence-induced
causal support with incidence-supported, index-free structural coefficients
and show that the resulting CCMamba-K layer is permutation-equivariant.
Its interaction matrix admits a support-weighted factorization in which
structural coefficients modulate factorized kernel interactions, while its
computational cost is governed by sparse incidence support rather than
sequential recurrence. Under the additional assumptions stated in
Section~\ref{sec:express}, the resulting architecture also admits the
corresponding Combinatorial Complex Weisfeiler–Leman (CCWL) expressivity characterization. CCMamba-K realizes
this permutation-equivariant structural mixer, whereas CCMamba-S provides
a complementary sequence-based realization that retains selective scanning
under a rank-aware ordering but does not inherit the permutation-equivariance
guarantee.

\appsubsection{Permutation equivariance on Rank-Aware Sequence Construction}
\label{secequivarian}

\begin{Definition}[Rank-Aware Ordering]
\label{def:rank_aware_ordering}
Let $
\mathcal{C}_k
=
\{\sigma\in\mathcal{C}:\mathrm{rk}(\sigma)=k\}$ 
denote the set of rank-$k$ cells. For each
$\sigma\in\mathcal{C}_k$, we define its rank-aware structural signature as
\begin{equation}
\mathbf{s}_k(\sigma)
=
\bigl(
d_k^{-}(\sigma),
d_k^{+}(\sigma)
\bigr),
\end{equation}
where
\begin{equation}
d_k^{-}(\sigma)
=
\sum_{\tau\in\mathcal{C}_{k-1}}
\left|[I_k]_{\tau,\sigma}\right|,
\qquad
d_k^{+}(\sigma)
=
\sum_{\gamma\in\mathcal{C}_{k+1}}
\left|[I_{k+1}]_{\sigma,\gamma}\right|.
\end{equation}
Here, $d_k^{-}(\sigma)$ and $d_k^{+}(\sigma)$ denote the numbers of
incident lower- and higher-rank cells, respectively, with missing terms
at the boundary ranks set to zero.
Cells within each rank are lexicographically sorted according to
$\mathbf{s}_k(\sigma)$, with a fixed deterministic rule for resolving
ties. The resulting permutation $\pi_k$ defines the ordered rank-$k$
sequence $
X_k^{\mathrm{ord}}
=
P_{\pi_k}X_k,$ 
which is subsequently processed by the rank-specific selective
state-space encoder.
\end{Definition}

\begin{Definition}[Permutation Equivariance]

\label{def:permutation_equivariance}

Let $I_k \in \mathbb{R}^{n_{k-1}\times n_k}$ be the
incidence matrix and $H_k \in \mathbb{R}^{n_k\times d}$
be the rank-$k$ feature matrix.
Under arbitrary cell permutations $P_{k-1}$ and $P_k$,
let $I_k'=P_{k-1}I_kP_k^\top$ and $H_k'=P_kH_k$.
A mapping $\Phi$ is {permutation equivariant} if
$\Phi(I_k',H_k')=P_{k-1}\Phi(I_k,H_k)$.
\end{Definition}

Based on Definition \ref{def:permutation_equivariance},
we establish the permutation equivariance of
incidence-based aggregation.

\begin{Proposition}
\label{prop:incidence_equivariance}
{Let $I_k \in \mathbb{R}^{n_{k-1}\times n_k}$ be the incidence matrix between $(k-1)$-cells and $k$-cells, and let $H_k \in \mathbb{R}^{n_k \times d}$ be the rank-$k$ feature matrix. 
Let $P_{k-1}$ and $P_k$ be permutation matrices acting on the $(k-1)$-cells and $k$-cells, respectively. Under a relabeling of cells, suppose $I_k' = P_{k-1} I_k P_k^\top$, $H_k' = P_k H_k $. 
Then $I_k' H_k' = P_{k-1}(I_k H_k)$. Thus, $H_k \mapsto I_k H_k$ is permutation equivariant.}
\end{Proposition}

\begin{proof}[Proof for Proposition \ref{prop:incidence_equivariance}]
Assume a relabeling of $(k-1)$-cells and $k$-cells, parameterized by the permutation matrices $P_{k-1}$ and $P_k$, respectively. Under this transformation, the incidence matrix and the rank-$k$ feature matrix update as follows:
$ 
I_k' = P_{k-1} I_k P_k^\top,$ $H_k' = P_k H_k.
$ 
Evaluating the incidence-aggregated representation yields:
$
I_k' H_k' = (P_{k-1} I_k P_k^\top)(P_k H_k).
$ 
By Definition, the permutation matrix $P_k$ is orthogonal, which guarantees $P_k^\top P_k = \mathbf{I}$. Substituting this identity naturally simplifies the expression $
I_k' H_k' = P_{k-1} I_k (P_k^\top P_k) H_k 
= P_{k-1} I_k \mathbf{I} H_k 
= P_{k-1} (I_k H_k).$ 
Consequently, the aggregation map $H_k \mapsto I_k H_k$ is permutation equivariant with respect to any relabeling of the underlying complex.
\end{proof}

Lemma~\ref{lem:lifted_equivariance} states that incidence lifting is equivariant to rank-wise relabeling: under permutations $P_k$ of the $k$-cells, the lifted features transform as $X_k' = P_k X_k$, so cross-rank relations are carried along with the relabeling rather than destroyed by it. The claim concerns the lifting operator alone. The selective scan applied to these representations consumes them under a rank-aware ordering, and the lemma says nothing about its behavior under reorderings within a rank; layer equivariance is established separately for CCMamba-K in Lemma~\ref{lem:perm_equiv} and Lemma~\ref{lem:exact_factorization}.

\begin{Lemma}
\label{lem:lifted_equivariance}
Let $ {H}_k \in \mathbb{R}^{n_k \times d_k}$ be the rank-$k$ feature matrix, and $ {I}_k$ be the incidence matrix. The incidence-lifted representations $ {X}_0, {X}_1, {X}_2$ for rank-0 , rank-1 , and rank-2 cells, respectively :
\[
{X}_0 = [{H}_0 \,\|\, {I}_1{H}_1], \quad
{X}_1 = [{H}_1 \,\|\, {I}_1^\top H_0 \,\|\, {I}_2{H}_2], \quad
{X}_2 = [{H}_2 \,\|\, {I}_2^\top H_1],
\]
where $\|$ denotes channel-wise concatenation. Let ${P}_0, {P}_1, {P}_2$ be permutation matrices acting on 0-, 1-, and 2-cells, respectively. Suppose the incidence permuted matrices satisfy ${I}_1' = {P}_0 {I}_1 {P}_1^\top$, ${I}_2' = {P}_1 {I}_2 {P}_2^\top$, and ${H}_k' = {P}_k {H}_k$. Then the relabeled inputs satisfy: $
{X}_0' = {P}_0 {X}_0$, $ 
{X}_1' = {P}_1 {X}_1$, $ 
{X}_2' = {P}_2 {X}_2.$ 
Hence, the incidence-lifted inputs are rank-wise permutation equivariant.
\end{Lemma}

\begin{proof}[Proof of Lemma~\ref{lem:lifted_equivariance}]Assume a relabeling of $0$-, $1$-, and $2$-cells, defined by the permutation matrices $P_0$, $P_1$, and $P_2$, respectively. The incidence and feature matrices transform as follows:$$I_1' = P_0 I_1 P_1^\top, \qquad
I_2' = P_1 I_2 P_2^\top, \qquad
H_k' = P_k H_k, \quad \forall k \in \{0, 1, 2\}.$$We first prove that each incidence-based aggregation term transforms equivariantly. For the forward incidence aggregations, by Proposition~\ref{prop:incidence_equivariance}, we have:$$\begin{aligned}
I_1' H_1' = (P_0 I_1 P_1^\top)(P_1 H_1) = P_0 I_1 H_1, 
I_2' H_2' = (P_1 I_2 P_2^\top)(P_2 H_2) = P_1 I_2 H_2.
\end{aligned}$$Similarly, for the transpose-incidence aggregations, the transposed incidence matrices are:$$(I_1')^\top = P_1 I_1^\top P_0^\top, \qquad
(I_2')^\top = P_2 I_2^\top P_1^\top.$$Consequently, their corresponding aggregations yield:$$\begin{aligned}
(I_1')^\top H_0' = (P_1 I_1^\top P_0^\top)(P_0 H_0) = P_1 I_1^\top H_0, 
(I_2')^\top H_1' = (P_2 I_2^\top P_1^\top)(P_1 H_1) = P_2 I_2^\top H_1.
\end{aligned}$$

Since channel-wise concatenation with rank-wise permutations, we obtain the incidence-lifted inputs for the node, edge, and face features $X_0'$, $X_1'$, and $X_2'$, respectively:
\begin{equation}
\small
\begin{aligned}
X_0' &= [H_0' \,\|\, I_1'H_1'] = [P_0H_0 \,\|\, P_0(I_1H_1)] = P_0[H_0 \,\|\, I_1H_1]= P_0 X_0, \\
X_1' &= [H_1' \,\|\, (I_1')^\top H_0' \,\|\, I_2'H_2'] = [P_1H_1 \,\|\, P_1(I_1^\top H_0) \,\|\, P_1(I_2H_2)]= P_1[H_1 \,\|\, I_1^\top H_0 \,\|\, I_2H_2] = P_1 X_1, \\
X_2' &= [H_2' \,\|\, (I_2')^\top H_1'] = [P_2H_2 \,\|\, P_2(I_2^\top H_1)]= P_2[H_2 \,\|\, I_2^\top H_1]= P_2 X_2.
\end{aligned}
\end{equation}

It concludes that $X_k' = P_k X_k$, $\forall k \in \{0,1,2\}$. Thus, the incidence-lifted representations are rank-wise permutation equivariant.
\end{proof}



\appsubsection{Permutation equivariance on SSM layer of CCMamba-S}
\label{app:sec52}

\begin{proof}[\textbf{Proof for Proposition~\ref{prop:ssm_order_sensitivity}}]
We prove the claim in two steps. First, we make the block lower-triangular structure of $\mathbf{M}(\mathbf{x})$ fully explicit. Second, we exhibit a minimal counterexample at $T = 2$ that shows \eqref{eq:ssm_block} fails even for the simplest non-trivial permutation.

Since $\mathbf{M}_{ji} = 0$ for $i > j$, the mixing matrix admits the explicit block lower-triangular form
\begin{equation}\small
\begin{aligned}
\mathbf{M}(\mathbf{x})
&=
\begin{bmatrix}
 \mathbf{C}_0^\top \bar{\mathbf{B}}_0 & \mathbf{0} & \mathbf{0} & \cdots & \mathbf{0} \\[2pt]
 \mathbf{C}_1^\top \bar{\mathbf{A}}_1 \bar{\mathbf{B}}_0 & \mathbf{C}_1^\top \bar{\mathbf{B}}_1 & \mathbf{0} & \cdots & \mathbf{0} \\[2pt]
 \mathbf{C}_2^\top \bar{\mathbf{A}}_2 \bar{\mathbf{A}}_1 \bar{\mathbf{B}}_0 & \mathbf{C}_2^\top \bar{\mathbf{A}}_2 \bar{\mathbf{B}}_1 & \mathbf{C}_2^\top \bar{\mathbf{B}}_2 & \cdots & \mathbf{0} \\[2pt]
 \vdots & \vdots & \vdots & \ddots & \vdots \\[2pt]
 \mathbf{C}_{T-1}^\top \!\!\prod_{t=1}^{T-1}\!\bar{\mathbf{A}}_t \bar{\mathbf{B}}_0 &
 \mathbf{C}_{T-1}^\top \!\!\prod_{t=2}^{T-1}\!\bar{\mathbf{A}}_t \bar{\mathbf{B}}_1 &
 \mathbf{C}_{T-1}^\top \!\!\prod_{t=3}^{T-1}\!\bar{\mathbf{A}}_t \bar{\mathbf{B}}_2 &
 \cdots &
 \mathbf{C}_{T-1}^\top \bar{\mathbf{B}}_{T-1}
\end{bmatrix}.
\end{aligned}
\label{eq:M_expanded}
\end{equation}
Two structural facts follow directly from \eqref{eq:M_expanded}: \blackcircled{1} The nonzero pattern is strictly lower-triangular by blocks, then output position $j$ depends only on input positions $i \leq j$. \blackcircled{2} Each entry $\mathbf{M}_{ji}$ is a product of consecutive transition operators indexed by the interval $[i+1, j]$, and the coefficient depends not only on the identities of $i$ and $j$, but on the entire ordered chain $\bar{\mathbf{A}}_{i+1}, \bar{\mathbf{A}}_{i+2}, \ldots, \bar{\mathbf{A}}_j$ traversed between them. 

For a selective SSM, the parameters $(\bar{\mathbf{A}}_t, \bar{\mathbf{B}}_t, \mathbf{C}_t)$ are input-dependent: $\bar{\mathbf{A}}_t = \bar{\mathbf{A}}(x_t)$, $\bar{\mathbf{B}}_t = \bar{\mathbf{B}}(x_t)$, $\mathbf{C}_t = \mathbf{C}(x_t)$. Hence permuting $\mathbf{x}$ permutes the underlying operator sequence, and both (a) and (b) are affected.
At $T = 2$, It suffices to show $
 \mathbf{M}(\mathbf{P}\mathbf{x})\mathbf{P}
 =
 \mathbf{P}\mathbf{M}(\mathbf{x})$ fails for a single choice of $\mathbf{x}$, $\mathbf{P}$, and model parameters. Take $T = 2$, $\mathbf{x} = [x_0, x_1]^\top$ with $x_0 \neq x_1$, and let $\mathbf{P}$ be the swap $\mathbf{P} = \begin{bmatrix} 0 & 1 \\ 1 & 0 \end{bmatrix}$. Then $\mathbf{P}\mathbf{x} = [x_1, x_0]^\top$. 
By \eqref{eq:M_expanded}, the mixing matrix on the original input is
\begin{equation}
 \mathbf{M}(\mathbf{x})
 =
 \begin{bmatrix}
 \mathbf{C}(x_0)^\top \bar{\mathbf{B}}(x_0) & \mathbf{0} \\[2pt]
 \mathbf{C}(x_1)^\top \bar{\mathbf{A}}(x_1)\,\bar{\mathbf{B}}(x_0) & \mathbf{C}(x_1)^\top \bar{\mathbf{B}}(x_1)
 \end{bmatrix},
\end{equation}
and on the permuted input
\begin{equation}
 \mathbf{M}(\mathbf{P}\mathbf{x})
 =
 \begin{bmatrix}
 \mathbf{C}(x_1)^\top \bar{\mathbf{B}}(x_1) & \mathbf{0} \\[2pt]
 \mathbf{C}(x_0)^\top \bar{\mathbf{A}}(x_0)\,\bar{\mathbf{B}}(x_1) & \mathbf{C}(x_0)^\top \bar{\mathbf{B}}(x_0)
 \end{bmatrix}.
\end{equation}
Multiplying on the right by $\mathbf{P}$ swaps the columns:
\begin{equation}
 \mathbf{M}(\mathbf{P}\mathbf{x})\mathbf{P}
 =
 \begin{bmatrix}
 \mathbf{0} & \mathbf{C}(x_1)^\top \bar{\mathbf{B}}(x_1) \\[2pt]
 \mathbf{C}(x_0)^\top \bar{\mathbf{B}}(x_0) & \mathbf{C}(x_0)^\top \bar{\mathbf{A}}(x_0)\,\bar{\mathbf{B}}(x_1)
 \end{bmatrix}.
 \label{eq:lhs}
\end{equation}
Multiplying $\mathbf{M}(\mathbf{x})$ on the left by $\mathbf{P}$ swaps the rows:
\begin{equation}
 \mathbf{P}\mathbf{M}(\mathbf{x})
 =
 \begin{bmatrix}
 \mathbf{C}(x_1)^\top \bar{\mathbf{A}}(x_1)\,\bar{\mathbf{B}}(x_0) & \mathbf{C}(x_1)^\top \bar{\mathbf{B}}(x_1) \\[2pt]
 \mathbf{C}(x_0)^\top \bar{\mathbf{B}}(x_0) & \mathbf{0}
 \end{bmatrix}.
 \label{eq:rhs}
\end{equation}

Comparing \eqref{eq:lhs} and \eqref{eq:rhs} block by block, the anti-diagonal blocks agree, while the diagonal blocks do not: the $(0,0)$ block is $\mathbf{0}$ on the left but $\mathbf{C}(x_1)^\top \bar{\mathbf{A}}(x_1)\bar{\mathbf{B}}(x_0)$ on the right, and the $(1,1)$ block is $\mathbf{C}(x_0)^\top \bar{\mathbf{A}}(x_0)\bar{\mathbf{B}}(x_1)$ on the left but $\mathbf{0}$ on the right. Both would have to vanish for $\mathbf{M}(\mathbf{P}\mathbf{x})\mathbf{P} = \mathbf{P}\mathbf{M}(\mathbf{x})$ to hold, which requires $\bar{\mathbf{B}}(x_0)$ to lie in the kernel of $\mathbf{C}(x_1)^\top\bar{\mathbf{A}}(x_1)$ and $\bar{\mathbf{B}}(x_1)$ in the kernel of $\mathbf{C}(x_0)^\top\bar{\mathbf{A}}(x_0)$, which is a degenerate configuration that no selective parameterization enforces. 
Since $\mathbf{M}$ depends on its input, failure of the matrix identity
$\mathbf{M}(\mathbf{P}\mathbf{x})\mathbf{P}
=
\mathbf{P}\mathbf{M}(\mathbf{x})$
does not by itself imply that the induced map
$f(\mathbf{x})=\mathbf{M}(\mathbf{x})\mathbf{x}$
fails to be permutation-equivariant. It is therefore sufficient to exhibit a valid
causal selective-scan parameterization and an input for which equivariance fails.

Consider the scalar case with
$\mathbf{C}(x)=\bar{\mathbf{B}}(x)=1$
and
$\bar{\mathbf{A}}(x)=a\neq 0$.
Then $
f(\mathbf{x})=(x_0,\,a x_0+x_1)$. 
For the swap permutation $\mathbf{P}$, $
f(\mathbf{P}\mathbf{x})
=
(x_1,\,a x_1+x_0) $, $ 
\mathbf{P}f(\mathbf{x})
=
(a x_0+x_1,\,x_0) $. 
For generic nonzero inputs these two expressions are different. Hence there exist
valid causal selective-scan parameters and inputs for which
 $
f(\mathbf{P}\mathbf{x})\neq \mathbf{P}f(\mathbf{x}) $. 
Therefore, causal selective scans are {not permutation-equivariant in general}
with respect to arbitrary token reorderings. This establishes that permutation
equivariance is not guaranteed by the causal selective-scan architecture itself.
\end{proof}



\appsubsection{Permutation equivariance on incidence-masked layer of CCMamba-K}

\begin{proof}[\textbf{Proof for Lemma~\ref{lem:perm_equiv}}]
Write $\mathcal F(\mathbf X;\mathcal{CC})_\sigma = \big[\psi(q_\sigma)^{\top}\mathbf S_\sigma \,\big\|\, \mathbf z_\sigma\big]$
for the layer of Definition~\ref{def:kernel_structural_ssm}, where
$q_\sigma=\mathbf W_QX_\sigma$, $k_\tau=\mathbf W_KX_\tau$, $v_\tau=\mathbf W_VX_\tau$,
and $\mathbf S_\sigma,\mathbf z_\sigma$ are given by \eqref{eq:kernel_state}.
Let $\pi:\mathcal{CC}_1\to\mathcal{CC}_2$ be a rank- and incidence-preserving
bijection with permutation matrix $\mathbf P_\pi$, so that the relabeled input
satisfies $(\mathbf P_\pi\mathbf X)_{\pi(\sigma)} = X_\sigma$ for every
$\sigma\in\mathcal{CC}_1$.

Since $\mathbf W_Q,\mathbf W_K,\mathbf W_V$ are shared linear maps applied
identically to every cell regardless of rank labeling, $
q'_{\pi(\sigma)} = \mathbf W_Q(\mathbf P_\pi\mathbf X)_{\pi(\sigma)}
= \mathbf W_Q X_\sigma = q_\sigma$, 
and likewise $k'_{\pi(\tau)}=k_\tau$, $v'_{\pi(\tau)}=v_\tau$, for all $\sigma,\tau$. 
Because $\pi$ preserves rank and incidence, $\pi(\mathcal N(\sigma))=\mathcal
N(\pi(\sigma))$, and the pairwise invariants of Definition~\ref{def:pair_invariants}
are preserved: $\zeta(\pi(\sigma))=\zeta(\sigma)$ and
$\iota(\pi(\sigma),\pi(\tau))=\iota(\sigma,\tau)$. Since $\{a_{\sigma\tau}\}$ is
index-free structural (Definition~\ref{def:index_free}), $a_{\sigma\tau}$ is a
function of $\zeta(\sigma),\zeta(\tau),\iota(\sigma,\tau)$ and the features
$X_\sigma,X_\tau$ alone. Combined with $q'_{\pi(\sigma)}=q_\sigma, k'_{\pi(\tau)}=k_\tau$, $v'_{\pi(\tau)}=v_\tau$, this gives $
a'_{\pi(\sigma)\pi(\tau)} = \alpha\big(\zeta(\pi(\sigma)),\zeta(\pi(\tau)),
\iota(\pi(\sigma),\pi(\tau)),X'_{\pi(\sigma)},X'_{\pi(\tau)}\big)
= \alpha\big(\zeta(\sigma),\zeta(\tau),\iota(\sigma,\tau),X_\sigma,X_\tau\big)
= a_{\sigma\tau}$. 

Further, $\tau'=\pi(\tau)$ as a bijection of $\mathcal N(\sigma)$ onto
$\mathcal N(\pi(\sigma))$, then 
\begin{equation}
\mathbf S'_{\pi(\sigma)}
=\!\!\sum_{\tau'\in\mathcal N(\pi(\sigma))}\!\! a'_{\pi(\sigma)\tau'}\,
\psi(k'_{\tau'})\otimes v'_{\tau'}
=\!\!\sum_{\tau\in\mathcal N(\sigma)}\!\! a_{\sigma\tau}\,\psi(k_\tau)\otimes v_\tau
=\mathbf S_\sigma,
\end{equation}
and by the identical argument $\mathbf z'_{\pi(\sigma)}=\mathbf z_\sigma$. 
Since $q'_{\pi(\sigma)}=q_\sigma$ and $\mathbf S'_{\pi(\sigma)}=\mathbf
S_\sigma$, $\mathbf z'_{\pi(\sigma)}=\mathbf z_\sigma$,
\begin{equation}
\mathcal F(\mathbf P_\pi\mathbf X;\mathcal{CC}_2)_{\pi(\sigma)}
= \big[\psi(q'_{\pi(\sigma)})^{\top}\mathbf S'_{\pi(\sigma)} \,\big\|\,
\mathbf z'_{\pi(\sigma)}\big]
= \big[\psi(q_\sigma)^{\top}\mathbf S_\sigma \,\big\|\, \mathbf z_\sigma\big]
= \mathcal F(\mathbf X;\mathcal{CC}_1)_\sigma.
\end{equation}
Since this holds for every $\sigma\in\mathcal{CC}_1$ and $\pi$ is a bijection,
stacking over all cells gives
$\mathcal F(\mathbf P_\pi\mathbf X;\mathcal{CC}_2)=\mathbf P_\pi\,\mathcal
F(\mathbf X;\mathcal{CC}_1)$. Taking $\mathcal{CC}_1=\mathcal{CC}_2=\mathcal{CC}$
and $\pi$ an automorphism of $\mathcal{CC}$ shows the layer is equivariant to
automorphisms.
\end{proof}

\begin{Remark}[Structural neighbourhood of CCMamba-K]
For practical CCMamba-K, $\mathcal N(\sigma)$ consists of the immediate
adjacent-rank incidence neighbours of $\sigma$. For a rank-$k$ cell,
$
\mathcal N(\sigma)
=
\mathcal N_{k-1\to k}(\sigma)
\cup
\mathcal N_{k+1\to k}(\sigma),
$
with out-of-range ranks omitted. In a $2$-dimensional complex, this gives
\begin{align}
\mathcal N(v) &= \mathcal N_{1\to 0}(v),\\
\mathcal N(e) &= \mathcal N_{0\to 1}(e)\cup \mathcal N_{2\to 1}(e),\\
\mathcal N(f) &= \mathcal N_{1\to 2}(f).
\end{align} 
We do not additionally include same-rank adjacency induced by shared
boundary or co-boundary cells, nor explicit multi-hop relations. Multi-hop
information is obtained implicitly by stacking CCMamba layers.
\end{Remark}

\begin{proof}[\textbf{Proof for Lemma~\ref{lem:exact_factorization}}]
Fix a cell $\sigma\in\mathcal C$. By \eqref{eq:kernel_state},
$\mathbf S_\sigma=\sum_{\tau\in\mathcal N(\sigma)}a_{\sigma\tau}\,\psi(k_\tau)\otimes v_\tau$,
and Definition~\ref{def:index_free} sets $a_{\sigma\tau}=0$ for $\tau\notin\mathcal N(\sigma)$, so the sum extends to all of $\mathcal C$ without changing its value:
$\mathbf S_\sigma=\sum_{\tau\in\mathcal C}a_{\sigma\tau}\,\psi(k_\tau)\otimes v_\tau$.
By \eqref{eq:kernel_readout}, the first block of the output at $\sigma$ is $\psi(q_\sigma)^{\top}\mathbf S_\sigma$, which bilinearity expands as
\begin{equation} 
\psi(q_\sigma)^{\top}\mathbf S_\sigma
=\sum_{\tau\in\mathcal C}a_{\sigma\tau}\,\big(\psi(q_\sigma)^{\top}\psi(k_\tau)\big)\,v_\tau .
\end{equation}
Setting $\mathbf M_{\sigma\tau}:=a_{\sigma\tau}\,\psi(q_\sigma)^{\top}\psi(k_\tau)$ for every pair $\sigma,\tau\in\mathcal C$, this becomes $\psi(q_\sigma)^{\top}\mathbf S_\sigma=\sum_{\tau\in\mathcal C}\mathbf M_{\sigma\tau}\,v_\tau$, so the first output block equals $\mathbf M\mathbf V$, where $\mathbf M=[\mathbf M_{\sigma\tau}]$ and $\mathbf V$ stacks the $v_\tau$ row-wise. This is the counterpart on $\mathcal{CC}$ of the sequence mixing $y=\mathbf M(\mathbf x)\mathbf x$ in \eqref{eq:ssm_mixing}.

Let $\boldsymbol\Psi_Q,\boldsymbol\Psi_K$ stack $\psi(q_\sigma)^{\top}$ and $\psi(k_\tau)^{\top}$ row-wise over $\mathcal C$, so that $(\boldsymbol\Psi_Q\boldsymbol\Psi_K^{\top})_{\sigma\tau}=\psi(q_\sigma)^{\top}\psi(k_\tau)$, and let $[\mathbf L_{\mathcal{CC}}]_{\sigma\tau}=a_{\sigma\tau}$, the index-free structural coefficients of Definition~\ref{def:index_free}, supported on $\{(\sigma,\tau):\tau\in\mathcal N(\sigma)\}$. 
$
\mathbf M_{\sigma\tau}
=[\mathbf L_{\mathcal{CC}}]_{\sigma\tau}\cdot(\boldsymbol\Psi_Q\boldsymbol\Psi_K^{\top})_{\sigma\tau},
$ hence 
$\mathbf M=\mathbf L_{\mathcal{CC}}\circ\big(\boldsymbol\Psi_Q\boldsymbol\Psi_K^{\top}\big)$, 
with $\circ$ the Hadamard product. 
The two factors play the roles they do in \eqref{eq:ssm_mixing}. The factor $\boldsymbol\Psi_Q\boldsymbol\Psi_K^{\top}$ has rank at most $r:=\dim\mathcal H_\psi$ and depends only on the features through $q,k$, not on $\mathcal{CC}$; it is the analogue of the low-rank factor $\mathbf C_j^{\top}\bar{\mathbf B}_i$. All dependence on the complex sits in $\mathbf L_{\mathcal{CC}}$, whose nonzero pattern is the incidence structure of $\mathcal{CC}$ rather than the causal support $\{(j,i):i\le j\}$. Thus, $\mathbf M$ admits an exact support-weighted factorization, $
\mathbf M
=
\mathbf L_{\mathcal{CC}}(\mathbf X)
\circ
(\Psi_Q\Psi_K^\top),$ 
where $\mathbf L_{\mathcal{CC}}(\mathbf X)$ has incidence-defined support
and $\Psi_Q\Psi_K^\top$ provides the factorized kernel interaction. Although $\Psi_Q\Psi_K^\top$ has rank at most the kernel feature
dimension, the Hadamard product $\mathbf M$ itself need not be low rank.
\end{proof}

\begin{Remark}[What restores equivariance, and what the kernel is for]
\label{rem:two_roles}
The equivariance result in Lemma~\ref{lem:perm_equiv} relies on two
structural conditions. First, the interaction support is given by the
incidence-induced neighbourhood $\mathcal N(\sigma)$, which transforms
under rank- and incidence-preserving relabelings,
$\mathcal N(\pi\sigma)=\pi(\mathcal N(\sigma))$, rather than by a
position-dependent causal prefix. Second, the coefficients
$a_{\sigma\tau}$ are index-free and therefore satisfy
$a'_{\pi\sigma,\pi\tau}=a_{\sigma\tau}$. Apart from being applied
pointwise and shared across cells, the equivariance proof does not require
injectivity or other special properties of the feature map $\psi$. Thus, permutation equivariance is a consequence of equivariant support
and index-free coefficients, rather than of kernelization itself. For
example, an attention layer with equivariant logits and softmax
normalization over the same incidence neighbourhoods would also be
permutation-equivariant.

The kernel plays a different role. A finite-dimensional feature map
expresses the content interaction as
$\psi(q_\sigma)^\top\psi(k_\tau)$ and permits the value-weighted
neighbourhood information to be accumulated into the fixed-size aggregate
$\mathbf S_\sigma$. Consequently, the first output block admits the exact
support-weighted factorization of Lemma~\ref{lem:exact_factorization}.
For fixed feature dimensions, this aggregation can be evaluated over the
nonzero incidence relations without constructing a dense pairwise
interaction matrix. Standard softmax attention does not admit the same
exact finite-dimensional bilinear factorization, although sparse softmax
attention over the same incidence support can likewise be evaluated
without dense all-pairs attention.
\end{Remark}

\begin{Remark}[Implementation of structural coefficients $a_{\sigma,\tau}$.] \label{remark01}
For each typed relation matrix $R$ associated with a neighbourhood route,
we instantiate the index-free coefficient as $
a_{\sigma\tau}
=
g^{\mathrm{str}}_{\sigma\tau}
g^{\Delta}_{\sigma\tau}
\mathbf 1[\tau\in\mathcal N(\sigma)],$
where $\sigma$ denotes the destination cell, $\tau$ the source cell, and $w_{\sigma\tau}=|R_{\sigma\tau}|$ is the magnitude of their relation weight. For the corresponding relation
graph, we define the destination and source degrees as $d_\sigma=\sum_{\tau}|R_{\sigma\tau}|,$
$
d_\tau=\sum_{\sigma}|R_{\sigma\tau}|,$ respectively. The two gates are
\begin{align}
g^{\mathrm{str}}_{\sigma\tau}
&=
\operatorname{sigmoid}\!\left(
\mathrm{MLP}_{\mathrm{str}}
\left[
w_{\sigma\tau},
(d_\tau+1)^{-1/2},
(d_\sigma+1)^{-1/2}
\right]
\right),\\
g^{\Delta}_{\sigma\tau}
&=
\operatorname{sigmoid}\!\left(
\mathrm{MLP}_{\Delta}
\left[
h_\sigma,
w_{\sigma\tau}
\right]
\right).
\end{align}
The support indicator $\mathbf 1[\tau\in\mathcal N_R(\sigma)]$
determines which source--destination pairs may interact.
The structural gate $g^{\mathrm{str}}_{\sigma\tau}$ modulates each
admissible interaction using only relation and degree information,
whereas $g^{\Delta}_{\sigma\tau}$ further conditions this coefficient
on the representation $h_\sigma$ of the destination cell.
The source feature $h_\tau$ does not enter these gates directly;
source--target content interaction is introduced separately by the
kernel term $\psi(q_\sigma)^\top\psi(k_\tau)$. 
The MLP parameters are shared across cell pairs within each relation type .
Under a rank- and incidence-preserving relabeling, a typed relation
matrix transforms as $
R' = P_{\mathrm{dst}} R P_{\mathrm{src}}^\top, $
so relation weights and the corresponding source and destination degrees
are permuted consistently, while
$h'_{\pi\sigma}=h_\sigma$ for transformed cell features.
Consequently, $
a'_{\pi\sigma,\pi\tau}=a_{\sigma\tau} $, 
and the implemented coefficients satisfy the index-free condition in
Definition~\ref{def:index_free}. 

{The target-conditioned gate regulates information
reception according to the destination cell state,
while source features enter through the kernel key
and value projections. This separates reception
control from source-target content matching,
avoiding an additional source-dependent gating
path that may overlap with the kernel interaction.}
\end{Remark}

\appsubsection{Expressive Power of CCMamba} 
\label{sec:express}


We characterize the discriminative power of CCMamba-K in terms of the
combinatorial-complex Weisfeiler--Lehman refinement. The section is organized so
that each statement uses only the ones preceding it: Definitions~\ref{def:labeled_cc}--\ref{def:ccwl_distinguish}
fix the refinement, Proposition~\ref{prop:ccwl_sound} records its soundness,
Lemma~\ref{lem:layer_is_multiset_fn} and Proposition~\ref{prop:ccwl_upper} establish
the \emph{upper} bound, Lemma~\ref{lem:multiset_injectivity} and
Proposition~\ref{prop:mean_collapse} supply the ingredients of the \emph{lower}
bound, and Theorem~\ref{thm:kernel_wl} combines the two.

\begin{Definition}[\textbf{Labeled combinatorial complex}]
\label{def:labeled_cc}
A labeled combinatorial complex is a combinatorial complex
$\mathcal{CC}=(\mathcal S,\mathcal C,\mathrm{rk})$ with a colouring
$\ell:\mathcal C\to\mathbb N$. For a cell $\sigma\in\mathcal C$ we call
$\ell(\sigma)$ its label.
\end{Definition}

 \begin{Definition}[1-CCWL refinement] \label{def:ccwl}
Let $\mathcal N_{r\to k}(\sigma)$ denote the set of rank-$r$ source cells
incident to a rank-$k$ target cell $\sigma$, and
$\mathcal R(\sigma)\subseteq\{0,1,2\}$ its set of incident ranks.
We initialize
$
\ell^{(0)}_\sigma
=
\mathrm{HASH}_0\!\left(\mathrm{rk}(\sigma),x_\sigma\right),
$ 
where $\mathrm{HASH}_0$ is injective; for featureless complexes,
$x_\sigma$ is taken to be constant within each rank.
The Combinatorial Complex Weisfeiler--Lehman (CCWL) refinement iterates
\begin{equation}
 \label{eq:hash} 
\ell^{(t+1)}_\sigma
=
\mathrm{HASH}\!\left(
\ell^{(t)}_\sigma,
\left(
\{\!\{\ell^{(t)}_\tau\}\!\}_{\tau\in\mathcal N_{r\to k}(\sigma)}
\right)_{r\in\mathcal R(\sigma)}
\right),
\qquad k=\mathrm{rk}(\sigma),
\end{equation}
where $\mathrm{HASH}$ is injective on its countable domain and
$\{\!\{\cdot\}\!\}$ denotes a multiset.
\end{Definition}

 
Instantiating \eqref{eq:hash} on a $2$-dimensional complex recovers the familiar
node/edge/face form: with $E_v$ the edges incident to node $v$, $V_e$ and $F_e$ the
nodes and faces incident to edge $e$, and $E_f$ the edges incident to face $f$,
\begin{equation}
\label{eq:hash_ranks}
\begin{aligned}
\ell_v^{(t+1)} &= \mathrm{HASH}\big(\ell_v^{(t)},\,\{\!\{\ell_e^{(t)}\}\!\}_{e\in E_v}\big), \quad E_v = \mathcal N_{1\to 0}(v) \\
\ell_e^{(t+1)} &= \mathrm{HASH}\big(\ell_e^{(t)},\,\{\!\{\ell_v^{(t)}\}\!\}_{v\in V_e},\,\{\!\{\ell_f^{(t)}\}\!\}_{f\in F_e}\big), \quad V_e = \mathcal N_{0\to 1}(e), F_e = \mathcal N_{2\to 1}(e) \\
\ell_f^{(t+1)} &= \mathrm{HASH}\big(\ell_f^{(t)},\,\{\!\{\ell_e^{(t)}\}\!\}_{e\in E_f}\big). E_f = \mathcal N_{1\to 2}(f)
\end{aligned}
\end{equation}
 
\begin{Definition}[\textbf{Distinguishability}]
\label{def:ccwl_distinguish}
$1$-CCWL \emph{distinguishes} $\mathcal{CC}_1$ and $\mathcal{CC}_2$ if there is
$t\ge 0$ with
\begin{equation}
\label{eq:ccwl_diff}
\{\!\{\ell^{(t)}_{\mathcal{CC}_1,\sigma}:\sigma\in\mathcal{CC}_1\}\!\}
\;\neq\;
\{\!\{\ell^{(t)}_{\mathcal{CC}_2,\sigma}:\sigma\in\mathcal{CC}_2\}\!\}.
\end{equation}
\end{Definition}
 
\begin{Proposition}
\label{prop:ccwl_sound}
If $1$-CCWL distinguishes two attributed combinatorial complexes
$\mathcal{CC}_1$ and $\mathcal{CC}_2$, then they are non-isomorphic under any
rank-, incidence-, and feature-preserving bijection.
\end{Proposition}
 
\begin{proof}
We prove the contrapositive. Let
$\varphi:\mathcal{CC}_1\to\mathcal{CC}_2$ be a rank-, incidence-, and
feature-preserving bijection, so that
$\mathrm{rk}(\varphi(\sigma))=\mathrm{rk}(\sigma)$,
$x_{\varphi(\sigma)}=x_\sigma$, and $
\varphi\!\left(\mathcal N_{r\to k}(\sigma)\right)
=
\mathcal N_{r\to k}(\varphi(\sigma))$
for all $\sigma$ and $r$, where $k=\mathrm{rk}(\sigma)$. We claim
\begin{equation}
\ell^{(t)}_{\mathcal{CC}_2,\varphi(\sigma)}
=
\ell^{(t)}_{\mathcal{CC}_1,\sigma}
\qquad
\text{for all }t\ge0,\ \sigma\in\mathcal{CC}_1.
\label{star}
\end{equation}
For $t=0$, this holds because $\varphi$ preserves rank and initial features.
Assuming \eqref{star} at round $t$, incidence preservation makes $\varphi$
restrict to a bijection $
\mathcal N_{r\to k}(\sigma)
\to
\mathcal N_{r\to k}(\varphi(\sigma))$ 
for each $r$, and the inductive hypothesis equates the labels of corresponding
cells. Hence, the neighbour multisets in \eqref{eq:hash} coincide, and
\eqref{star} holds at round $t+1$. Since $\varphi$ is a bijection, the global
label multisets agree at every round $t$.
\end{proof}

The upper bound needs only that a layer {is a function of} the cell's own
representation together with its neighbour multisets not that it is injective.

\begin{Lemma}[A CCMamba layer is a multiset function]
\label{lem:layer_is_multiset_fn}
Let $\mathcal A$ denote one CCMamba-K layer followed by $\phi_2$ and $\phi_1$.
There is a map $\Lambda$, independent of the complex and of any cell indexing,
with
\begin{equation}
\label{eq:layer_fn}
h^{(t+1)}_\sigma
=\Lambda\Big(h^{(t)}_\sigma,\;
 \big(\{\!\{h^{(t)}_\tau\}\!\}_{\tau\in\mathcal N_{r\to k}(\sigma).}\big)_{r\in\mathcal R(\sigma)}\Big),
\qquad k=\mathrm{rk}(\sigma).
\end{equation}
Consequently, if
$\ell^{(j)}_{\mathcal{CC}_1,\sigma_1}=\ell^{(j)}_{\mathcal{CC}_2,\sigma_2}$ for all
$j\le t$, then
$h^{(t)}_{\mathcal{CC}_1,\sigma_1}=h^{(t)}_{\mathcal{CC}_2,\sigma_2}$.
\end{Lemma}
 
\begin{proof}
By \eqref{eq:lift}, the lifted input $X^{(t)}_k$ is assembled from $H_k$ and the incidence products $I_k^\top H_{k-1}$, $I_{k+1}H_{k+1}$, each a sum over an incidence-induced neighbourhood and hence a function of the corresponding multiset. By \eqref{eq:kernel_state}, the state $(\mathbf S_\sigma,\mathbf z_\sigma)$ is likewise a sum over $\mathcal N(\sigma)$; $\mathrm{Combiner}$ in \eqref{eq:rankagg} sums over $\mathcal N_{r\to k}(\sigma).$; and $\phi_2,\phi_1$ act on the resulting aggregates, applied identically at every cell. No step reads a cell index, by Lemma~\ref{lem:perm_equiv}. Composing these maps yields $\Lambda$, which depends on the layer parameters alone.

Assume the initial colour $\ell^{(0)}_\sigma$ encodes $\mathrm{rk}(\sigma)$ together with the input feature, so that $\ell^{(0)}_{\sigma_1}=\ell^{(0)}_{\sigma_2}$ implies $h^{(0)}_{\sigma_1}=h^{(0)}_{\sigma_2}$ and $\mathcal R(\sigma_1)=\mathcal R(\sigma_2)$. We show by induction on $t$ that $\ell^{(t)}_{\sigma_1}=\ell^{(t)}_{\sigma_2}$ implies $h^{(t)}_{\sigma_1}=h^{(t)}_{\sigma_2}$; the base case is the above. 
Suppose the claim holds at $t$ and let $\ell^{(t+1)}_{\sigma_1}=\ell^{(t+1)}_{\sigma_2}$. Since $\mathrm{HASH}$ is injective, \eqref{eq:hash} gives $\ell^{(t)}_{\sigma_1}=\ell^{(t)}_{\sigma_2}$ and, for each $r$, $
\{\!\{\ell^{(t)}_\tau\}\!\}_{\tau\in\mathcal N_{r\to k}(\sigma_1)}
=\{\!\{\ell^{(t)}_\tau\}\!\}_{\tau\in\mathcal N_{r\to k}(\sigma_2)}$ . 
Fix a bijection $\pi_r:\mathcal N_{r\to k}(\sigma_1)\to\mathcal N_{r\to k}(\sigma_2)$ with $\ell^{(t)}_\tau=\ell^{(t)}_{\pi_r(\tau)}$, which the multiset equality provides. Applying the inductive hypothesis to each pair $(\tau,\pi_r(\tau))$ gives $h^{(t)}_\tau=h^{(t)}_{\pi_r(\tau)}$, so the feature multisets coincide as well. Both arguments of $\Lambda$ therefore agree at $\sigma_1$ and $\sigma_2$, and \eqref{eq:layer_fn} yields $h^{(t+1)}_{\sigma_1}=h^{(t+1)}_{\sigma_2}$. 
Since colour refinement is monotone, $\ell^{(t)}_{\sigma_1}=\ell^{(t)}_{\sigma_2}$ implies $\ell^{(j)}_{\sigma_1}=\ell^{(j)}_{\sigma_2}$ for every $j\le t$, as $\ell^{(j)}$ is recoverable from $\ell^{(t)}$ through the injective hashes, then the hypothesis of the lemma may equivalently be stated at round $t$ alone.
\end{proof}
 
\begin{Proposition}[$1$-CCWL upper bound for CCMamba-K]
\label{prop:ccwl_upper}
Assume that each CCMamba-K layer satisfies the conditions of
Lemma~\ref{lem:layer_is_multiset_fn}, and that $\mathrm{READOUT}$ is
permutation-invariant. For any two combinatorial complexes
$\mathcal{CC}_1$ and $\mathcal{CC}_2$, if $1$-CCWL does not distinguish them,
then $
\mathcal A(\mathcal{CC}_1)=\mathcal A(\mathcal{CC}_2) $. 
Equivalently, if
$\mathcal A(\mathcal{CC}_1)\neq\mathcal A(\mathcal{CC}_2)$,
then $1$-CCWL distinguishes $\mathcal{CC}_1$ and $\mathcal{CC}_2$.
\end{Proposition}

\begin{proof}
Suppose $1$-CCWL does not distinguish
$\mathcal{CC}_1$ and $\mathcal{CC}_2$.
Then, at every refinement round, the two complexes have the same multiset of
$1$-CCWL colours. By Lemma~\ref{lem:layer_is_multiset_fn}, cells with the same
$1$-CCWL colour receive the same CCMamba-K representation. Hence, at every
network depth $T$,
\begin{equation}
\{\!\{h^{(T)}_{\mathcal{CC}_1,\sigma}:
\sigma\in\mathcal{CC}_1\}\!\}
=
\{\!\{h^{(T)}_{\mathcal{CC}_2,\sigma}:
\sigma\in\mathcal{CC}_2\}\!\}.
\end{equation}
Since $\mathrm{READOUT}$ is permutation-invariant, equal multisets of final
cell representations yield equal outputs $
\mathcal A(\mathcal{CC}_1)=\mathcal A(\mathcal{CC}_2) $. 
The stated implication follows by contraposition.
\end{proof}


\begin{Proposition}
\label{prop:mean_collapse}
Let $\tilde y_\sigma=\psi(q_\sigma)^{\top}\mathbf S_\sigma\big/
\psi(q_\sigma)^{\top}\mathbf z_\sigma$ be the normalized variant of
\eqref{eq:kernel_readout}, with $a_{\sigma\tau}\equiv1$ on $\mathcal N(\sigma)$.
Then $\tilde y_\sigma$ is a weighted mean of $\{v_\tau\}_{\tau\in\mathcal N(\sigma)}$
and is invariant to uniform duplication of the neighbourhood multiset:
$\mathcal M$ and $m\mathcal M$ yield the same output for any $m\in\mathbb N$.
Consequently, normalization collapses multiset distinctions that $1$-CCWL
preserves.
\end{Proposition}
 
\begin{proof}
Take $\sigma_1,\sigma_2$ of equal rank with $\mathcal M_1=\{\!\{u\}\!\}$,
$\mathcal M_2=\{\!\{u,u\}\!\}$, and write $k_u=\mathbf W_Ku$, $v_u=\mathbf W_Vu$.
Then $\mathbf S_{\sigma_2}=2\mathbf S_{\sigma_1}$ and
$\mathbf z_{\sigma_2}=2\mathbf z_{\sigma_1}$, and the factor cancels:
$\tilde y_{\sigma_1}=\tilde y_{\sigma_2}=v_u$ for every $\psi,\mathbf W_K,\mathbf W_V$.
The same cancellation holds for $\mathcal M\mapsto m\mathcal M$, $m\in\mathbb N$.
Since \eqref{eq:hash} assigns $\sigma_1,\sigma_2$ distinct colours, the claim follows.
\end{proof}

Proposition~\ref{prop:mean_collapse} motivates retaining the unnormalized
aggregate $\mathbf z_\sigma$ in \eqref{eq:kernel_readout}, and the same argument
constrains $\mathrm{Combine}_r$ in \eqref{eq:rankagg} for both instantiations. We
next characterize when this aggregate uniquely represents a neighbourhood
multiset.

\begin{Definition}[Integrally strictly positive definite kernel]
\label{def:ispd}
Let $\mathcal X\subset\mathbb R^{d}$ be compact. A bounded measurable symmetric
kernel $\kappa:\mathcal X\times\mathcal X\to\mathbb R$ is \emph{integrally
strictly positive definite} (ISPD) if for every finite signed Borel measure
$\nu\neq0$ on $\mathcal X$,
$\iint_{\mathcal X\times\mathcal X}\kappa(x,y)\,\mathrm d\nu(x)\,\mathrm d\nu(y)>0$.
The Gaussian kernel $\kappa(x,y)=\exp(-\|x-y\|^{2}/2s^{2})$ and the Laplacian
kernel are ISPD.
\end{Definition}

For an unnormalized sum, injectivity must also preserve multiplicities, which
correspond to the masses of the associated finite measure.

Together with Lemmas~\ref{lem:perm_equiv} and~\ref{lem:exact_factorization}, this yields the
expressivity characterization.

\begin{Lemma}[Injectivity of unnormalized kernel embeddings]
\label{lem:multiset_injectivity}
Let $\kappa$ be ISPD with canonical feature map
$\psi:\mathcal X\to\mathcal H_\kappa$. For a finite multiset
$\mathcal M=\{\!\{x_1,\ldots,x_n\}\!\}$ define
$\Xi(\mathcal M)=\sum_{j=1}^{n}\psi(x_j)$. Then $\Xi$ is injective on finite
multisets; hence it preserves both multiplicities and cardinality.
\end{Lemma}

\begin{proof}[\textbf{Proof for Lemma~\ref{lem:multiset_injectivity}}]
Identify a multiset $\mathcal M=\{\!\{x_1,\ldots,x_n\}\!\}$ with the finite counting
measure $\mu_{\mathcal M}=\sum_{j=1}^{n}\delta_{x_j}$; this identification is a
bijection between finite multisets over $\mathcal X$ and finite positive integer
combinations of Dirac measures, and $\Psi(\mathcal M)=\int_{\mathcal X}\varphi\,
\mathrm d\mu_{\mathcal M}$ is the kernel embedding of $\mu_{\mathcal M}$.
 
Let $\mathcal M_1\neq\mathcal M_2$ and set
$\nu=\mu_{\mathcal M_1}-\mu_{\mathcal M_2}$. Because the two multisets differ in at
least one element or in one multiplicity, $\nu$ is a nonzero finite signed measure.
By the reproducing property and Fubini's theorem,
\begin{equation}
 \big\|\Psi(\mathcal M_1)-\Psi(\mathcal M_2)\big\|_{\mathcal H_\kappa}^{2}
 =
 \Big\langle \int\varphi\,\mathrm d\nu,\;\int\varphi\,\mathrm d\nu\Big\rangle
 =
 \iint \kappa(x,y)\,\mathrm d\nu(x)\,\mathrm d\nu(y)
 \;>\;0,
\end{equation}
where the final inequality is Definition~\ref{def:ispd}. Hence
$\Psi(\mathcal M_1)\neq\Psi(\mathcal M_2)$. Cardinality is recovered as a special
case: if $\mathcal M_2$ is obtained from $\mathcal M_1$ by duplicating elements, the
associated counting measures differ, so their embeddings differ.
\end{proof}

In Theorem~\ref{thm:kernel_wl}, we require injectivity after the key projection,
i.e., of $\Xi_K(\mathcal M)=\sum_{x\in\mathcal M}\psi(W_Kx)$.
This condition is satisfied, for example, when $W_K$ is injective on
the attainable representation set and $\psi$ is the canonical feature
map of an ISPD kernel. For clarity, let $\bar h_\sigma^{(l+1)}$ denote the idealized
pre-refinement representation immediately after $\phi_1$, before the
LayerNorm--FFN post-processing in Eq.~(7). The lower-bound construction
below concerns $\bar h_\sigma^{(l)}$, whereas the upper bound remains valid
after any shared cell-wise post-processing.

\begin{Theorem}[Expressivity of CCMamba-K]
\label{thm:kernel_wl}
Consider an \emph{idealized} CCMamba-K network: layers of
Definition~\ref{def:kernel_structural_ssm} with unsigned incidence matrices,
followed by $\phi_2$, $\phi_1$, and a complex-level $\mathrm{READOUT}$. Let the
initial colour $\ell^{(0)}_\sigma$ encode $(\mathrm{rk}(\sigma),x_\sigma)$, and let
$h^{(0)}_\sigma$ be an injective function of $\ell^{(0)}_\sigma$. Consider:
\blackcircled{1} $\Xi_K(\mathcal M)=\sum_{x\in\mathcal M}\psi(W_Kx)$ is injective on
bounded-size multisets, and $X_\sigma$ determines
$(\mathrm{rk}(\sigma),h_\sigma)$.
\blackcircled{2} $a_{\sigma\tau}\equiv1$, and the aggregate $z_\sigma$ is retained
unnormalized.
\blackcircled{3} $\mathcal N(\sigma)=\bigsqcup_{r\in\mathcal R(\sigma)}
\mathcal N_{r\to k}(\sigma).$, and $\phi_1$ receives $h_{\mathrm{intra},\sigma}$, i.e.\
$\bar h_\sigma^{(l+1)}
=
\phi_1
\left(
\bar h_\sigma^{(l)},
h_{\mathrm{intra},\sigma}^{(l+1)},
\phi_2(\cdot)
\right).$ 
\blackcircled{4} $\phi_1$ is injective, and $\mathrm{READOUT}$ is injective on
bounded-size multisets. Then:
\begin{enumerate}[label=(\roman*),leftmargin=*]
\item \textbf{Upper bound.} Under $a_{\sigma\tau}\equiv1$ and the first part of
\blackcircled{3}, with a permutation-invariant $\mathrm{READOUT}$, for every $T\ge0$
there is a map $\Psi_T$, independent of the complex, with
$h^{(T)}_\sigma=\Psi_T\big(\ell^{(3T)}_\sigma\big)$. Hence, if $1$-CCWL does not
distinguish $\mathcal{CC}_1$ and $\mathcal{CC}_2$, no CCMamba-K network does.
\item \textbf{Lower bound.}
Under \blackcircled{1}--\blackcircled{4}, for every $T\geq0$ there is a
map $D_T$ such that
$
\ell_\sigma^{(T)}
=
D_T\!\left(\bar h_\sigma^{(T)}\right).
$
Hence, if $1$-CCWL distinguishes $\mathcal{CC}_1$ and
$\mathcal{CC}_2$ within $T$ rounds, the corresponding idealized
depth-$T$ CCMamba-K network distinguishes them.
\end{enumerate}
Under assumptions \blackcircled{1}--\blackcircled{4},
the idealized CCMamba-K specialization has the same distinguishing
power as 1-CCWL, up to the constant-factor refinement depth in the
upper-bound construction. 
\end{Theorem}

\begin{proof}[\textbf{Proof of Theorem~\ref{thm:kernel_wl}}]
Since $\mathcal{CC}$ is finite, all neighbourhood multisets have size at most some
$n_{\max}<\infty$, and \blackcircled{1} is used only on such multisets. We write
$A\Rightarrow B$ if $B=g(A)$ for a map $g$ that depends only on the network
parameters, not on the complex or on cell indices. By
Lemma~\ref{lem:perm_equiv} (with $a_{\sigma\tau}\equiv1$) and
Lemma~\ref{lem:lifted_equivariance}, no step of a layer reads a cell index, so all
maps below are of this kind. Since $\mathrm{HASH}$ in \eqref{eq:hash_ranks} is
injective, for $k=\mathrm{rk}(\sigma)$,
\begin{equation}\label{eq:wl_fact}
\ell^{(s+1)}_\sigma\;\Leftrightarrow\;
\Big(\ell^{(s)}_\sigma,\big(\{\!\{\ell^{(s)}_\tau\}\!\}_{\tau\in\mathcal N_{r\to k}(\sigma).}\big)_{r\in\mathcal R(\sigma)}\Big),
\end{equation}
and consequently $\ell^{(s')}_\sigma\Rightarrow\ell^{(s)}_\sigma$ for $s\le s'$, and
$\ell^{(s)}_\sigma\Rightarrow\mathrm{rk}(\sigma)$ for all $s$.

\medskip\noindent\textbf{(i) Upper bound.}
The case $T=0$ holds by initialization. Assume $h^{(T)}_\tau=\Psi_T(\ell^{(3T)}_\tau)$
for all $\tau$, and set $s=3T$.
$\blacktriangleright$ {Lifting.} Because the incidence matrices are unsigned, the entries of
$I_k^\top H_{k-1}$ and $I_{k+1}H_{k+1}$ at $\sigma$ in \eqref{eq:lift} are sums of
$h_\tau$ over $\mathcal N_{k-1\to k}(\sigma)$ and $\mathcal N_{k+1\to k}(\sigma)$.
By \eqref{eq:wl_fact}, $\ell^{(s+1)}_\sigma\Rightarrow X_\sigma$.
$\blacktriangleright$ {Kernel mixing.} The query $q_\sigma$ depends only on $X_\sigma$. By
\blackcircled{3} and $a_{\sigma\tau}\equiv1$, the quantities $S_\sigma$ and $z_\sigma$
in \eqref{eq:kernel_state} split into per-rank sums over
$\mathcal N_{r\to k}(\sigma).$, each a function of $\{\!\{X_\tau\}\!\}$ over that 
neighbourhood. Hence $\ell^{(s+2)}_\sigma\Rightarrow h^{(T+1)}_{\mathrm{intra},\sigma}$.
$\blacktriangleright$ {Intra-rank Fusion.} $\mathrm{Combiner}$ in \eqref{eq:rankagg} sums
$h^{(T+1)}_{\mathrm{intra},\tau}$ over $\mathcal N_{r\to k}(\sigma).$, so
$\ell^{(s+3)}_\sigma\Rightarrow\mathrm{Combiner}(\sigma)$. The maps $\phi_2$, $\phi_1$
and the refinement \eqref{eq:refinement} act cell-wise, since LayerNorm and FFN
operate on each cell's feature vector separately. Hence
$\ell^{(s+3)}_\sigma\Rightarrow h^{(T+1)}_\sigma$, which closes the induction.
If $1$-CCWL does not distinguish the two complexes, their colour multisets agree at
round $3T$. Applying $\Psi_T$ cell-wise shows that their feature multisets agree,
and the permutation-invariant $\mathrm{READOUT}$ returns equal outputs.

\medskip\noindent\textbf{(ii) Lower bound.}
The case $T=0$ holds by initialization. Assume
$
\ell_\tau^{(T)}
=
D_T(\bar h_\tau^{(T)})
$
for all $\tau$.
By \blackcircled{3} and \blackcircled{4},
$
\bar h_\sigma^{(T+1)}
\Rightarrow
\big(
\bar h_\sigma^{(T)},
h_{\mathrm{intra},\sigma}^{(T+1)}
\big)$.
In particular, $h^{(T+1)}_\sigma$ determines $\ell^{(T)}_\sigma$ and the block
$z_\sigma$ of \eqref{eq:kernel_readout}. By \blackcircled{2},
$z_\sigma=\Xi_K\big(\{\!\{X_\tau\}\!\}_{\tau\in\mathcal N(\sigma)}\big)$, so
\blackcircled{1} gives
\begin{equation}
 z_\sigma\Rightarrow\{\!\{X_\tau\}\!\}_{\tau\in\mathcal N(\sigma)}
\Rightarrow\{\!\{h^{(T)}_\tau\}\!\}_{\tau\in\mathcal N(\sigma)}
\Rightarrow\{\!\{\ell^{(T)}_\tau\}\!\}_{\tau\in\mathcal N(\sigma)},
\end{equation}
where the last step applies $D_T$ element-wise. Each $\ell^{(T)}_\tau$ determines
$\mathrm{rk}(\tau)$, and by \blackcircled{3} $\mathcal N(\sigma)$ is the disjoint union
of the $\mathcal N_{r\to k}(\sigma)$.
Splitting by rank therefore recovers every
per-rank multiset, and \eqref{eq:wl_fact} gives
$h^{(T+1)}_\sigma\Rightarrow\ell^{(T+1)}_\sigma$.
Now suppose $1$-CCWL separates the complexes at round $T$. If their multisets of
$h^{(T)}$ were equal, applying $D_T$ cell-wise would make their colour multisets
equal, a contradiction. Hence the feature multisets differ, and by \blackcircled{4}
so do the outputs of $\mathrm{READOUT}$. 
Combining (i) and (ii) yields the final proof.
\end{proof}

\begin{table}[h]
\centering
\fontsize{7}{8.6} \selectfont  
\setlength{\tabcolsep}{2pt} 
\caption{Theoretical Idealized assumptions and practical
implementation of CCMamba-K.}
\label{tab:ideal_practical_ccmamba}  
\renewcommand{\arraystretch}{1.15}
\begin{tabular}{lll}
\toprule
Property & Idealized CCMamba-K & Practical CCMamba-K \\
\midrule
Structural coefficients
(Theorem~\ref{thm:kernel_wl})
& $a_{\sigma\tau}=1$
& Learned structural gating \\

Kernel representation
(Lemma~\ref{lem:multiset_injectivity}; Fig~\ref{fig:kernelablation})
& Injective multiset embedding
& Finite-dimensional feature mapping \\

Aggregation
(Table~\ref{tab:agg_norm})
& Unnormalized $z_\sigma$ retained
& Unnormalized $z_\sigma$ with learned coefficients \\

Update / Readout
(Theorem~\ref{thm:kernel_wl})
& Assumed injective
& Learned updates and pooling;
injectivity not guaranteed \\

Expressivity
(Appendix~\ref{sec:express})
& Conditional 1-CCWL matching
& No unconditional matching guarantee \\
\bottomrule
\end{tabular}
\end{table}

\begin{Remark}[Scope of the 1-CCWL Expressivity Analysis]

\label{rem:ccwl_scope}
Theorem 1 characterizes an idealized specialization of
CCMamba-K under explicit assumptions. As summarized in
Table~\ref{tab:ideal_practical_ccmamba}, these assumptions
include constant structural coefficients
$a_{\sigma\tau}=1$, unnormalized aggregation, and injective
multiset embeddings, update functions, and readouts.
Under the specified multiset-based updates, the analysis
establishes a 1-CCWL upper bound, while matching
1-CCWL expressivity additionally requires the
injectivity assumptions. In contrast, practical CCMamba-K employs finite-dimensional
feature mappings, learned structural gating, and learned
update and readout functions, for which the required
injectivity conditions are not guaranteed. Moreover,
learned structural gates may introduce pairwise structural
information beyond that considered in the idealized
multiset-based analysis. Consequently, the theoretical
upper bound does not automatically extend to the
unrestricted practical implementation. Theorem 1 should
therefore be interpreted as a conditional expressivity
characterization of an idealized CCMamba-K specialization,
rather than an unconditional 1-CCWL expressivity guarantee
for the implemented model.
\end{Remark}

\appsection{Experiments setups}\label{appsecdatasets} 
\renewcommand{\thetheorem}{D.\arabic{theorem}}
\setcounter{theorem}{0}
\renewcommand{\thetable}{D.\arabic{table}} 
\setcounter{table}{0}
\renewcommand{\thefigure}{D.\arabic{figure}} 
\setcounter{figure}{0}
\renewcommand{\thealgorithm}{D.\arabic{algorithm}}

\appsubsection{Graph Datasets}
\paragraph{Graph Datasets}

We evaluate CCMamba on a collection of real-world graph benchmarks covering both graph-level and node-level classification tasks. 
For \textbf{graph classification}, we consider four standard TUDatasets\footnote{{https://github.com/chrsmrrs/tudataset}}~\cite{morris2020tudataset}: MUTAG and PROTEINS, which contain molecular and protein graphs, respectively, and the social-network benchmarks IMDB-BINARY and IMDB-MULTI. {We report the mean and standard deviation of test accuracy following a fixed
train/validation/test splitting protocol and report the mean and standard deviation of test accuracy over five random seeds $\{1,3,5,7,9\}$.} For \textbf{node classification}, we use Amazon-Ratings, Roman-Empire, and Minesweeper from the Heterophilic Graph Dataset~\cite{platonovcritical}, together with the citation-network benchmarks Cora, CiteSeer, and PubMed~\cite{yang2016revisiting}. Test accuracy is used as the evaluation metric for all node-classification datasets.

\begin{wraptable}{r}{0.48\textwidth} 
\fontsize{6}{7.2} \selectfont 
\vspace{-12pt}
\setlength{\tabcolsep}{2pt} 
\caption{The statistics of graph datasets.}
\centering
\begin{tabular}{lccccc} 
 \toprule 
 Datasets & Nodes & Edges & Features & Classes & Tasks \\
 \midrule 
 MUTAG & 3371 & 7442 & 7 & 2 & graph classification \\
 PROTEINS & 43471 & 81044 & 3 & 2 & graph classification \\
 IMDB-BINARY & 19770 & 193100 & 0 & 2 & graph classification \\
 IMDB-MULTI & 19500 & 98910 & 0 & 3 & graph classification \\
 AMAZON-RATINGS & 24492 & 93050 & 300 & 5 & node classification \\
 ROMAN-EMPIRE & 22662 & 32927 & 300 & 18 & node classification \\
 MINESWEEPER & 10000 & 39402 & 7 & 2 & node classification \\
 Cora & 2708 & 10556 & 1433 & 7 & node classification \\
 CiteSeer & 3327 & 9104 & 3703 & 6 & node classification \\
 PubMed & 19717 & 88648 & 500 & 3 & node classification \\
 \bottomrule 
\end{tabular}
\label{datasets}
\end{wraptable}

To evaluate CCMamba across different higher-order domains, we further transform each base graph into hypergraph, simplicial-complex, and cellular-complex representations using the structural lifting operators implemented in {TopoBench}\footnote{{https://github.com/geometric-intelligence/TopoBenchmark}}~\cite{telyatnikov2024topobenchmarkx}. Within each higher-order domain, CCMamba and the corresponding baseline methods are evaluated on the same lifted structures, so that performance differences are not attributable to different lifting procedures. Dataset statistics are summarized in Table~\ref{datasets}, followed by brief descriptions of the individual benchmarks.

\begin{itemize}
 \item \textbf{MUTAG} dataset is a collection of nitroaromatic compounds, where nodes represent atoms labelled by atomic type, and edges denote the bridges between atoms.
 
\item \textbf{PROTEINS}: A protein classification benchmark (enzymatic or non-enzymatic) where nodes represent amino acids and edges connect residues within a 6 \AA{} spatial threshold.
 
\item \textbf{IMDB-B} \& \textbf{IMDB-M}: Movie collaboration datasets consisting of actor ego-networks derived from IMDb. Nodes represent actors, and edges connect individuals who co-appear in the same film. The graph-level task is to classify these ego-networks into specific movie genres: Action or Romance for IMDB-B, and Comedy, Romance, or Sci-Fi for IMDB-M.
 
 \item \textbf{AMAZON-RATINGS}: This dataset consists of Amazon product co-purchase network, where nodes represent products and edges denote items purchased together.

\item \textbf{ROMAN-E}: A heterophilic word-dependency graph derived from the English Wikipedia article on the Roman Empire. Nodes represent words, with edges explicitly encoding both sequential adjacency and syntactic dependencies within sentences.

 \item \textbf{MINESWEEPER}: The node of this dataset corresponds to a grid square in the Minesweeper game. Each square connects to its eight neighbours, forming a set of edges.

 \item \textbf{Cora}, \textbf{Citeseer}, and \textbf{PubMed}: These three datasets are datasets for node classification. Each node represents a paper, while edges are citation relations between papers.


 
\end{itemize}

\appsubsection{Higher-Order Graph Benchmarks}



 

\paragraph{Deep Hypergraph Benchmarks} ~\cite{li2026dhgbench} Beyond these academic-network benchmarks, we further include datasets from
DHG-Bench~\footnote{\small https://github.com/Coco-Hut/DHG-Bench} , which provides a broad evaluation suite for hypergraph node classification.
DHG-Bench spans multiple domains and structural regimes, including homophilic,
heterophilic, traditional, and fairness-oriented hypergraphs. The homophilic group
contains datasets such as Cora, Pubmed, DBLP, and Walmart, where nodes connected by the
same hyperedge tend to share similar labels. The heterophilic group includes datasets
such as Amazon-Ratings, and Pokec, where hyperedge
membership does not necessarily imply label agreement. The traditional group covers
classic hypergraph learning scenarios from text, tabular data, 3D vision, and human
action recognition, including datasets such as 20NewsW100, Mushroom. The fairness group includes German, Bail, and Credit, which are useful for
evaluating model behavior on datasets involving sensitive attributes.
These hypergraph datasets vary substantially in scale, feature dimensionality, number
of classes, hyperedge size, and hyperedge homophily. For example, the benchmark ranges from small datasets such as Zoo to large-scale networks such as Pokec, and includes both highly homophilic datasets such as Pubmed and more heterophilic datasets such as Actor. 
Dataset statistics are summarized in Table~\ref{tab:hg-node-datasets}.

\begin{table}[h]
\centering
\fontsize{5.6}{6.72}\selectfont 
\caption{Statistics of hypergraph node classification benchmarks. 
$|\mathcal{V}|$: nodes, $|\mathcal{E}|$: hyperedges, 
avg $|e|$: average hyperedge size, $H_{\text{edge}}$: hyperedge homophily ratio.
Best viewed in color.}
\label{tab:hg-node-datasets} 

\begin{tabular}{ll rrrrrr}
\toprule
\textbf{Category} 
& \textbf{Dataset} 
& $|\mathcal{V}|$ 
& $|\mathcal{E}|$ 
& \textbf{Feat} 
& \textbf{Classes} 
& \textbf{avg $|e|$} 
& $H_{\text{edge}}$ \\
\midrule

\multirow{4}{*}{\textbf{Traditional}}
& 20Newsgroups
& 16,242
& 100
& 100
& 4
& 654.5
& — \\

& Mushroom
& 8,124
& 298
& 22
& 2
& 136.3
& — \\


& House
& 1,290
& 340
& 100
& 2
& 34.7
& 0.51 \\

\midrule

\multirow{5}{*}{\textbf{Homophilic}}
& Cora (co-citation)
& 2,708
& 1,579
& 1,433
& 7
& 3.0
& 0.90 \\

& Pubmed (co-citation)
& 19,717
& 7,963
& 500
& 3
& 4.4
& 0.95 \\

& Cora (co-authorship)
& 2,708
& 1,072
& 1,433
& 7
& 4.3
& 0.80 \\

& DBLP (co-authorship)
& 41,302
& 22,363
& 1,425
& 6
& 4.5
& 0.87 \\

& Walmart
& 88,860
& 69,906
& 100
& 11
& 6.6
& 0.53 \\

\midrule

\multirow{3}{*}{\textbf{Heterophilic}}
& Actor
& 7,600
& 33,544
& 932
& 5
& —
& 0.37 \\

& Amazon-Ratings(hypergraph)
& 24,492
& 42,256
& 300
& 10
& —
& 0.41 \\

& Pokec
& 1,632,803
& \textasciitilde800K
& 65
& 2
& —
& 0.44 \\

\midrule

\multirow{3}{*}{\textbf{Fair}}
& German
& 1,000
& \textasciitilde800
& 27
& 2
& —
& — \\

& Bail
& 18,876
& \textasciitilde16,000
& 18
& 2
& —
& — \\

& Credit
& 30,000
& \textasciitilde25,000
& 13
& 2
& —
& — \\

\bottomrule
\end{tabular}
\end{table}

\paragraph{Simplicial and Combinatorial complex Benchmarks.} 
MANTRA~\footnote{https://github.com/aidos-lab/mantra-benchmarks} and Manifold40~\footnote{https://github.com/lzhengning/SubdivNet} are native simplicial-complex
benchmarks: their higher-order structure is given by triangulations or triangular
meshes, where $0$-simplices are vertices, $1$-simplices are edges, and $2$-simplices
are triangular faces. Pm25cc is a native combinatorial-complex whose higher-rank cells
are not obtained from mesh triangles or graph clique lifting, but are provided directly
as geospatial cells with incidence relations.

\begin{wraptable}{r}{0.43\textwidth} 
\fontsize{6}{7.2} \selectfont 
\centering
\vspace{-12pt}
\setlength{\tabcolsep}{2pt} 
\caption{Details of 2-manifolds}
\setlength{\tabcolsep}{4pt} 
\begin{tabular}{l|cccccccc}
\toprule
 {|V|} & 4 & 5 & 6 & 7 & 8 & 9 & 10 & {Total} \\
\midrule
 {2-$\mathcal{M}$} & 1 & 1 & 1 & 1 & 43 & 655 & 42,426 & 43,128 \\
\bottomrule
\end{tabular}
\label{tabc3}
\end{wraptable}

\paragraph{MANTRA 2-$\mathcal{M}$ datasets.} We further evaluate CCMamba on the MANTRA dataset~\cite{ballester2025mantra}, which consists of combinatorial triangulations of 2-manifolds and 3-manifolds. These datasets provide intrinsically higher-order structures, explicitly encoding topological invariants that strictly evade standard graph representations, this dataset statistics are detailed in Table~\ref{tabc3}. The two classification tasks:
\begin{itemize}[leftmargin=*, topsep=0pt, itemsep=2pt]
 \item \textbf{MANTRA Genus}: Predicting the underlying surface genus.
 \item \textbf{MANTRA Name}: Classifying the specific homeomorphism type of the manifold.
\end{itemize}

\paragraph{Manifold40.}
Manifold40~\cite{hu2022subdivision} is the watertight, $2$-manifold remesh of
ModelNet40~\cite{krahn2026collapsed}, comprising $12{,}311$ shapes across $40$ object
categories, split into $9{,}843$ training and $2{,}468$ test samples~(Table~\ref{tab}) following the
standard protocol. Each mesh is naturally represented as a simplicial $2$-complex:
vertices are $0$-simplices, edges are $1$-simplices, and triangular faces are
$2$-simplices. Hence, no graph-to-complex lifting is required; the boundary incidence
structure is read directly from the mesh connectivity. We use the simplicial structure for $40$-way shape classification.

\begin{table}[htbp]
\centering
\fontsize{7}{8.4}\selectfont
\caption{Summary of Pm25cc and Manifold40 benchmarks.}
\label{tab}
\setlength{\tabcolsep}{3pt}
\begin{tabular}{lcccccc}
\toprule
Dataset & Native Domain & Task & Level & \#Samples & Target & Metric \\
\midrule
Pm25cc
& Combinatorial complex
& Regression
& Node
& 3,946
& PM$_{2.5}$ concentration
& MAE \\

Manifold40
& Simplicial complex
& Classification
& Complex/mesh
& 12,311
& 40 object classes
& Accuracy / AUROC \\
\bottomrule
\end{tabular}
\end{table}

\paragraph{Pm25cc.}~\cite{battiloro2024n}
Pm25cc~\footnote{https://github.com/NSAPH-Projects/topological-equivariant-networks} is a native geospatial combinatorial-complex benchmark built from PM$_{2.5}$ air-quality monitoring stations. Unlike graph benchmarks that are
subsequently lifted to higher-order domains, Pm25cc is provided directly as a
combinatorial complex: $0$-cells correspond to monitoring stations, higher-rank cells
encode spatially organized regional interactions, and the incidence structure is loaded
from the original geospatial complex rather than constructed by a post-hoc clique or
$k$-hop lifting. Each station carries continuous air-quality and geographic attributes,
and the task is node-level regression for PM$_{2.5}$ concentration prediction. This benchmark is therefore included as a native combinatorial-complex regression task,
complementing the simplicial-complex classification benchmarks.

In this work, we refer to networks with at least \(10^5\) nodes as large-scale networks. The largest evaluated benchmark, Pokec, contains approximately 1.63 million nodes.



\appsubsection{Baselines Models} 

We compare against a broad range of baselines spanning multiple topological domains: 
Graph neural networks, Hypergraph neural networks, Simplicial complex networks and Cellular complexes networks. 
All models are evaluated on the same lifted higher-order structures (hypergraphs, simplicial complexes, or cellular complexes). The details of baseline methods as below.

\begin{itemize}
 \item \textbf{Graph Neural Networks:} \textbf{GCN}~\cite{kipf2016semi}: Graph Convolutional Networks adopt the spectral graph convolutions. \textbf{GAT}~\cite{vaswani2017attention}: Graph Attention Networks that aggregate neighbor features. \textbf{GIN}~\cite{xupowerful}: Graph Isomorphism Networks distinguish node and graph classification tasks.
 \textbf{MbaGCN}~\cite{He1024963ijcai}: Graph Convolutional Networks based on the selective state space models.

 \item \textbf{Hypergraph Neural Networks:} 
 \textbf{HyperGCN}~\cite{hypergcn_neurips19} updates node through weighted hyperedge feature aggregation and \textbf{HyperGAT}~\cite{ding2020more} extend graph attention to hypergraphs. 
 \textbf{UniGNN}~\cite{huang2021unignn} (including UniGNNII, UniSAGE, UniGIN) unifies graph and hypergraph message passing. 
 \textbf{AllSet}~\cite{chienyou} integrates deep sets and set Transformers. \textbf{EDGNN}~\cite{jo2021edge} jointly encodes node features, edge labels during neighbourhood aggregation.

 \item \textbf{Simplicial Neural Networks:} 
 \textbf{SCCN,SCCNN}~\cite{yang2022efficient} learn representations over relaxed simplex complexes. \textbf{SCN}~\cite{roddenberry2021principled, lecha2025higher} introduce simplicial convolutions on simplex complexes. 
 \textbf{SANN}~\cite{gurugubelli2023sann} focuses on computational efficiency via pre-aggregation, while \textbf{SGAT}~\cite{lee2022sgat} utilizes multi-head attention for simplicial interactions. 
 \textbf{TopoSRL}~\cite{madhu2023toposrl} learns topology-preserving representations for simplicial complexes.
 \textbf{RePHINE}~\cite{verma2024topological} enhances persistent synchronization expressiveness through color filtering of vertices and edges. \textbf{TopoMamba}~\cite{montagna2025topological} is Simplicial selective state space models.

 \item \textbf{Cellular Neural Networks:} 
 \textbf{CCNN/CXN}~\cite{hajij2020cell} generalize convolutions to cell complexes. 
 \textbf{CWN}~\cite{bodnar2021weisfeiler} enhances expressivity through cellular Weisfeiler-Lehman message passing. 
 \textbf{CCCN}~\cite{papillontopotune} leverages cellular complexes neural networks to capture arbitrary higher-order interactions and hierarchical relationships. 

\end{itemize}

\appsubsection{Hyperparameters of Models and Baselines}
\label{sec:hyperparam}

Hyperparameters for all methods are selected using the validation set
under the same model-selection protocol. All baseline results reported
in experimental tables are reproduced by us rather than copied from prior literature.
The complete configurations~\footnote{https://anonymous.4open.science/r/CCMamba/configs} and scripts~\footnote{https://anonymous.4open.science/r/CCMamba/scripts} for reproducing both baseline
and CCMamba results are available at 
\url{https://anonymous.4open.science/r/CCMamba}.

\paragraph{Hyperparameter settings on graph datasets.}
All graph-domain experiments are trained for 500 epochs and repeated
over five random seeds $\{1,3,5,7,9\}$. Unless otherwise stated,
CCMamba-S uses $d_{\mathrm{state}}=16$ and an expansion ratio of $2$.
CCMamba-K uses kernel dimension $64$, structural hidden dimension $128$,
residual scale $0.5$, dropout $0.3$, and learning rate
$5e^{-4}$. For graph lifting, we use
{HypergraphKHopLifting}, {SimplicialCliqueLifting}, and
{CellCycleLifting} for hypergraph, simplicial-complex, and
cellular-complex representations, respectively, with
{ProjectionSum} feature lifting where applicable. The maximum
cell length is $15$ for MUTAG and PROTEINS and $10$ for the remaining
graph datasets. 
For MUTAG, PROTEINS, IMDB-BINARY, and IMDB-MULTI, we use a single fixed
$50\%/25\%/25\%$ train/validation/test split over graphs. The split is
shared by all methods and kept fixed across the five training seeds, so
the reported variation reflects training stochasticity rather than
changes in the data partition. No cross-validation is used. For
Roman-Empire, Amazon-Ratings, Minesweeper, Cora, CiteSeer, and PubMed,
we use a fixed $50\%/25\%/25\%$ train/validation/test split over nodes,
again shared across all methods and seeds.
All results in Tables~\ref{tab:1} and~\ref{tableapp123} are obtained
under the same data partitions, evaluation metrics, and five-seed
protocol.

\paragraph{Hyperparameter settings on native hypergraph datasets.}
On native hypergraph benchmarks, CCMamba-S and CCMamba-K use the original
node--hyperedge incidence structures without additional lifting or
cell-length truncation. Both variants use hidden dimension $128$, $2$
layers, and are trained for $500$ epochs over five random seeds
$\{1,3,5,7,9\}$. CCMamba-S uses $d_{\mathrm{state}}=8$, expansion ratio
$2$, dropout $0.3$, and learning rate $10^{-3}$, while CCMamba-K uses
kernel dimension $64$, structural hidden dimension $128$, residual scale
$0.5$, and learning rate $5e^{-4}$. We follow the dataset-specific split configurations provided for the
coauthorship, cocitation, AllSet, and DHG benchmarks. Most datasets use
a random $50\%/25\%/25\%$ train/validation/test split controlled by a
dedicated data-split seed, while a small number follow their
dataset-specific split handlers. For each dataset, the same partition is
used by CCMamba and all corresponding baselines. The exact split
configuration for every dataset is provided in the released
configuration files.

\paragraph{Hyperparameter settings on complex-domain datasets.}
For MANTRA, Pm25cc, and Manifold40, we directly use their native
higher-order structures without additional lifting or cell-length
truncation. MANTRA and Manifold40 are represented as simplicial
complexes, while Pm25cc is used as a native combinatorial-complex
benchmark. Both CCMamba variants use hidden dimension $128$, $2$ layers,
dropout $0.3$, and learning rate $5e^{-4}$, and are trained for
$500$ epochs over five random seeds $\{1,3,5,7,9\}$. CCMamba-S uses
$d_{\mathrm{state}}=8$ and expansion ratio $2$, while CCMamba-K uses
kernel dimension $64$, structural hidden dimension $128$, and residual
scale $0.5$. The batch size is $1$ for MANTRA and Pm25cc and $4$ for
Manifold40. For Pm25cc, we use the dataset-generated $70\%/15\%/15\%$
train/validation/test node masks with {mask\_seed=0}, shared
across all runs. For MANTRA, the evaluated subset is partitioned using a
fixed random $50\%/25\%/25\%$ train/validation/test split; the subset
identity is controlled separately from the training seed. For
Manifold40, we follow the official train/test division and construct a
stratified validation subset from the training portion. The resulting
data partitions are shared across methods for each benchmark.

\paragraph{Hyperparameter Settings for Link and Hyperedge Prediction.}
{
For \textbf{graph link prediction}, all methods are evaluated over five seeds $\{1,3,5,7,9\}$ using identical 70\%/10\%/20\% training/validation/test edge splits for each seed. Validation and test edges are excluded from message passing. Models use a hidden dimension of 64, dropout of 0.1, and a dot-product decoder, with two-layer baseline encoders. We employ a 1:1 negative-to-positive sampling ratio and binary cross-entropy loss, optimized using AdamW with a learning rate of $10^{-3}$ and weight decay of $10^{-4}$. Training runs for up to 300 epochs with early stopping (patience of 50), and the checkpoint with the highest validation AP is selected. Performance is reported in terms of test ROC-AUC and AP.
For \textbf{hyperedge prediction}, we adopt five fixed splits with seeds $\{1,3,5,7,9\}$ and nominal 60\%/20\%/20\% training/validation/test proportions, adjusted when necessary to ensure training-node coverage. Held-out hyperedges are excluded from encoder inputs. Both CCMamba variants use two layers, a hidden dimension of 128, and dropout of 0.3. A permutation-invariant scorer combines pooled node embeddings and training-derived structural statistics through a two-layer MLP (hidden dimension 64, dropout 0.3). Negative hyperedges are sampled equally from size-matched random, connected-neighbor, and common-neighbor replacement strategies. Models are trained using binary cross-entropy loss and Adam with a learning rate of $10^{-3}$ and zero weight decay, for up to 500 epochs with early stopping (patience of 50). Citation-Cora denotes the Cora co-citation hypergraph.
}

\appsection{Additional Experiments} 
\label{addex}
\renewcommand{\thetheorem}{E.\arabic{theorem}}
\setcounter{theorem}{0}
\renewcommand{\thetable}{E.\arabic{table}} 
\setcounter{table}{0}
\renewcommand{\thefigure}{E.\arabic{figure}} 
\setcounter{figure}{0}
\renewcommand{\thealgorithm}{E.\arabic{algorithm}}

\appsubsection{Performance on Link and Hyperedge Prediction}

\paragraph{Graph Link Prediction.}
{We evaluate CCMamba-S and CCMamba-K against eight representative baselines on four graph datasets (Table~\ref{tab:graph_link_prediction}). Compared with the strongest baseline for each metric, CCMamba-K improves AUC and AP by 0.38\% and 3.47\% on Cora, and by 7.96\% and 9.87\% on Minesweeper, respectively. CCMamba-S achieves relative improvements of 2.43\% in AUC and 9.64\% in AP on CiteSeer. On PubMed, the two variants provide modest improvements of 0.50\% in AUC and 0.76\% in AP, respectively. The results indicate that both mixing mechanisms can effectively capture pairwise relations, although their relative performance varies across datasets.}

\begin{table}[htbp]
\centering
\fontsize{5.5}{6.6}\selectfont
\setlength{\tabcolsep}{3pt}
\caption{Performance of link prediction task on Graph datasets (\%, mean $\pm$ standard deviation). Best results (\textbf{bold}) and second-best scores (\underline{underlined}).}
\label{tab:graph_link_prediction}
\begin{tabular}{lcccccccc}
\toprule
& \multicolumn{2}{c}{Cora}
& \multicolumn{2}{c}{CiteSeer}
& \multicolumn{2}{c}{PubMed}
& \multicolumn{2}{c}{Minesweeper(graph)} \\
\cmidrule(lr){2-3} \cmidrule(lr){4-5} \cmidrule(lr){6-7} \cmidrule(lr){8-9}
Method & AUC & AP & AUC & AP & AUC & AP & AUC & AP \\
\midrule
GCN~\cite{kipf2016semi}
& \score{70.71}{1.41} & \score{73.27}{1.57}
& \score{75.50}{0.74} & \score{76.81}{0.91}
& \second{89.16}{0.31} & \score{87.59}{0.68}
& \score{79.93}{0.10} & \score{77.35}{0.16} \\
GAT~\cite{vaswani2017attention}
& \second{81.88}{2.08} & \score{79.95}{2.48}
& \score{75.81}{1.54} & \score{76.39}{0.96}
& \score{86.76}{1.25} & \score{85.53}{1.17}
& \score{76.78}{0.66} & \score{75.02}{0.61} \\
GIN~\cite{xupowerful}
& \score{70.87}{2.01} & \score{72.57}{1.84}
& \score{69.60}{2.37} & \score{73.28}{1.79}
& \score{85.56}{1.11} & \score{88.70}{0.64}
& \score{67.58}{8.51} & \score{65.95}{7.41} \\
GraphSAGE~\cite{hamilton2017inductive}
& \score{77.23}{1.39} & \score{75.84}{2.53}
& \score{73.96}{2.00} & \score{74.70}{1.42}
& \score{84.40}{0.88} & \score{84.96}{0.70}
& \score{79.78}{0.13} & \score{78.14}{0.20} \\
SGC~\cite{wu2019simplifying}
& \score{68.97}{1.35} & \score{72.53}{1.86}
& \score{70.94}{7.14} & \score{74.44}{4.57}
& \score{88.01}{0.22} & \score{86.56}{0.25}
& \score{75.26}{0.39} & \score{72.78}{0.42} \\
Graph-Mamba~\cite{wang2024graph}
& \score{81.03}{4.55} & \second{80.45}{3.62}
& \score{77.12}{2.01} & \score{76.99}{1.56}
& \score{87.60}{1.29} & \score{86.46}{1.19}
& \score{76.62}{0.71} & \score{74.99}{0.64} \\
GraphGPS~\cite{rampasek2022recipe}
& \score{79.16}{0.82} & \score{76.52}{1.03}
& \second{81.57}{0.68} & \score{76.98}{0.73}
& \score{88.77}{0.49} & \score{88.58}{0.39}
& \score{69.47}{0.52} & \score{64.71}{0.66} \\
MaskGAE~\cite{li2023s}
& \score{71.58}{7.04} & \score{74.30}{5.32}
& \score{73.59}{1.19} & \score{75.21}{1.38}
& \score{89.04}{0.22} & \score{87.00}{0.20}
& \score{78.75}{0.32} & \score{76.09}{0.35} \\
\midrule
CCMamba-S(graph)
& \score{77.88}{1.55} & \score{78.27}{1.67}
& \best{83.55}{0.69} & \best{84.41}{0.94}
& \score{88.94}{0.48} & \best{89.37}{0.54}
& \second{85.06}{6.99} & \second{84.16}{6.04} \\
CCMamba-K(graph)
& \best{82.19}{2.16} & \best{83.24}{1.70}
& \score{75.71}{1.49} & \second{77.04}{1.60}
& \best{89.61}{1.41} & \second{89.16}{0.95}
& \best{86.29}{0.72} & \best{85.85}{0.81} \\
\bottomrule
\end{tabular}
\end{table}

\paragraph{Hyperedge Prediction.}
{We further evaluate CCMamba against eight hypergraph baselines on five hyperedge prediction datasets (Table~\ref{tab:selected_hyperedge_auc_ap}). CCMamba-S consistently improves upon the strongest baseline for each metric, with relative gains ranging from 0.69\% to 10.74\% across AUC and AP. In particular, it improves AP by 10.74\% on German, AUC by 5.05\% on Citation-Cora, and AUC and AP by 5.98\% and 8.39\% on Citation-PubMed, respectively. CCMamba-K also achieves competitive results, although its improvements are generally smaller than those of CCMamba-S. These results suggest that rank-aware selective state-space mixing is effective for capturing higher-order interactions, while incidence-conditioned kernel aggregation provides a complementary mechanism for hyperedge representation learning.}

\begin{table*}[htbp]
\centering
\fontsize{5.5}{6.6}\selectfont
\setlength{\tabcolsep}{2pt}
\caption{Hyperedge prediction test AUC and AP (\%, mean $\pm$ standard deviation). Best results (\textbf{bold}) and second-best scores
(\underline{underlined}).}
\label{tab:selected_hyperedge_auc_ap}
\begin{tabular}{l*{10}{c}}
\toprule
& \multicolumn{2}{c}{Mushroom}
& \multicolumn{2}{c}{German}
& \multicolumn{2}{c}{Citation-Cora}
& \multicolumn{2}{c}{Citation-CiteSeer}
& \multicolumn{2}{c}{Citation-PubMed} \\
\cmidrule(lr){2-3} \cmidrule(lr){4-5} \cmidrule(lr){6-7}
\cmidrule(lr){8-9} \cmidrule(lr){10-11}
Method & AUC & AP & AUC & AP & AUC & AP & AUC & AP & AUC & AP \\
\midrule
HGNN~\cite{feng2019hypergraph}{}
& \second{86.68}{1.11} & \score{86.38}{1.44}
& \score{71.03}{1.70} & \score{69.54}{1.51}
& \score{63.15}{1.54} & \score{62.27}{0.84}
& \score{67.20}{1.94} & \score{65.72}{2.17}
& \score{77.13}{0.39} & \score{74.07}{0.26} \\
HyperGCN~\cite{hypergcn_neurips19}
& \score{86.51}{3.32} & \second{86.54}{3.67}
& \score{71.93}{1.70} & \score{68.66}{1.57}
& \score{64.17}{1.67} & \score{63.13}{2.73}
& \score{65.71}{2.18} & \score{65.11}{1.62}
& \score{75.56}{0.25} & \score{74.32}{0.47} \\
HNHN~\cite{dong2020hnhn}
& \score{68.14}{4.85} & \score{68.80}{3.90}
& \score{70.42}{2.46} & \score{69.00}{2.57}
& \score{59.32}{1.30} & \score{59.46}{1.80}
& \score{65.47}{1.47} & \score{65.22}{1.71}
& \score{70.18}{0.59} & \score{67.81}{0.57} \\
HCHA~\cite{bai2021hypergraph}
& \score{85.89}{2.54} & \score{86.19}{2.32}
& \score{71.34}{3.85} & \score{69.38}{3.36}
& \score{64.19}{1.62} & \score{64.15}{1.14}
& \second{69.94}{1.45} & \score{68.54}{1.17}
& \score{76.31}{0.29} & \score{74.35}{0.32} \\
UniGCNII~\cite{huang2021unignn}
& \score{76.79}{1.83} & \score{77.65}{2.46}
& \score{50.95}{4.55} & \score{50.80}{2.97}
& \score{62.21}{2.57} & \score{62.65}{3.44}
& \score{61.55}{3.46} & \score{60.85}{2.86}
& \score{74.81}{0.20} & \score{73.42}{0.32} \\
AllSetTransformer~\cite{chienyou}
& \score{75.85}{5.71} & \score{75.92}{5.36}
& \score{67.31}{3.02} & \score{64.24}{2.81}
& \score{60.14}{1.83} & \score{59.37}{2.83}
& \score{60.14}{1.25} & \score{60.68}{1.31}
& \score{73.35}{0.73} & \score{71.65}{0.83} \\
EDGNN~\cite{jo2021edge}
& \score{79.94}{5.13} & \score{80.89}{3.97}
& \score{68.25}{1.47} & \score{65.87}{0.76}
& \score{61.32}{1.30} & \score{60.51}{1.06}
& \score{65.48}{1.82} & \score{64.26}{1.53}
& \score{73.56}{0.27} & \score{72.15}{0.42} \\
HyperGT~\cite{liu2024hypergraph}
& \score{76.59}{3.01} & \score{77.56}{3.68}
& \score{63.00}{5.70} & \score{61.38}{4.95}
& \score{53.74}{0.82} & \score{53.50}{1.07}
& \score{56.19}{1.12} & \score{57.41}{1.34}
& \score{71.10}{1.28} & \score{71.05}{1.30} \\
\midrule
CCMamba-S (hypergraph)
& \best{87.28}{4.62} & \best{87.21}{3.65}
& \best{73.05}{2.06} & \best{77.01}{2.60}
& \best{67.43}{1.81} & \best{66.70}{1.43}
& \best{71.94}{1.72} & \best{69.18}{2.21}
& \best{81.74}{0.25} & \best{80.59}{0.63} \\
CCMamba-K (hypergraph)
& \score{86.11}{1.64} & \score{86.53}{1.73}
& \second{71.96}{2.27} & \second{74.21}{2.93}
& \second{67.07}{2.76} & \second{66.13}{1.62}
& \score{69.40}{2.28} & \second{69.15}{1.53}
& \second{80.33}{1.29} & \second{78.24}{1.78} \\
\bottomrule
\end{tabular}
\end{table*}

\begin{table*}[h]
\fontsize{5.5}{6.6}\selectfont  
\setlength{\tabcolsep}{3pt}
\centering
\caption{
Additional node classification test accuracy (\%) of CCMamba and baseline
methods on hypergraph benchmarks.
Best results (\textbf{bold}) and second-best scores
(\underline{underlined}).
}
\label{tableapp123_extra}
\setlength{\tabcolsep}{5pt}

\begin{tabular}{lccc}
\toprule

Model & Mushroom & Bail & Actor \\

\midrule

UniGCN~\cite{huang2021unignn}
& \score{95.31}{0.34}
& \score{73.07}{0.36}
& \score{63.70}{0.36}
\\

HyperGAT~\cite{ding2020more}
& \score{95.79}{0.26}
& \score{78.99}{1.32}
& \score{63.76}{0.25}
\\

UniGIN~\cite{huang2021unignn}
& \score{95.97}{0.28}
& \score{76.88}{1.42}
& \score{63.87}{0.26}
\\

UniSAGE~\cite{huang2021unignn}
& \score{95.83}{0.20}
& \score{79.16}{0.80}
& \score{80.47}{7.99}
\\

EDGNN~\cite{jo2021edge}
& \score{95.36}{0.60}
& \score{71.13}{8.59}
& \score{85.25}{0.41}
\\

AllSet~\cite{chienyou}
& \score{99.56}{0.31}
& \second{95.21}{0.52}
& \score{84.20}{0.33}
\\

DPHGNN~\cite{saxena2024dphgnn}
& \score{99.91}{0.03}
& \score{93.50}{0.69}
& \score{84.68}{0.04}
\\

EDHNN~\cite{wang2022equivariant}
& \score{99.88}{0.02}
& \score{94.24}{0.46}
& \score{84.84}{0.16}
\\

HJRL~\cite{yan2024hypergraph}
& \second{99.94}{0.04}
& \score{94.31}{0.40}
& \second{85.30}{0.52}
\\

SheafHyperGNN~\cite{duta2023sheaf}
& \score{99.86}{0.05}
& \score{94.19}{0.52}
& \score{84.91}{0.29}
\\

TMPHN~\cite{wang2024t}
& \score{99.90}{0.06}
& \score{94.27}{0.45}
& \score{85.09}{0.51}
\\

TFHNN~\cite{tang2025training}
& \score{99.91}{0.03}
& \score{94.35}{0.36}
& \score{85.19}{0.21}
\\

\midrule

{CCMamba-S(hypergraph)}
& \best{99.98}{0.03}
& \best{95.27}{0.18}
& \best{86.64}{0.17}
\\

{CCMamba-K(hypergraph)}
& \score{99.78}{0.09}
& \score{92.39}{0.78}
& \score{85.14}{0.33}
\\

\bottomrule
\end{tabular}
\end{table*}

\appsubsection{Lifting Operation Ablation of CCMamba} \label{appdexlifting}
To obtain higher-order topological inputs, we apply several graph lifting operations, summarized in Table~\ref{tab:lifting_methods}. 
We categorize them into three groups: connectivity-based lifting, which constructs cells from graph motifs such as cycles, cliques, and local neighbourhoods; feature-based lifting, which forms higher-order relations using node attribute similarity; and global-structure-based lifting, which incorporates non-local connectivity or community information. 
These lifting choices determine the cells and incidence relations processed by CCMamba.

\begin{table}[h]
\centering
\fontsize{5.5}{6.6}\selectfont 
\caption{Ablation study of lifting operations on CCMamba.}
\label{tab:lifting_methods}
\setlength{\tabcolsep}{1pt} 
\begin{tabular}{lll}
\toprule
\textbf{Variant} & \textbf{Lifting Operation} & \textbf{Description} \\
\midrule

\multirow{4}{*}{\makecell{Graph$\rightarrow$Hypergraph}}
& KHop Lifting~\cite{telyatnikov2024topobenchmarkx}
& Treats each node and its $k$-hop neighbourhood as a hyperedge. \\

& KNN Lifting~\cite{gao2020hypergraph,chen2025decoupling}
& Forms hyperedges from each node and its $k$ nearest neighbors. \\

& ExpanderGraph~\cite{bernardez2024icml}
& Constructs a sparse expander graph as the lifted hypergraph structure. \\

& Modularity Maximization~\cite{newman2013spectral}
& Detects communities by modularity and forms hyperedges within communities. \\

\midrule

\multirow{5}{*}{\makecell{Graph$\rightarrow$Simplex}}
& KHop Lifting~\cite{telyatnikov2024topobenchmarkx}
& Treats each $k$-hop neighbourhood as a simplex with its faces. \\

& Clique Lifting~\cite{bodnar2021weisfeiler}
& Promotes graph cliques to simplices and includes their faces. \\

& Line Lifting~\cite{telyatnikov2024topobenchmarkx}
& Builds the clique complex of the line graph, treating graph edges as vertices. \\

& neighbourhood Complex Lifting~\cite{matsushita2025dominance}
& Forms simplices from vertex sets sharing a common neighbor. \\

& {Graph Induced Lifting}~\cite{telyatnikov2024topobenchmarkx}
& Promotes connected subgraphs to simplices. \\

\midrule

\multirow{2}{*}{\makecell{Graph$\rightarrow$Cellular}}
& {Discrete Configuration Complex Lifting}~\cite{bernardez2024icml}
& Constructs cells from collision-free $k$-node configurations of the graph. \\

& Cell Cycle Lifting~\cite{hajij2022topological,bodnar2021weisfeiler}
& Attaches a 2-cell to each detected graph cycle. \\

\bottomrule
\end{tabular}
\end{table}

\begin{table}[h]
\centering
\fontsize{5.5}{6.6}\selectfont
\setlength{\tabcolsep}{2pt}
\caption{
Ablation study of lifting operations on CCMamba-S.
Best results (\textbf{bold}) and second-best results
(\underline{underlined}) are identified within each
structural domain. Tied means share the same rank.
}
\label{tablee6}

\begin{tabular}{llcccccccccc}
\toprule
& & MUTAG & PROTEINS & IMDB-B & IMDB-M
& ROMAN-E & AMAZON-R & Minesweeper
& Cora & Citeseer & PubMed \\
\midrule

\multirow{4}*{\rotatebox{90}{\makecell{Hypergraph}}}

& {KHop Lifting}
& \second{78.72}{2.10}
& \score{76.67}{2.31}
& \score{72.40}{2.66}
& \best{46.40}{3.92}
& \score{78.52}{1.83}
& \score{49.53}{2.23}
& \best{83.48}{1.05}
& \best{87.59}{3.16}
& \score{75.03}{4.16}
& \best{89.53}{2.63}
\\

& KNN Lifting
& \best{82.98}{1.01}
& \best{77.42}{0.23}
& \best{74.80}{1.01}
& \score{35.73}{3.24}
& \best{79.67}{1.21}
& \best{51.18}{2.01}
& \second{82.28}{1.54}
& \second{79.32}{0.94}
& \best{77.07}{0.55}
& \score{89.21}{0.94}
\\

& ExpanderGraph
& \second{78.72}{0.69}
& \second{77.06}{2.62}
& \second{74.40}{1.68}
& \second{36.00}{1.37}
& \second{79.62}{0.58}
& \score{50.76}{1.02}
& \score{81.56}{1.36}
& \second{79.32}{0.94}
& \second{75.15}{2.06}
& \score{89.13}{1.18}
\\

& \makecell[l]{Modularity Maximization}
& \second{78.72}{0.82}
& \score{76.70}{0.16}
& \score{71.60}{0.25}
& \score{34.67}{2.16}
& \score{79.17}{0.31}
& \second{50.81}{0.44}
& \score{81.04}{0.37}
& \score{78.14}{0.58}
& \score{74.31}{0.73}
& \second{89.49}{1.09}
\\

\midrule

\multirow{5}*{\rotatebox{90}{\makecell{Simplex}}}

& KHop Lifting
& \score{72.34}{3.04}
& \second{76.34}{1.61}
& \score{70.00}{1.37}
& \score{30.67}{0.64}
& \best{87.27}{1.05}
& \score{48.78}{3.60}
& \score{80.76}{3.17}
& \score{61.15}{0.95}
& \second{67.35}{1.43}
& \best{87.91}{1.20}
\\

& {Clique Lifting}
& \second{76.60}{2.48}
& \score{69.18}{3.15}
& \score{71.20}{2.91}
& \best{42.27}{4.28}
& \score{85.51}{1.24}
& \best{48.90}{3.53}
& \second{81.12}{1.82}
& \best{80.71}{1.56}
& \best{73.27}{2.63}
& \score{87.61}{2.75}
\\

& Line Lifting
& \second{76.60}{1.68}
& \score{75.27}{1.47}
& \best{74.00}{1.69}
& \second{34.84}{1.69}
& \score{86.67}{2.60}
& \score{48.69}{4.26}
& \score{80.88}{2.08}
& \score{61.45}{1.69}
& \second{67.35}{1.44}
& \score{87.67}{1.40}
\\

& \makecell[l]{neighbourhood Complex Lifting}
& \best{78.72}{0.93}
& \best{76.70}{2.51}
& \second{73.20}{2.10}
& \score{34.00}{2.10}
& \score{86.89}{1.68}
& \second{48.83}{0.66}
& \score{80.84}{2.66}
& \second{62.04}{2.71}
& \score{67.11}{1.45}
& \score{87.67}{2.91}
\\

& \makecell[l]{Graph Induced Lifting}
& \best{78.72}{3.20}
& \best{76.70}{1.65}
& \score{72.00}{2.44}
& \score{32.76}{2.44}
& \second{87.13}{1.39}
& \score{48.82}{2.72}
& \best{81.72}{1.24}
& \score{61.89}{2.15}
& \score{67.23}{2.75}
& \second{87.85}{3.40}
\\

\midrule

\multirow{2}*{\rotatebox{90}{\makecell{Cellular}}}

& \makecell[l]{Discrete Complex Lifting}
& \second{78.72}{2.75}
& \best{78.14}{0.64}
& \second{71.20}{0.42}
& \best{52.53}{0.10}
& \second{85.37}{3.06}
& \second{48.80}{3.26}
& \second{83.56}{1.90}
& \second{88.63}{3.29}
& \second{74.50}{2.80}
& \second{88.66}{2.96}
\\

& CCMamba-S(cellular)
& \best{85.11}{2.40}
& \best{78.14}{1.68}
& \best{74.81}{1.85}
& \second{50.13}{3.02}
& \best{85.49}{1.72}
& \best{50.34}{2.74}
& \best{84.57}{3.10}
& \best{89.22}{1.50}
& \best{76.95}{2.90}
& \best{89.29}{1.47}
\\

\\

\bottomrule
\end{tabular}
\end{table}

Table~\ref{tablee6} reports the effect of different lifting strategies on CCMamba. 
The results show that the choice of lifting has a clear impact on performance, and the best strategy depends on both the target topological domain. For the cellular variant, cycle lifting achieves strong results on several benchmarks, the model with cycle lifting improves over the Discrete Configuration baseline. This suggests that cycle-based cells can be useful for molecular graphs, where cyclic substructures may provide informative higher-order patterns. For the hypergraph variant, KNN lifting performs competitively, reaching 82.98\% on MUTAG and 74.80\% on IMDB-B, indicating that feature similarity based neighbourhoods can complement the connectivity. For the simplex variant, neighbourhood Complex and Graph-Induced lifting generally provide more stable performance than Clique Lifting. 
These results indicate that lifting is not merely a preprocessing step, but an important modeling choice that determines which higher-order structures are exposed to CCMamba.

Algorithm~\ref{alg:lifting} summarizes the graph-to-complex lifting procedure used in CCMamba. Nodes and edges are first represented as rank-$0$ and rank-$1$ cells, after which higher-order cells are extracted from structural patterns such as cliques or cycles. Incidence matrices between adjacent ranks are then constructed to encode cross-rank relations. The combinatorial complex and incidence operators serve as the structural input for subsequent rank-aware aggregation and state-space modeling.

\begin{algorithm}[htbp]
\caption{Lifting a Graph to a Combinatorial Complex}
\label{alg:lifting}
\begin{algorithmic}[1]

\STATE \textbf{Input:} Graph $G=(V,E)$, features $\mathbf{X}$,
maximum rank $K$, and maximum cell length $L$
\STATE \textbf{Output:} Combinatorial complex $\mathcal{CC}$ and
incidence operators $\mathcal{I}$

\STATE Initialize $\mathcal{CC} \leftarrow \emptyset$ and
$\mathcal{I} \leftarrow \emptyset$

\STATE \textbf{Phase 1: Structural Feature Mapping}

\STATE \hspace{0.5cm} \textbf{for} each node $v \in V$ \textbf{do}
\STATE \hspace{1.0cm} Extract node feature $\mathbf{x}_v$ from $\mathbf{X}$
\STATE \hspace{1.0cm} Add $v$ to $\mathcal{CC}$ as a $0$-cell with feature $\mathbf{x}_v$
\STATE \hspace{0.5cm} \textbf{end for}

\STATE \hspace{0.5cm} \textbf{for} each edge $e=(u,v) \in E$ \textbf{do}
\STATE \hspace{1.0cm} Add $e$ to $\mathcal{CC}$ as a $1$-cell with edge features
\STATE \hspace{0.5cm} \textbf{end for}

\STATE \textbf{Phase 2: Higher-Order Structure Extraction and Lifting}

\STATE \hspace{0.5cm} \textbf{for} $k=2$ \textbf{to} $K$ \textbf{do}
\STATE \hspace{1.0cm} $\mathcal{S}_k \leftarrow$
identify candidate $k$-cells of size at most $L$ (e.g., cliques or cycles)
\STATE \hspace{1.0cm} Add cells in $\mathcal{S}_k$ to $\mathcal{CC}$ as rank-$k$ cells
\STATE \hspace{0.5cm} \textbf{end for}

\STATE \textbf{Phase 3: Incidence Construction}

\STATE \hspace{0.5cm} \textbf{for} $r=1$ \textbf{to} $K$ \textbf{do}
\STATE \hspace{1.0cm}
$I_r \leftarrow \operatorname{IncidenceMatrix}(r-1,r)
\in \mathbb{R}^{n_{r-1}\times n_r}$
\STATE \hspace{1.0cm}
$\mathcal{I} \leftarrow \mathcal{I} \cup \{I_r\}$
\STATE \hspace{0.5cm} \textbf{end for}

\STATE \textbf{return} $\mathcal{CC}, \mathcal{I}$

\end{algorithmic}
\end{algorithm}

\appsubsection{Ablation on Sequence Construction Strategies on CCMamba-S} \label{secorder}

To investigate the impact of sequence construction order strategies on topological messaging in Mamba, we conducted ablation studies on six sequencing strategies applied to CCMamba, covering four topological domains: graph, hypergraph, simplicial complex, and cellular complex. we evaluate the following strategies: (1) Canonical, it preserves the
original cell indexing order and serves as the default baseline. (2) Random, it
applies a uniformly random permutation at each forward pass to assess order sensitivity;
 (3) {BFS}, it derives a breadth-first traversal order from the Hodge Laplacian by
treating its off-diagonal nonzero entries as adjacency relations, ensuring that topologically
adjacent cells appear contiguously in the input sequence. (4) {Degree}, it sorts
cells in descending order of their Laplacian diagonal entries, prioritizing highly connected
cells so that structurally central information enters the SSM state early. (5) Feature Norm, which sorts cells by the $\ell_2$ norm of their feature vectors
in descending order, placing the most semantically salient cells at the front of the sequence. (6) Rank-aware order are designed by the Definition~\ref{def:rank_aware_ordering}.

\begin{table*}[h]
\centering
\caption{%
 \textbf{Ordering sensitivity of CCMamba.}
 Test accuracy (\%, mean\,$\pm$\,std) under six
 cell-ordering strategies across four complex domains and ten
 benchmarks. 
}
\label{tab:ordering_sensitivity}
\fontsize{5.5}{6.6}\selectfont 
\setlength{\tabcolsep}{2.8pt}
\renewcommand{\arraystretch}{0.93} 
\begin{tabular}{@{} l l *{10}{c} @{}}
\toprule
\multirow{2}{*}{Domain}
 & \multirow{2}{*}{Strategy}
 & \multicolumn{10}{c}{Dataset} \\
\cmidrule(l){3-12}
& & MUTAG & PROTEINS & IMDB-B & IMDB-M & ROMAN-E
 & AMAZON-R & Minesweeper & Cora & Citeseer & PubMed \\
\midrule

\multirow{6}{*}{\rotatebox[origin=c]{90}{\textbf{Graph}}}

& Canonical
 & \score{76.60}{6.80}
 & \score{61.29}{1.51}
 & \second{73.60}{2.80}
 & \best{53.07}{3.12}
 & \best{86.15}{0.35}
 & \score{44.65}{0.88}
 & \best{86.08}{0.72}
 & \second{88.18}{1.51}
 & \best{76.11}{2.39}
 & \score{89.37}{0.55} \\

& Random
 & \score{74.47}{10.02}
 & \score{61.29}{7.78}
 & \best{74.00}{3.55}
 & \score{52.00}{3.51}
 & \score{85.92}{0.36}
 & \score{44.86}{0.70}
 & \score{85.80}{0.54}
 & \best{88.92}{1.90}
 & \second{75.39}{1.87}
 & \score{89.39}{0.49} \\

& BFS
 & \score{76.60}{9.91}
 & \second{74.19}{7.96}
 & \score{72.40}{2.72}
 & \score{52.53}{3.42}
 & \score{85.81}{0.19}
 & \score{44.29}{0.54}
 & \best{86.08}{0.38}
 & \best{88.92}{1.68}
 & \best{76.11}{2.26}
 & \second{89.49}{0.47} \\

& Degree
 & \score{74.47}{8.30}
 & \score{67.38}{4.88}
 & \score{73.20}{3.09}
 & \score{51.73}{3.61}
 & \second{86.04}{0.29}
 & \score{44.88}{1.19}
 & \score{85.76}{0.33}
 & \best{88.92}{1.89}
 & \score{75.27}{1.97}
 & \score{89.33}{0.39} \\

& Feature
 & \second{78.72}{9.93}
 & \score{61.29}{5.48}
 & \score{71.60}{2.58}
 & \score{49.87}{2.17}
 & \score{85.88}{0.31}
 & \second{45.01}{1.02}
 & \second{85.84}{0.40}
 & \best{88.92}{1.66}
 & \score{75.27}{1.63}
 & \score{89.45}{0.57} \\

& Rank-aware
 & \best{79.75}{2.40}
 & \best{77.42}{4.12}
 & \score{73.20}{3.56}
 & \second{52.81}{3.78}
 & \score{83.46}{2.40}
 & \best{52.92}{2.85}
 & \score{85.52}{1.10}
 & \score{88.12}{0.93}
 & \best{76.11}{2.60}
 & \best{89.51}{1.87} \\

\midrule

\multirow{6}{*}{\rotatebox[origin=c]{90}{\textbf{Hypergraph}}}

& Canonical
 & \second{65.96}{15.68}
 & \second{75.63}{9.74}
 & \score{70.00}{2.17}
 & \second{33.87}{1.37}
 & \best{86.53}{0.61}
 & \score{45.27}{0.54}
 & \second{82.40}{0.89}
 & \score{88.48}{0.39}
 & \score{75.03}{0.55}
 & \score{89.17}{0.41} \\

& Random
 & \score{53.19}{10.09}
 & \score{61.29}{2.52}
 & \second{72.80}{2.89}
 & \second{33.87}{1.37}
 & \score{79.35}{0.55}
 & \best{50.78}{0.82}
 & \score{81.88}{0.56}
 & \best{89.22}{1.19}
 & \best{76.71}{1.12}
 & \second{89.88}{0.37} \\

& BFS
 & \score{63.83}{15.04}
 & \score{61.29}{2.52}
 & \second{72.80}{3.01}
 & \second{33.87}{1.37}
 & \score{79.40}{0.49}
 & \score{46.56}{1.20}
 & \score{81.36}{0.15}
 & \score{88.77}{1.16}
 & \score{74.67}{0.57}
 & \score{89.09}{0.39} \\

& Degree
 & \score{63.83}{15.04}
 & \score{61.29}{2.52}
 & \best{74.80}{3.31}
 & \second{33.87}{1.37}
 & \second{81.38}{0.76}
 & \score{45.91}{0.63}
 & \score{82.00}{0.71}
 & \second{88.92}{0.82}
 & \second{75.75}{1.44}
 & \score{89.39}{0.42} \\

& Feature
 & \score{46.81}{7.46}
 & \score{61.29}{2.52}
 & \score{71.20}{2.30}
 & \second{33.87}{1.37}
 & \score{80.07}{0.43}
 & \second{50.35}{0.60}
 & \score{81.52}{0.41}
 & \score{88.18}{0.65}
 & \second{75.75}{1.46}
 & \best{89.94}{0.41} \\

& Rank-aware
 & \best{78.72}{2.10}
 & \best{76.67}{2.31}
 & \score{72.40}{2.66}
 & \best{46.40}{3.92}
 & \score{78.52}{1.83}
 & \score{49.53}{2.23}
 & \best{83.48}{1.05}
 & \score{87.59}{3.16}
 & \score{75.03}{4.16}
 & \score{89.53}{2.63} \\

\midrule

\multirow{6}{*}{\rotatebox[origin=c]{90}{\textbf{Simplex}}}

& Canonical
 & \best{80.85}{5.12}
 & \best{79.57}{2.36}
 & \score{72.40}{2.44}
 & \best{53.33}{3.56}
 & \score{85.47}{0.20}
 & \second{48.70}{0.77}
 & \second{80.84}{0.90}
 & \score{87.44}{1.92}
 & \second{75.03}{1.31}
 & \score{88.46}{0.49} \\

& Random
 & \second{78.72}{5.08}
 & \second{78.85}{2.34}
 & \second{73.20}{2.85}
 & \second{50.93}{2.85}
 & \best{85.56}{0.41}
 & \score{48.60}{0.72}
 & \second{80.84}{0.90}
 & \score{87.44}{1.90}
 & \best{75.15}{1.31}
 & \best{88.50}{0.55} \\

& BFS
 & \second{78.72}{4.51}
 & \best{79.57}{2.63}
 & \second{73.20}{2.34}
 & \score{50.13}{1.79}
 & \score{85.49}{0.30}
 & \score{48.47}{0.73}
 & \second{80.84}{0.90}
 & \best{88.18}{2.09}
 & \best{75.15}{1.32}
 & \score{88.44}{0.50} \\

& Degree
 & \best{80.85}{4.66}
 & \score{77.06}{1.91}
 & \best{73.60}{3.50}
 & \score{50.13}{3.20}
 & \best{85.56}{0.28}
 & \score{48.46}{0.67}
 & \second{80.84}{0.90}
 & \score{87.44}{1.90}
 & \best{75.15}{1.01}
 & \second{88.48}{0.49} \\

& Feature
 & \second{78.72}{4.90}
 & \score{77.78}{3.83}
 & \second{73.20}{3.77}
 & \score{50.40}{2.52}
 & \second{85.51}{0.23}
 & \score{48.55}{0.70}
 & \second{80.84}{0.90}
 & \second{87.59}{1.94}
 & \best{75.15}{1.28}
 & \score{88.46}{0.39} \\

& Rank-aware
 & \score{76.60}{2.48}
 & \score{69.18}{3.15}
 & \score{71.20}{2.91}
 & \score{42.27}{4.28}
 & \second{85.51}{1.24}
 & \best{48.90}{3.53}
 & \best{81.12}{1.82}
 & \score{80.71}{1.56}
 & \score{73.27}{2.63}
 & \score{87.61}{2.75} \\

\midrule

\multirow{6}{*}{\rotatebox[origin=c]{90}{\textbf{Cellular}}}

& Canonical
 & \score{78.72}{6.45}
 & \second{77.78}{2.82}
 & \score{72.40}{1.93}
 & \score{51.73}{3.12}
 & \second{85.30}{0.56}
 & \score{49.22}{0.89}
 & \score{83.12}{0.56}
 & \best{89.22}{1.97}
 & \score{76.95}{2.06}
 & \score{88.97}{0.64} \\

& Random
 & \score{82.98}{6.31}
 & \score{74.91}{2.10}
 & \score{71.20}{0.95}
 & \score{50.40}{2.72}
 & \score{77.29}{0.40}
 & \best{51.46}{1.81}
 & \second{84.00}{0.60}
 & \score{87.89}{0.76}
 & \second{77.07}{1.73}
 & \second{89.15}{0.76} \\

& BFS
 & \best{83.23}{9.44}
 & \score{75.63}{2.20}
 & \score{72.80}{1.74}
 & \score{46.93}{1.94}
 & \score{75.29}{2.68}
 & \score{47.92}{1.63}
 & \score{83.26}{0.74}
 & \score{88.77}{1.51}
 & \best{77.19}{1.91}
 & \score{87.99}{2.34} \\

& Degree
 & \second{84.11}{1.79}
 & \score{75.99}{2.40}
 & \second{73.20}{1.88}
 & \second{54.40}{4.58}
 & \score{85.02}{0.66}
 & \second{51.05}{0.36}
 & \score{83.04}{0.81}
 & \score{88.04}{1.11}
 & \score{76.95}{1.79}
 & \score{88.64}{0.62} \\

& Feature
 & \score{80.85}{9.91}
 & \score{76.34}{2.75}
 & \second{73.20}{2.49}
 & \best{55.73}{5.78}
 & \score{77.30}{0.42}
 & \score{49.53}{0.60}
 & \score{83.84}{0.84}
 & \second{88.97}{1.02}
 & \score{76.95}{1.96}
 & \score{89.13}{0.69} \\

& Rank-aware
 & \second{85.11}{2.40}
 & \best{78.14}{1.68}
 & \best{74.81}{1.85}
 & \score{50.13}{3.02}
 & \best{85.49}{1.72}
 & \score{50.34}{2.74}
 & \best{84.57}{3.10}
 & \best{89.22}{1.50}
 & \score{76.95}{2.90}
 & \best{89.29}{1.47} \\

\bottomrule
\end{tabular} 

\end{table*}

{Table~\ref{tab:ordering_sensitivity} shows that rank-aware ordering achieves competitive performance across several
structural domains, while no single ordering strategy is
consistently optimal. In particular, canonical and degree-based
ordering perform better on certain simplicial benchmarks.
One possible explanation lies in the limited discriminative
capacity of incidence-based structural signatures: every
$k$-simplex has exactly $k+1$ immediate lower-dimensional
faces. Thus, in a 2-dimensional simplicial complex, all
top-rank triangles share the same signature $s_2=(3,0)$,
making their ordering dependent on tie-breaking.
Consequently, alternative ordering strategies may provide
more informative scanning sequences in such settings.
These findings highlight that rank-aware ordering offers
a useful structural inductive bias, but its effectiveness
depends on the underlying topology.}

\appsubsection{{Expressivity of CCMamba-K}}

Following~\cite{wang2024an}, Table~\ref{tab:brec-integrated-graph-domain-meanstd} compares both variants against subgraph GNNs~\cite{bevilacqua2022equivariant, frasca2022understanding, zhao2022stars, huang2023boosting}, higher-order WL variants~\cite{morris2020weisfeiler, zhang2023complete}, and structural encodings~\cite{bouritsas2022improving, ying2021transformers}. CCMamba-K (GIN-style graph) applies CCMamba-K to graph-domain inputs, where the local graph
message-passing operator follows a GIN-style aggregation scheme. Specifically,
node features are updated by combining the central node representation with
summed neighbor messages, followed by an MLP transformation. On top of this
GIN-style graph backbone, CCMamba-K introduces incidence-supported factorized kernel mixing to
capture higher-order incidence-structured dependencies beyond standard
pairwise graph interactions.

CCMamba-S leads on seven of ten datasets, most clearly on IMDB-M ($52.81$ vs.\ $48.96$) and AMAZON-R ($52.92$ vs.\ $49.72$); its margins on Cora, PROTEINS, and PubMed fall within one standard deviation and indicate parity. CCMamba-K shows a different profile: it tops MUTAG and reaches $90.36\%$ on ROMAN-E, over ten\% above every baseline. On the featureless IMDB datasets it falls below the baselines. The two variants therefore exhibit complementary performance profiles.

\begin{table}[htbp]
\centering
\fontsize{5.5}{6.6}\selectfont 
\setlength{\tabcolsep}{2pt}
\caption{Comparison with expressive GNN baselines on graph-domain benchmarks. Test accuracy (Mean$\pm$std \%).}
\label{tab:brec-integrated-graph-domain-meanstd}
\begin{tabular}{lcccccccccc}
\toprule
Model & MUTAG & PROTEINS & IMDB-B & IMDB-M & ROMAN-E & AMAZON-R & Minesweeper & Cora & Citeseer & PubMed \\
\midrule

GIN~\cite{xupowerful}
& \score{78.72}{2.61}
& \second{76.70}{1.87}
& \score{71.20}{1.86}
& \score{46.40}{4.07}
& \score{79.92}{2.20}
& \score{49.22}{3.58}
& \score{83.60}{0.37}
& \second{87.59}{1.92}
& \score{73.11}{4.08}
& \best{89.51}{0.94}
\\

DS-GNN~\cite{bevilacqua2022equivariant}
& \score{82.13}{7.15}
& \score{71.76}{2.88}
& \score{68.32}{2.69}
& \score{45.97}{3.45}
& \score{75.96}{0.43}
& \score{47.34}{0.57}
& \score{85.41}{0.58}
& \score{78.23}{1.73}
& \score{70.28}{1.17}
& \score{88.40}{0.37}
\\

SUN~\cite{frasca2022understanding}
& \score{79.15}{6.96}
& \score{70.97}{1.13}
& \score{68.08}{4.13}
& \score{46.93}{3.26}
& \score{76.16}{0.51}
& \score{48.99}{1.21}
& \score{85.14}{0.73}
& \score{85.29}{1.42}
& \score{74.14}{1.54}
& \score{88.72}{0.51}
\\

PPGN~\cite{maron2019provably}
& \score{77.45}{7.15}
& \score{72.97}{2.04}
& \score{68.40}{1.74}
& \score{47.31}{1.72}
& \score{78.93}{0.81}
& \score{48.35}{0.54}
& \second{85.81}{0.55}
& \score{86.12}{0.84}
& \score{74.17}{1.07}
& \score{88.53}{0.49}
\\

GNN-AK~\cite{zhao2022stars}
& \score{80.42}{6.28}
& \score{73.91}{3.21}
& \score{70.56}{0.96}
& \score{48.59}{2.59}
& \score{78.48}{0.45}
& \score{48.72}{0.88}
& \score{85.75}{0.83}
& \score{85.91}{1.29}
& \score{73.42}{2.17}
& \score{88.67}{0.30}
\\

KP-GNN~\cite{feng2022powerful}
& \score{79.58}{7.76}
& \score{71.69}{3.06}
& \score{69.12}{2.32}
& \score{48.27}{2.26}
& \score{78.79}{0.81}
& \score{48.54}{1.16}
& \best{85.87}{0.55}
& \score{86.09}{0.73}
& \second{74.24}{1.15}
& \score{88.50}{0.50}
\\

KC-SetGNN~\cite{zhao2022practical}
& \score{81.27}{7.58}
& \score{70.75}{1.40}
& \score{66.56}{1.76}
& \score{48.96}{3.08}
& \score{75.01}{0.29}
& \second{49.72}{0.60}
& \score{85.40}{0.58}
& \score{86.11}{1.69}
& \score{73.64}{1.55}
& \score{88.50}{0.45}
\\

I2-GNN~\cite{huang2023boosting}
& \score{80.85}{8.24}
& \score{72.69}{3.00}
& \score{69.44}{2.39}
& \score{48.69}{3.38}
& \score{78.90}{0.51}
& \score{48.67}{0.31}
& \score{85.74}{0.58}
& \score{86.15}{0.85}
& \score{74.17}{1.07}
& \score{88.52}{0.47}
\\

GSN~\cite{bouritsas2022improving}
& \score{79.58}{6.66}
& \score{74.77}{5.00}
& \second{71.28}{2.14}
& \score{47.94}{3.50}
& \score{76.08}{0.58}
& \score{47.12}{0.63}
& \score{85.43}{0.60}
& \score{78.17}{1.49}
& \score{70.71}{2.51}
& \score{88.56}{0.39}
\\

Graphormer~\cite{ying2021transformers}
& \score{79.58}{4.90}
& \score{71.90}{2.16}
& \score{68.48}{4.06}
& \score{48.00}{4.57}
& \score{76.38}{0.27}
& \score{49.25}{0.73}
& \score{85.06}{0.40}
& \score{85.41}{1.63}
& \score{73.95}{1.83}
& \score{88.61}{0.60}
\\

SparseWL~\cite{morris2020weisfeiler}
& \second{82.98}{2.22}
& \score{73.48}{2.28}
& \score{69.84}{3.32}
& \score{46.93}{2.10}
& \score{78.99}{0.78}
& \score{48.41}{0.52}
& \score{85.76}{0.54}
& \score{85.85}{0.86}
& \score{74.21}{1.10}
& \score{88.54}{0.50}
\\

SWL~\cite{zhang2023complete}
& \score{80.43}{6.96}
& \score{71.69}{3.10}
& \score{69.52}{4.58}
& \score{48.16}{2.81}
& \score{78.80}{0.58}
& \score{48.40}{0.67}
& \score{85.72}{0.58}
& \score{85.85}{0.86}
& \score{74.19}{1.10}
& \score{88.54}{0.48}
\\

\midrule
CCMamba-S(graph)
& \score{79.75}{2.40}
& \best{77.42}{4.12}
& \best{73.20}{3.56}
& \best{52.81}{3.78}
& \second{83.46}{2.40}
& \best{52.92}{2.85}
& \score{85.52}{1.10}
& \best{88.12}{0.93}
& \best{76.11}{2.60}
& \best{89.51}{1.87}
\\

CCMamba-K(graph)
& \score{80.85}{3.36}
& \score{74.62}{1.80}
& \score{68.32}{1.68}
& \second{49.97}{3.50}
& \score{82.38}{0.87}
& \score{45.37}{0.60}
& \score{85.14}{1.08}
& \score{81.51}{1.37}
& \score{71.43}{1.66}
& \score{89.05}{0.40}
\\

CCMamba-K (GIN-style graph)
& \best{84.98}{4.43}
& \score{74.55}{3.18}
& \score{54.40}{3.56}
& \score{41.60}{3.85}
& \best{90.36}{0.49}
& \score{47.66}{0.94}
& \score{85.04}{2.42}
& \score{80.95}{1.67}
& \score{73.47}{1.84}
& \second{89.27}{0.51}
\\

\bottomrule
\end{tabular}
\end{table}

Table~\ref{tab:structural_expressiveness_graph} evaluates structural
expressiveness on graph instances that are indistinguishable by graph $1$-WL.
For BREC and SR25, accuracy denotes the fraction of non-isomorphic pairs
successfully separated; for CSL, it denotes $10$-way classification accuracy,
with $10\%$ corresponding to chance.

\begin{wraptable}{r}{0.34\textwidth}
\centering
\fontsize{5}{6}\selectfont
\setlength{\tabcolsep}{2pt}
\caption{Results on graph-domain benchmarks.}
\label{tab:structural_expressiveness_graph}
\begin{tabular}{lccc}
\toprule
Model & BREC & SR25 & CSL \\
\midrule
GIN & 0.00$\pm$0.00 & 0.00$\pm$0.00 & 10.00$\pm$0.00 \\
CCMamba-K(graph) & \textbf{6.25$\pm$1.27} & \textbf{9.20$\pm$1.79} &
\textbf{11.60$\pm$2.89} \\
\bottomrule
\end{tabular}
\end{wraptable}

GIN~\cite{xupowerful} fails to separate the BREC and SR25 instances and
performs at chance level on CSL. CCMamba-K separates $6.25\%$ of the BREC
pairs and $9.20\%$ of the SR25 pairs. These results indicate that the lifted
incidence representation exposes structural information that is unavailable
to graph $1$-WL and can be exploited by CCMamba-K. Importantly, this does not
imply expressiveness beyond $1$-CCWL: under the conditions of our theoretical
analysis, CCMamba-K remains upper-bounded by $1$-CCWL on the resulting
combinatorial complex. The gains are also modest, which dedicated higher-order
architectures achieve substantially higher separation rates on BREC, and the
CSL result remains within one standard deviation of chance. We interpret
the experiment as evidence for the benefit of incidence-aware higher-order
representation rather than stronger expressive power.

\appsubsection{Ablation of Aggregate Normalization and LayerNorm}
Table~\ref{tab:agg_norm} separates the two choices. Proposition~5 shows that normalized aggregation is invariant to uniform duplication and Lemma~5 that the unnormalized kernel embedding retains multiplicity, so Theorem~1 requires the uncontracted $z_\sigma$ for the stated $1$-CCWL condition.

\begin{table*}[htbp]
\centering
\fontsize{5}{6}\selectfont 
\setlength{\tabcolsep}{2.0pt}
\caption{Aggregate normalization and LayerNorm ablation on CCMamba-K.}
\label{tab:agg_norm}

\begin{tabular}{lcccccccccccc}
\toprule
Variant 
& \multicolumn{3}{c}{Graph} 
& \multicolumn{3}{c}{Hypergraph}
& \multicolumn{3}{c}{Simplex}
& \multicolumn{3}{c}{Cellular} \\
\cmidrule(lr){2-4}
\cmidrule(lr){5-7}
\cmidrule(lr){8-10}
\cmidrule(lr){11-13}
& PROTEINS & ROMAN-E & Cora
& PROTEINS & ROMAN-E & Cora
& PROTEINS & ROMAN-E & Cora
& PROTEINS & ROMAN-E & Cora \\
\midrule

Unnorm. $z_\sigma$ + LN
& \best{77.42}{3.53}
& \best{89.36}{0.43}
& \best{87.82}{1.36}
& \second{77.78}{2.23}
& \best{66.48}{0.36}
& \best{74.74}{1.07}
& \second{79.57}{2.28}
& \best{87.86}{0.80}
& \best{88.92}{1.33}
& \second{77.36}{2.13}
& \best{85.57}{0.23}
& \best{88.63}{1.57}
\\

Unnorm. $z_\sigma$ + No LN
& \score{74.19}{6.28}
& \score{88.12}{0.58}
& \score{79.76}{1.27}
& \score{61.29}{2.52}
& \score{64.45}{0.28}
& \score{65.07}{0.96}
& \score{77.78}{3.71}
& \score{87.26}{0.98}
& \score{88.33}{1.42}
& \score{70.25}{6.02}
& \second{85.55}{0.43}
& \second{88.48}{1.55}
\\

Norm. $\tilde{y}_\sigma$ + LN
& \best{77.42}{3.32}
& \score{88.00}{0.32}
& \second{86.41}{1.60}
& \best{78.49}{2.20}
& \second{66.47}{0.36}
& \best{74.74}{1.09}
& \best{80.65}{5.34}
& \score{87.06}{0.67}
& \second{88.77}{1.50}
& \best{78.85}{2.69}
& \score{84.08}{0.46}
& \score{88.33}{1.38}
\\

Norm. $\tilde{y}_\sigma$ + No LN
& \score{73.48}{7.36}
& \score{86.83}{0.48}
& \score{80.35}{1.22}
& \score{75.27}{7.93}
& \score{66.03}{0.22}
& \second{74.30}{1.25}
& \score{76.34}{2.29}
& \second{87.47}{1.16}
& \score{88.33}{1.12}
& \score{61.29}{2.52}
& \score{84.80}{0.77}
& \score{88.07}{1.47}
\\

Remove $z_\sigma$ + LN
& \second{75.63}{3.50}
& \second{88.26}{0.63}
& \score{86.26}{1.87}
& \score{77.42}{3.62}
& \best{66.48}{0.36}
& \best{74.74}{1.05}
& \score{76.34}{2.20}
& \score{87.33}{1.05}
& \second{88.77}{1.65}
& \score{76.21}{3.47}
& \score{83.64}{0.34}
& \score{88.33}{1.40}
\\

Remove $z_\sigma$ + No LN
& \score{61.29}{2.52}
& \score{86.89}{0.59}
& \score{80.95}{1.14}
& \score{75.63}{9.49}
& \score{66.04}{0.22}
& \second{74.30}{1.37}
& \score{75.99}{1.99}
& \score{86.62}{0.99}
& \score{88.18}{1.47}
& \score{67.74}{5.01}
& \score{84.61}{0.53}
& \score{88.07}{1.54}
\\

\bottomrule
\end{tabular}
\end{table*}

The unnormalized variant with LayerNorm is best or tied-best on eight of twelve columns, but its margin over the normalized variant is narrow---both reach $74.74\%$ on hypergraph Cora, and normalization leads on simplicial and cellular PROTEINS. Retaining $z_\sigma$ is thus necessary for the guarantee without being decisive on benchmarks that separate few pairs by multiplicity alone; against the ablated variant it is worth $1.8$ and $3.2$\% on graph and simplicial PROTEINS. 
LayerNorm matters more than either choice. Every variant loses accuracy without it, with the largest drops on PROTEINS($14.3$\%) for the ablated variant on graph, $17.6$ for the normalized variant on cellular. Unnormalized aggregation leaves the state magnitude scaling with neighbourhood size, so the theoretical condition is practical only when LayerNorm keeps that magnitude in range.

\appsubsection{Deep-layered CCMamba-S vs. Over-Smoothing Problem}

\begin{wrapfigure}{r}{0.4\textwidth} 
\vspace{-14pt}
\centering
\setlength{\belowcaptionskip}{-12pt}
\includegraphics[width=1\linewidth]{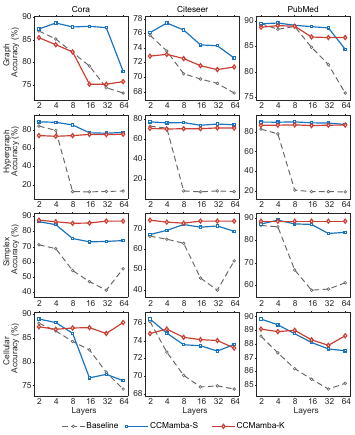}
\caption{Test accuracy (\%) of CCMamba with different layer depths (2, 4, 8, 16, 32, 64) in node-level task. }
 \label{tabv}
\end{wrapfigure}

Convolutional operators oversmooth with depth~\cite{yang2022efficient, wu2023demystifying, zhang2026are}, a bottleneck shared by GCN~\cite{kipf2016semi} and its higher-order counterparts. Figure~\ref{tabv} evaluates
CCMamba variants demonstrate remarkable resilience that
against over-smoothing as depth increases from 2 to 64 layers. Conventional GCNs and higher-order convolutional
models (HyperGCN, SCCN, CCCN) suffer significant performance degradation with increased depth. For example,
on Cora, HyperGCN collapses from 84.34\% to 12.70\%
at 8 layers, while SCCN drops to 41.65\% at 32 layers
(41.60\% reduction). GCN also exhibits a decline, falling to 73.26\% at 64 layers (15.79\% reduction). In
contrast, CCMamba remains remarkably stable. On Cora,
CCMamba (graph) maintains consistent accuracy from 2
to 32 layers (87.44\% vs. 87.74\%), showing only marginal
decay even at extreme depths. 
The observed depth robustness may arise from different mechanisms in the two variants: selective state-space processing in CCMamba-S and incidence-conditioned structural mixing in CCMamba-K. These results indicate empirical stability with depth rather than directly establishing the absence of representation over-smoothing.

\appsubsection{Statistical Significance}
\label{app:statistical}
{
We assess performance differences using two-sided paired
$t$-tests across five matched training runs with seeds
$\{1,3,5,7,9\}$ under fixed data partitions.
The resulting raw $p$-values are adjusted using the
Holm--Bonferroni procedure
~\cite{demvsar2006statistical}.
Correction is applied separately to each CCMamba
variant and structural-domain comparison family,
with $m=10$ for Table~\ref{tab:1} and $m=11$
for Table~\ref{tableapp123}.
Significance markers indicate adjusted
$p<0.05$ ($^{*}$), $p<0.01$ ($^{**}$),
and $p<0.001$ ($^{***}$); $\mathrm{ns}$
denotes non-significant differences.
Arrows indicate whether CCMamba outperforms
($\uparrow$) or underperforms ($\downarrow$)
the corresponding baseline.
}

\begin{table*}[t]
\centering
\caption{%
Supplementary statistical comparisons corresponding to Table~\ref{tab:1} .
CCMamba-S and CCMamba-K are compared separately with the tested
non-CCMamba baselines.
}
\label{tab:table1_supplementary_pvalues_corrected}

\begingroup
\fontsize{5}{6}\selectfont
\setlength{\tabcolsep}{0.5pt}
\renewcommand{\arraystretch}{1.25}

\begin{tabular}{c|l|cccc|cccccc}
\toprule
& & \multicolumn{4}{c}{\textbf{Graph-level tasks}}
  & \multicolumn{6}{c}{\textbf{Node-level tasks}} \\
\cmidrule(lr){3-6}
\cmidrule(lr){7-12}
& Method & MUTAG & PROTEINS & IMDB-B & IMDB-M
& ROMAN-E & AMAZON-R & Minesweeper & Cora & Citeseer & PubMed \\
\midrule

\multirow{4}{*}{\rotatebox{90}{\textbf{Graph}}}
& Final-table baseline
& GraphGPS & Graph-Mamba & GraphGPS & GCN
& GAT & MbaGCN & Graph-Mamba & Graph-Mamba & GraphGPS & GIN \\

& Tested baseline
& GraphGPS & Graph-Mamba & GraphGPS & GCN
& GAT & MbaGCN & Graph-Mamba & Graph-Mamba & GraphGPS & GIN \\

& CCMamba-S(graph)
& \wstatcell{0.8182}{1.0000}{^{\mathrm{ns}}}
& \wstatcell{0.6948}{1.0000}{^{\mathrm{ns}}}
& \wstatcell{0.0034}{0.0340}{^{*}\uparrow}
& \wstatcell{0.3024}{1.0000}{^{\mathrm{ns}}}
& \wstatcell{0.4215}{1.0000}{^{\mathrm{ns}}}
& \wstatcell{0.0820}{0.6560}{^{\mathrm{ns}}}
& \wstatcell{0.5118}{1.0000}{^{\mathrm{ns}}}
& \wstatcell{0.0052}{0.0468}{^{*}\downarrow}
& \wstatcell{0.7632}{1.0000}{^{\mathrm{ns}}}
& \wstatcell{0.3030}{1.0000}{^{\mathrm{ns}}} \\

& CCMamba-K(graph)
& \wstatcell{0.6214}{1.0000}{^{\mathrm{ns}}}
& \wstatcell{0.5000}{1.0000}{^{\mathrm{ns}}}
& \wstatcell{0.7653}{1.0000}{^{\mathrm{ns}}}
& \wstatcell{0.8469}{1.0000}{^{\mathrm{ns}}}
& \wstatcell{0.1884}{1.0000}{^{\mathrm{ns}}}
& \wstatcell{0.0241}{0.2410}{^{\mathrm{ns}}}
& \wstatcell{0.2733}{1.0000}{^{\mathrm{ns}}}
& \wstatcell{0.1627}{1.0000}{^{\mathrm{ns}}}
& \wstatcell{0.4919}{1.0000}{^{\mathrm{ns}}}
& \wstatcell{0.9022}{1.0000}{^{\mathrm{ns}}} \\

\midrule

\multirow{4}{*}{\rotatebox{90}{\textbf{Hypergraph}}}
& Final-table baseline
& UniGNNII & AllSet & UniSAGE & EdGNN
& EdGNN & AllSet & EdGNN & UniGNNII & EdGNN & EdGNN \\

& Tested baseline
& UniGCNII & AllSet & UniSAGE & EDGNN
& EDGNN & AllSet & EDGNN
& UniGCNII & EDGNN & EDGNN \\

& CCMamba$^\lozenge$-S(hypergraph)
& \wstatcell{0.9373}{1.0000}{^{\mathrm{ns}}}
& \wstatcell{0.5671}{1.0000}{^{\mathrm{ns}}}
& \wstatcell{0.8908}{1.0000}{^{\mathrm{ns}}}
& \wstatcell{0.8737}{1.0000}{^{\mathrm{ns}}}
& \wstatcell{0.0003}{0.0030}{^{**}\downarrow}
& \wstatcell{0.2523}{1.0000}{^{\mathrm{ns}}}
& \wstatcell{0.0035}{0.0280}{^{*}\uparrow}
& \wstatcell{0.0244}{0.1708}{^{\mathrm{ns}}}
& \wstatcell{0.0386}{0.2316}{^{\mathrm{ns}}}
& \wstatcell{0.0006}{0.0054}{^{**}\uparrow} \\

& CCMamba$^\lozenge$-K(hypergraph)
& \wstatcell{0.5222}{1.0000}{^{\mathrm{ns}}}
& \wstatcell{0.3049}{1.0000}{^{\mathrm{ns}}}
& \wstatcell{0.7199}{1.0000}{^{\mathrm{ns}}}
& \wstatcell{0.7419}{1.0000}{^{\mathrm{ns}}}
& \wstatcell{0.0001}{0.0014}{^{**}\downarrow}
& \wstatcell{0.1023}{1.0000}{^{\mathrm{ns}}}
& \wstatcell{0.0073}{0.0657}{^{\mathrm{ns}}}
& \wstatcell{0.1094}{1.0000}{^{\mathrm{ns}}}
& \wstatcell{0.4038}{1.0000}{^{\mathrm{ns}}}
& \wstatcell{0.0820}{0.6560}{^{\mathrm{ns}}} \\

\midrule

\multirow{4}{*}{\rotatebox{90}{\textbf{Simplex}}}
& Final-table baseline
& SCCN & SANN & RePHINE & TopoMamba
& SAN & SANN & SCN & TopoMamba & TopoMamba & SAN \\

& Tested baseline
& SCCN & SaNN & RePHINE & TopoMamba
& SAN & SaNN & SCN & TopoMamba & TopoMamba & SAN \\

& CCMamba$^\lozenge$-S(simplex)
& \wstatcell{0.9666}{1.0000}{^{\mathrm{ns}}}
& \wstatcell{0.4284}{1.0000}{^{\mathrm{ns}}}
& \wstatcell{0.5398}{1.0000}{^{\mathrm{ns}}}
& \wstatcell{0.1571}{1.0000}{^{\mathrm{ns}}}
& \wstatcell{0.0003}{0.0027}{^{**}\uparrow}
& \wstatcell{<0.0001}{<0.0001}{^{***}\downarrow}
& \wstatcell{0.3157}{1.0000}{^{\mathrm{ns}}}
& \wstatcell{0.8494}{1.0000}{^{\mathrm{ns}}}
& \wstatcell{0.1597}{1.0000}{^{\mathrm{ns}}}
& \wstatcell{0.0455}{0.3640}{^{\mathrm{ns}}} \\

& CCMamba$^\lozenge$-K(simplex)
& \wstatcell{0.8149}{1.0000}{^{\mathrm{ns}}}
& \wstatcell{0.6803}{1.0000}{^{\mathrm{ns}}}
& \wstatcell{0.8876}{1.0000}{^{\mathrm{ns}}}
& \wstatcell{0.3903}{1.0000}{^{\mathrm{ns}}}
& \wstatcell{0.0155}{0.1395}{^{\mathrm{ns}}}
& \wstatcell{0.0028}{0.0280}{^{*}\downarrow}
& \wstatcell{0.1879}{1.0000}{^{\mathrm{ns}}}
& \wstatcell{0.9502}{1.0000}{^{\mathrm{ns}}}
& \wstatcell{0.2540}{1.0000}{^{\mathrm{ns}}}
& \wstatcell{0.0493}{0.3944}{^{\mathrm{ns}}} \\

\midrule

\multirow{4}{*}{\rotatebox{90}{\textbf{Cellular}}}
& Final-table baseline
& CCIN & TopoTune & CWN & CCNN
& CWN & CCNN & CCNN & CCNN & CCNN & CCXN \\

& Tested baseline
& CWN & TopoTune & CWN & CCCN
& CWN & CCCN & CCCN
& CCCN & CCCN& CXN \\

& CCMamba$^\lozenge$-S(cellular)
& \wstatcell{0.3048}{1.0000}{^{\mathrm{ns}}}
& \wstatcell{0.0020}{0.0200}{^{*}\uparrow}
& \wstatcell{0.8659}{1.0000}{^{\mathrm{ns}}}
& \wstatcell{0.7864}{1.0000}{^{\mathrm{ns}}}
& \wstatcell{0.0178}{0.1602}{^{\mathrm{ns}}}
& \wstatcell{0.0906}{0.7248}{^{\mathrm{ns}}}
& \wstatcell{0.9266}{1.0000}{^{\mathrm{ns}}}
& \wstatcell{0.6748}{1.0000}{^{\mathrm{ns}}}
& \wstatcell{0.8908}{1.0000}{^{\mathrm{ns}}}
& \wstatcell{0.3400}{1.0000}{^{\mathrm{ns}}} \\

& CCMamba$^\lozenge$-K(cellular)
& \wstatcell{0.6535}{1.0000}{^{\mathrm{ns}}}
& \wstatcell{0.9838}{1.0000}{^{\mathrm{ns}}}
& \wstatcell{0.8164}{1.0000}{^{\mathrm{ns}}}
& \wstatcell{0.9180}{1.0000}{^{\mathrm{ns}}}
& \wstatcell{0.0135}{0.1215}{^{\mathrm{ns}}}
& \wstatcell{0.2989}{1.0000}{^{\mathrm{ns}}}
& \wstatcell{0.9932}{1.0000}{^{\mathrm{ns}}}
& \wstatcell{0.7999}{1.0000}{^{\mathrm{ns}}}
& \wstatcell{0.7907}{1.0000}{^{\mathrm{ns}}}
& \wstatcell{0.0039}{0.0390}{^{*}\uparrow} \\

\bottomrule
\end{tabular}
\endgroup
\end{table*}

\begin{table*}[t]
\centering
\caption{%
Supplementary statistical comparisons of CCMamba-S and CCMamba-K
against the within-structure non-CCMamba baselines selected from
the submitted Table~\ref{tableapp123}.
}
\label{tab:table2_supplementary_pvalues_matrix}

\begingroup
\fontsize{5}{6}\selectfont
\setlength{\tabcolsep}{0.5pt}
\renewcommand{\arraystretch}{1.25}

\begin{tabular}{c|l|cccccc|ccc|cc}
\toprule
& & \multicolumn{6}{c}{\textbf{Hypergraph Benchmarks}}
  & \multicolumn{3}{c}{\textbf{Citation}}
  & \multicolumn{2}{c}{\textbf{Coauthorship}} \\
\cmidrule(lr){3-8}
\cmidrule(lr){9-11}
\cmidrule(lr){12-13}
& Method & 20NewsW100 & House & Walmart & Credit & German & Pokec
& Cora & Citeseer & Pubmed & Cora & Dblp \\
\midrule

\multirow{4}{*}{\rotatebox{90}{\textbf{Hypergraph}}}
& Final-table baseline
& HJRL & SheafHyperGNN & DPHGNN & HJRL & EDHNN & HJRL
& DPHGNN & EDGNN & AllSet & HyperGAT & AllSet \\

& Tested baseline
& HJRL & SheafHyperGNN & DPHGNN & HJRL & EDHNN & HJRL
& DPHGNN & EDGNN & AllSet & HyperGAT & AllSet \\

& CCMamba-S(hypergraph)
& \wstatcell{0.0002}{0.0022}{^{**}\uparrow}
& \wstatcell{0.7110}{1.0000}{^{\mathrm{ns}}}
& \wstatcell{0.0015}{0.0150}{^{*}\uparrow}
& \wstatcell{0.0359}{0.2872}{^{\mathrm{ns}}}
& \wstatcell{0.9455}{1.0000}{^{\mathrm{ns}}}
& \wstatcell{0.1245}{0.6225}{^{\mathrm{ns}}}
& \wstatcell{0.1953}{0.7812}{^{\mathrm{ns}}}
& \wstatcell{0.2362}{0.7812}{^{\mathrm{ns}}}
& \wstatcell{0.0368}{0.2872}{^{\mathrm{ns}}}
& \wstatcell{0.0016}{0.0150}{^{*}\uparrow}
& \wstatcell{0.0652}{0.3912}{^{\mathrm{ns}}} \\

& CCMamba-K(hypergraph)
& \wstatcell{0.0018}{0.0198}{^{*}\uparrow}
& \wstatcell{0.3415}{1.0000}{^{\mathrm{ns}}}
& \wstatcell{0.0378}{0.2646}{^{\mathrm{ns}}}
& \wstatcell{0.0192}{0.1557}{^{\mathrm{ns}}}
& \wstatcell{0.8724}{1.0000}{^{\mathrm{ns}}}
& \wstatcell{0.0823}{0.4938}{^{\mathrm{ns}}}
& \wstatcell{0.2961}{1.0000}{^{\mathrm{ns}}}
& \wstatcell{0.3735}{1.0000}{^{\mathrm{ns}}}
& \wstatcell{0.5740}{1.0000}{^{\mathrm{ns}}}
& \wstatcell{0.0173}{0.1557}{^{\mathrm{ns}}}
& \wstatcell{0.0022}{0.0220}{^{*}\downarrow} \\

\bottomrule
\end{tabular}
\endgroup
\end{table*}

\begin{figure}[htbp]
 \centering
 \includegraphics[width=1\linewidth]{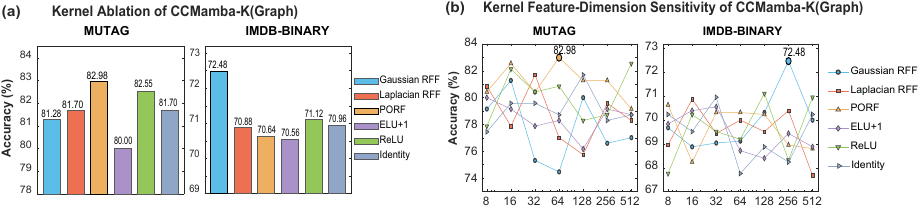}
 \setlength{\belowcaptionskip}{-5pt}
\caption{\textbf{Kernel ablation of CCMamba-K.}
(a) Performance of different kernel feature maps.
(b) Sensitivity to the kernel feature dimension.}
 \label{fig:kernelablation}
\end{figure}

\appsubsection{Ablation of Kernel feature maps and dimension sensitivity.}
\label{ab:kernel}
Figure~\ref{fig:kernelablation} shows that kernelized feature maps can improve
CCMamba-K performance. PORF achieves the best result on MUTAG ($82.98\%$),
while Gaussian RFF performs best on IMDB-BINARY ($72.48\%$), exceeding the
strongest non-kernel mapping by $0.43$ and $1.36$ \%,
respectively. The optimal feature dimension is also dataset-dependent:
PORF peaks at $d_\psi=64$ on MUTAG, whereas Gaussian RFF peaks at
$d_\psi=256$ on IMDB-BINARY. Performance does not increase monotonically with
$d_\psi$, indicating that larger kernel dimensions are not necessarily
beneficial.

\appsubsection{Role of Rank-Aware Mixing and Cross-Rank Incidence}
{We investigate the contributions of rank-aware encoding, inter-rank interactions, and incidence connectivity through matched ablation experiments on five datasets (Table~\ref{tab:rank_necessity}). All variants operate on rank-0, rank-1, and rank-2 cells, with model widths matched within each model--dataset pair. Rank-Agnostic shares the input encoder across ranks while retaining route-specific mixers. The w/o Inter-Rank variant removes information propagation between different ranks, whereas w/o Cross-Rank (rewired) preserves cross-rank message routes but replaces the original incidence connections with degree-preserving rewired connections. Rank-feature incorporates explicit rank information as input features, while Incidence-only removes the additional rank-conditioned mixing component.}

\begin{table*}[htbp]
\centering
\fontsize{5.5}{6.5}\selectfont
\setlength{\tabcolsep}{4pt}
\renewcommand{\arraystretch}{1.1}
\caption{
Results are test accuracy (\%, mean $\pm$ standard deviation).
Best results (\textbf{bold}) and second-best results
(\underline{underlined}) are identified within each CCMamba variant.
}
\label{tab:rank_necessity}
\begin{tabular}{llccccc}
\toprule
Model & Variant & MUTAG & PROTEINS & Cora & CiteSeer & PubMed \\
\midrule
\multirow{6}{*}{CCMamba-S}
& Full (matched)
& \best{85.11}{2.40}
& \best{78.14}{1.68}
& \best{89.22}{1.50}
& \best{76.95}{2.90}
& \best{89.29}{1.47} \\

& Rank-Agnostic (shared encoder)
& \score{82.34}{1.17}
& \score{75.91}{1.67}
& \score{85.42}{0.86}
& \score{70.64}{0.70}
& \score{85.81}{2.85} \\

& w/o Inter-Rank
& \score{76.17}{1.78}
& \score{76.49}{0.90}
& \score{84.99}{0.71}
& \score{71.55}{0.61}
& \score{85.81}{2.85} \\

& w/o Cross-Rank (rewired)
& \score{79.15}{2.77}
& \score{76.56}{0.86}
& \score{83.01}{0.81}
& \score{71.02}{0.44}
& \score{87.44}{2.99} \\

& Rank-feature
& \second{84.79}{6.28}
& \score{76.27}{0.93}
& \score{86.40}{0.82}
& \score{73.07}{1.18}
& \score{88.07}{1.16} \\

& Incidence-only
& \score{84.34}{1.17}
& \second{77.20}{1.20}
& \second{88.69}{0.34}
& \second{74.19}{0.97}
& \second{88.44}{3.91} \\

\midrule
\multirow{6}{*}{CCMamba-K}
& Full (matched)
& \best{87.23}{5.75}
& \best{78.49}{2.76}
& \best{89.96}{1.86}
& \best{77.79}{2.12}
& \best{88.66}{0.63} \\

& Rank-Agnostic (shared encoder)
& \score{85.06}{1.78}
& \score{75.20}{1.12}
& \score{82.98}{0.32}
& \score{73.49}{0.81}
& \score{85.05}{1.03} \\

& w/o Inter-Rank
& \score{78.72}{4.76}
& \score{75.70}{1.42}
& \score{85.90}{1.20}
& \score{72.73}{1.01}
& \score{85.52}{1.10} \\

& w/o Cross-Rank (rewired)
& \score{77.87}{7.61}
& \score{74.62}{2.54}
& \score{87.55}{0.51}
& \score{74.61}{0.74}
& \score{86.07}{1.05} \\

& Rank-feature
& \second{86.92}{0.95}
& \second{76.85}{1.28}
& \score{89.10}{0.52}
& \second{76.97}{0.78}
& \second{87.99}{1.79} \\

& Incidence-only
& \score{85.66}{8.56}
& \score{75.12}{2.08}
& \second{89.28}{0.82}
& \score{76.61}{0.85}
& \score{86.06}{2.14} \\

\bottomrule
\end{tabular}
\end{table*}

{Table~\ref{tab:rank_necessity} evaluates the contributions of rank-aware mixing and cross-rank interactions. Compared with Rank-Agnostic, the Full configuration improves accuracy by 2.94\%--8.93\% for CCMamba-S and 2.55\%--8.41\% for CCMamba-K, indicating the benefits of rank-aware representation learning. Removing inter-rank interactions leads to relative performance decreases, with the Full configuration achieving improvements of up to 11.74\% and 10.81\% for CCMamba-S and CCMamba-K, respectively. Similarly, perturbing the original incidence connectivity reduces accuracy, suggesting that structural relationships between cells contribute beyond degree information alone. Compared with Rank-feature and Incidence-only, the Full configuration also yields consistent improvements across all five datasets. These results support the effectiveness of combining rank-aware mixing with incidence-based cross-rank information propagation.}

\appsubsection{Target-Conditioned Structural Gating}
\label{app:gating_ablation}

\begin{wraptable}{r}{0.5\textwidth}
\centering
\vspace{-12pt}
\fontsize{5.5}{6.5}\selectfont
\setlength{\tabcolsep}{3pt}
\caption{Performance comparison between the target-conditioned gating and the joint source-target gating variant.}
\label{tab:app_gating_ablation}
\begin{tabular}{lccc}
\toprule
\textbf{Dataset} & \textbf{Target-Conditioned Gating (Ours)} & \textbf{w/ Source Feature} & \textbf{Gain ($\Delta$)} \\
\midrule
MUTAG    & {87.23}$\pm$5.75 & 86.15$\pm$5.51 & +1.08 \\
PROTEINS & {78.49}$\pm$2.76 & 73.12$\pm$2.44 & +5.37 \\
IMDB-B   & {72.40}$\pm$2.22 & 68.64$\pm$2.71 & +3.76 \\
Cora     & {89.96}$\pm$1.86 & 86.65$\pm$1.77 & +3.31 \\
CiteSeer & {77.79}$\pm$2.12 & 75.71$\pm$2.46 & +2.08 \\
\bottomrule
\end{tabular}
\end{wraptable}
As discussed in Remark~\ref{remark01}, CCMamba-K
decouples structural reception from content interaction.
The target-conditioned gate $g_{\sigma\tau}^{\Delta}$
regulates information reception using $h_\sigma$,
together with structural priors
$g_{\sigma\tau}^{\mathrm{str}}$ derived from incidence
and degree information. Source features are incorporated
through kernel compatibility
$\psi(q_\sigma)^\top\psi(k_\tau)$ and values $v_\tau$,
avoiding redundant source-dependent gating. 
We compare target-conditioned gating with joint
source-target gating $[h_\sigma\|h_\tau]$ under
identical incidence support, structural priors,
and kernel mixing. Table~\ref{tab:app_gating_ablation} shows target-conditioned
gating improves accuracy across all five datasets,
with gains ranging from 1.08 to 5.37 percentage points.
The improvements are evident on PROTEINS
(+5.37\%), IMDB-B (+3.76\%), and Cora
(+3.31\%). These results suggest that
target-conditioned gating is sufficient for effective
structural modulation when source-dependent information
is already modeled through kernel interactions.

\appsubsection{Efficiency Analysis}

Let $n_k$ denote the number of rank-$k$ cells and
$N=\sum_{k=0}^{2} n_k$ the total number of cells. We define
$M_{\mathrm{inc}}=\mathrm{nnz}(I_1)+\mathrm{nnz}(I_2)$ as the number of
nonzero incidence pairs, and
$M_{\mathcal N}=\sum_{\sigma\in\mathcal C}|\mathcal N(\sigma)|$ as the
number of directed relations used by the structural mixer.
For the adjacent-rank incidence neighbourhoods used in our implementation,
$M_{\mathcal N}=\mathcal O(M_{\mathrm{inc}})$.
We further denote by $d$ the hidden dimension, $d_s$ the SSM state dimension,
and $r=\dim\mathcal H_\psi$ the kernel feature dimension.

\textbf{CCMamba-S.}
The sparse incidence operations
$I_1H_1$, $I_1^\top H_0$, $I_2H_2$, and $I_2^\top H_1$
require $\mathcal O(M_{\mathrm{inc}}d)$ operations.
Rank-specific linear projections and MLPs contribute $\mathcal O(Nd^2)$,
while the rank-wise BiMamba blocks cost
$\mathcal O\!\left(N(d^2+d\,d_s)\right)$,
where the forward and backward scans introduce only a constant factor of two.
Inter-rank fusion adds another $\mathcal O(M_{\mathrm{inc}}d)$ sparse
aggregation cost and $\mathcal O(Nd^2)$ projection cost.
Therefore, the overall complexity of one CCMamba-S layer is
$\mathcal O\!\left(
M_{\mathrm{inc}}d+N(d^2+d\,d_s)
\right),
$ and an $L$-layer network scales linearly with $L$.

\textbf{CCMamba-K.}
By Lemma~\ref{lem:exact_factorization}, for each cell $\sigma$,
CCMamba-K accumulates the structural state
$ \mathbf S_\sigma
=
\sum_{\tau\in\mathcal N(\sigma)}
a_{\sigma\tau}\,
\psi(k_\tau)\otimes v_\tau .
$
Each supported relation contributes one rank-one update
$\psi(k_\tau)\otimes v_\tau$ at cost $\mathcal O(rd)$, resulting in an
aggregation cost of $\mathcal O(M_{\mathcal N}rd)$.
Computing the auxiliary aggregate $z_\sigma$ requires an additional
$\mathcal O(M_{\mathcal N}r)$ operations, while the contraction
$\psi(q_\sigma)^\top\mathbf S_\sigma$ costs $\mathcal O(rd)$ per cell.
The projections $W_Q$, $W_K$, and $W_V$, together with evaluation of the
feature map $\psi$, contribute
$\mathcal O\!\left(N(d^2+dr)\right)$.
The structural coefficients $a_{\sigma\tau}$ are evaluated only on supported
relations and add $\mathcal O(M_{\mathcal N}d)$ cost, which is subsumed by
the aggregation term for $r\geq1$.
Hence, the total complexity of one CCMamba-K layer is 
$
\mathcal O\!\left(
M_{\mathcal N}rd+N(d^2+dr)
\right).$ 
Since $M_{\mathcal N}=\mathcal O(M_{\mathrm{inc}})$ for the incidence
neighbourhoods used in our implementation, this reduces to
$\mathcal O\!\left(
M_{\mathrm{inc}}rd+N(d^2+dr)
\right).
$

\appsection{Limitations and Future works}

\paragraph{{Limitations.}}
Selective SSMs rely on structured causal mixing that supports efficient recurrent evaluation along an ordered sequence~\cite{daotransformers,lahoti2026mamba,yuan2025dg}. Extending this mechanism to combinatorial complexes therefore requires adapting sequential state-space computation to rank-structured, permutation-sensitive inputs. CCMamba-S addresses this through rank-aware ordering and bidirectional scanning~\cite{hwang2024hydra}, while CCMamba-K instead performs permutation-equivariant mixing over incidence neighborhoods. These two variants thus represent complementary design choices: CCMamba-S emphasizes efficient sequential state-space computation, whereas CCMamba-K emphasizes equivariant higher-order interaction. Further work on canonicalization and structured masking~\cite{kaba2023equivariance,katharopoulos2020transformers,huang2024can} may help unify these properties within a single formulation.

Most benchmarks are graphs converted into complexes using fixed lifting operations~\cite{telyatnikov2024topobenchmarkx,papillontopotune}. The lifting procedure also determines computational cost: the number of incidence pairs may grow with clique or cycle size~\cite{bodnar2021weisfeiler}, while truncating large cells can remove useful higher-order structure. Although we also evaluate on native higher-order datasets, including MANTRA~\cite{ballester2025mantra}, Manifold40~\cite{hu2022subdivision}, and Pm25cc~\cite{battiloro2024n}, these datasets remain small, and some performance differences are within one standard deviation. Larger and more diverse native complexes are therefore needed. Our expressivity analysis focuses on CCMamba-K, whose permutation-equivariant formulation permits a direct connection to Weisfeiler--Lehman-style analysis~\cite{xupowerful,papamarkou2024position,carrasco2025hopse}. Under the conditions stated in Theorem~\ref{thm:kernel_wl}, the idealized CCMamba-K specialization admits a 1-CCWL upper-bound characterization, while the matching lower bound additionally requires the stated injectivity conditions. These guarantees do not automatically extend to the unrestricted practical implementation. Extending comparable characterizations to selective scan architectures remains an interesting theoretical direction.

\paragraph{{Future Work.}}
The lifting operation determines which higher-order cells and incidence relations are exposed to the model~\cite{battiloro2024latent,franco2026differentiable}, while existing benchmarks~\cite{telyatnikov2024topobenchmarkx,ballester2025mantra} differ in domains, liftings, splits, and evaluation protocols. Developing larger native combinatorial-complex benchmarks with standardized liftings and protocols would enable more systematic comparison across methods. 
Attention-based models~\cite{wu2023demystifying}, such as
GraphGPS~\cite{rampasek2022recipe}, simplicial attention
networks~\cite{lee2022sgat}, and cellular Transformer~\cite{ballester2024attending},
characterize message passing through learned pairwise weights between nodes, or
between nodes and edges. Mamba-based graph models instead propagate information through
selective recurrence, and have made progress on
over-smoothing~\cite{He1024963ijcai,he2026dual,wang2024graph,behrouz2024graph}. Their expressive power 
remains less understood~\cite{huang2024can,montagna2025topological}, and these questions have received little
attention on higher-order domains. 
Graph foundation models commonly adopt Transformers to encode graph
tokens~\cite{guo2026graph,liu2025graph}. Selective state-space models offer a
linear-time alternative to transformer for long token sequences~\cite{daotransformers,bick2024transformers}, yet their use as backbones for graph pretraining, and especially for higher-order structures, remains 
unexplored. Open questions include how to tokenize cells of different ranks, how to reconcile scan order at scale across higher-order graph domains.

\end{document}